\documentclass{article} %
\usepackage[table]{xcolor}  %
\usepackage{iclr2027_conference,times}

\usepackage{amsmath,amsfonts,bm}

\def\eqref#1{equation~\ref{#1}}

\def\1{\bm{1}}

\DeclareMathAlphabet{\mathsfit}{\encodingdefault}{\sfdefault}{m}{sl}
\SetMathAlphabet{\mathsfit}{bold}{\encodingdefault}{\sfdefault}{bx}{n}

\usepackage{amssymb,amsthm}

\usepackage{hyperref}
\usepackage{url}
\usepackage{booktabs}
\usepackage{multirow}
\usepackage{graphicx}
\usepackage{adjustbox}
\usepackage{tikz}
\usepackage{wrapfig}
\usepackage[T1,OT1]{fontenc}
\usepackage{tcolorbox}
\usepackage{capt-of}
\usepackage{tabularx}
\usepackage{algorithm}
\usepackage{algpseudocode}
\definecolor{promptRender}{HTML}{FBE5D6}
\definecolor{promptCase}{HTML}{DEEBF7}
\definecolor{promptBackbone}{HTML}{E4F1DC}
\definecolor{promptFrame}{HTML}{1F3A4D}
\definecolor{promptRole}{HTML}{2E5E8C}
\definecolor{promptMedia}{HTML}{188038}
\newcommand{\promptfont}{\fontencoding{T1}\fontfamily{phv}\selectfont}
\newcommand{\prole}[1]{{\setlength{\fboxsep}{0.8pt}\colorbox{promptRole}{\textcolor{white}{\bfseries #1}}}\ }
\newcommand{\pnl}{\textcolor{black!50}{$\hookleftarrow$}}
\newcommand{\pkey}[1]{\textcolor{black!50}{\itshape #1:}\ }
\newcommand{\pmedia}[1]{\textcolor{promptMedia}{\bfseries$\langle$#1$\rangle$}}
\newcommand{\pgap}{\textcolor{black!50}{[\dots]}}
\newcommand{\pnote}[1]{\textcolor{black!50}{\itshape[#1]}}
\newsavebox{\promptcapbox}

\newcolumntype{Y}{>{\centering\arraybackslash}X}
\newcolumntype{Z}{>{\raggedright\arraybackslash}X}
\newlength{\apptabsep}
\newenvironment{apptable}[2]{\par\vspace{\apptabsep}\noindent\begin{minipage}{\linewidth}%
  \setlength{\abovecaptionskip}{0pt}\setlength{\belowcaptionskip}{4pt}%
  \captionof{table}{#1}\label{#2}%
  \small\renewcommand{\arraystretch}{1.0}\setlength{\tabcolsep}{3pt}}%
  {\end{minipage}\par\vspace{\apptabsep}}

\newcommand{\na}{\textcolor{black!35}{n/a}}

\definecolor{parsedcell}{HTML}{F1F2F4}
\definecolor{parsedours}{HTML}{E2E5F0}
\definecolor{ourrow}{RGB}{232,236,252}

\definecolor{sUni}{HTML}{64748B}
\definecolor{sMulti}{HTML}{0891B2}
\definecolor{sOmni}{HTML}{9333EA}
\definecolor{sFlat}{HTML}{94A3B8}
\definecolor{sGraph}{HTML}{059669}
\definecolor{sHyper}{HTML}{DB2777}
\newcommand{\stile}[2]{%
  \begin{tikzpicture}[baseline=-2.2pt,x=7.4pt,y=7.4pt,line width=0.34pt]
    \draw[rounded corners=1.35pt,fill=#1!14,draw=none]
         (-0.5,-0.5) rectangle (0.5,0.5);
    #2
  \end{tikzpicture}\hspace{0.35pt}}
\newcommand{\sTt}{\stile{sUni}{\node[inner sep=0,text=sUni,
  font=\bfseries\fontsize{4.6}{4.6}\selectfont] at (0,-0.01) {T};}}
\newcommand{\sMt}{\stile{sMulti}{\node[inner sep=0,text=sMulti,
  font=\bfseries\fontsize{4.6}{4.6}\selectfont] at (0,-0.01) {M};}}
\newcommand{\sOt}{\stile{sOmni}{\node[inner sep=0,text=sOmni,
  font=\bfseries\fontsize{4.6}{4.6}\selectfont] at (0,-0.01) {O};}}
\newcommand{\sFt}{\stile{sFlat}{%
  \fill[sFlat] (-0.26,0.13) circle (0.115);
  \fill[sFlat] ( 0.26,0.13) circle (0.115);
  \fill[sFlat] ( 0.00,-0.24) circle (0.115);}}
\newcommand{\sGt}{\stile{sGraph}{%
  \draw[sGraph,line width=0.45pt] (-0.24,0.16) -- (0.24,0.16);
  \draw[sGraph,line width=0.45pt] ( 0.24,0.16) -- (0.00,-0.24);
  \fill[sGraph] (-0.24,0.16) circle (0.125);
  \fill[sGraph] ( 0.24,0.16) circle (0.125);
  \fill[sGraph] ( 0.00,-0.24) circle (0.125);}}
\newcommand{\sHt}{\stile{sHyper}{%
  \draw[sHyper,line width=0.42pt,fill=sHyper!20,rotate=-18]
       (0,0.02) ellipse (0.40 and 0.26);
  \fill[sHyper] (-0.22,0.14) circle (0.105);
  \fill[sHyper] ( 0.20,-0.02) circle (0.105);
  \fill[sHyper] (-0.02,-0.19) circle (0.105);}}
\newcommand{\snone}{\hspace{7.75pt}}

\definecolor{mText}{HTML}{2563EB}
\definecolor{mImg}{HTML}{16A34A}
\definecolor{mFile}{HTML}{D97706}
\definecolor{mVid}{HTML}{DC2626}
\definecolor{mAud}{HTML}{7C3AED}
\definecolor{mOff}{HTML}{9AA0A6}
\newcommand{\mtile}[2]{%
  \begin{tikzpicture}[baseline=-2.2pt,x=7.4pt,y=7.4pt,line width=0.4pt]
    \draw[rounded corners=1.35pt,fill=#1!14,draw=none]
         (-0.5,-0.5) rectangle (0.5,0.5);
    #2
  \end{tikzpicture}\hspace{0.35pt}}
\newcommand{\chText}[1]{\mtile{#1}{\node[inner sep=0,text=#1,
  font=\bfseries\fontsize{4.6}{4.6}\selectfont] at (0,-0.01) {T};}}
\newcommand{\chImg}[1]{\mtile{#1}{%
  \draw[#1,rounded corners=0.5pt] (-0.29,-0.23) rectangle (0.29,0.23);
  \fill[#1] (-0.13,0.09) circle (0.058);
  \fill[#1] (-0.27,-0.21) -- (-0.02,0.06) -- (0.27,-0.21) -- cycle;}}
\newcommand{\chFile}[1]{\mtile{#1}{%
  \fill[#1] (-0.20,-0.29) -- (-0.20,0.29) -- (0.06,0.29)
            -- (0.22,0.13) -- (0.22,-0.29) -- cycle;
  \fill[white] (0.065,0.295) -- (0.065,0.125) -- (0.225,0.125) -- cycle;}}
\newcommand{\chVid}[1]{\mtile{#1}{%
  \draw[#1,rounded corners=0.7pt,fill=#1] (-0.30,-0.19) rectangle (0.09,0.19);
  \fill[#1] (0.13,0) -- (0.30,0.18) -- (0.30,-0.18) -- cycle;}}
\newcommand{\chAud}[1]{\mtile{#1}{%
  \foreach \x/\h in {-0.24/0.09,-0.12/0.21,0/0.30,0.12/0.17,0.24/0.08}
    \draw[#1,line width=0.5pt,line cap=round] (\x,-\h) -- (\x,\h);}}
\newcommand{\chOut}{\,\raisebox{0.2pt}{\tiny\color{black!45}$\rightarrow$}\,\chText{mText}}
\definecolor{fNat}{HTML}{059669}
\newcommand{\fto}{\,\raisebox{0.3pt}{\scriptsize\color{black!40}$\rightarrow$}\,}
\newcommand{\fnat}{{\scriptsize\color{fNat!85!black}native}}
\newcommand{\fvia}[1]{{\scriptsize\color{black!52}#1}}
\newcommand{\frow}[3]{{\scriptsize\color{black!58}#1}&#2&#3\\}
\newcommand{\fidbox}[1]{%
  \\[2.5pt]{\setlength{\tabcolsep}{2pt}\renewcommand{\arraystretch}{1.12}%
  \begin{tabular}{@{}l@{~}l@{~}l@{}}#1\end{tabular}}}
\newcommand{\modelcell}[7]{%
  \begin{minipage}[c]{2.95cm}\raggedright\leavevmode
    \raisebox{-1.3pt}{\includegraphics[height=8.5pt]{figs/#1}}\,{\small\bfseries #2}\\[3pt]
    #3\\[3.5pt]
    {\scriptsize\color{black!58}#4\\[0.5pt]#5 ctx \textperiodcentered\ #6}%
    \fidbox{#7}%
  \end{minipage}}

\title{SuperMem:\ Omni-Native Super-Hypergraph\\ Memory for LLM Agents}

\author{{\bf Haoran Luo\textsuperscript{\rm 1}\textsuperscript{$\dagger$}, Yifan Zhu\textsuperscript{\rm 3}\textsuperscript{$*$}, Mohan Zhu\textsuperscript{\rm 3}, Kaiwen Xue\textsuperscript{\rm 3},}\\
        {\bf Fangyu Hao\textsuperscript{\rm 3}, Yu Feng\textsuperscript{\rm 4}, Luu Anh Tuan\textsuperscript{\rm 1,2}\textsuperscript{$*$}} \\
         \textsuperscript{1}Nanyang Technological University, Singapore\ \ \textsuperscript{2}VinUniversity\\
         \textsuperscript{3}Beijing University of Posts and Telecommunications\ \ \textsuperscript{4}China Mobile Research Institute\\
         {\small\texttt{haoran.luo@ntu.edu.sg, yifan\_zhu@bupt.edu.cn, anhtuan.luu@ntu.edu.sg}}}

\iclrfinalcopy %

\begin{document}

\maketitle
{\renewcommand{\thefootnote}{$\dagger$}\footnotetext{Project lead.\quad\textsuperscript{$*$}Corresponding authors.\quad\textsuperscript{1}\url{https://github.com/LHRLAB/SuperMem}}}

\vspace{-3mm}

\begin{abstract}
Long-term memory lets a frozen large language model (LLM) agent answer from experience beyond its context window, which is increasingly omni-modal: text, images, audio and video. Agent memory has grown from flat stores to hypergraphs and from text to all modalities, yet hypergraph memories index only text, while all-modal ones stay flat or pairwise. This leaves three challenges: modality collapse in storage, the modality gap in recall, and repetition and revision in update. To address them, we propose \textbf{SuperMem}, an omni-native super-hypergraph memory that binds each unit's text and native media in one first-level hyperedge and nests units into second-level episode hyperedges, with no extra LLM call. Its joint cross-modal recall credits each modality only above its own per-query median and delivers whole units with raw media, while conservative consolidation merges repeats and supersedes revisions without deleting any unit. On nine text, multimodal and omni-modal benchmarks, SuperMem has the best average against 13 memory baselines on each of three frozen backbones, with a mean margin of $9.5$ points over the strongest. Our software and data are publicly available\textsuperscript{1}.
\end{abstract}

\section{Introduction}
\label{sec:intro}

\setlength{\intextsep}{0pt}%
\begin{wrapfigure}[17]{r}{0.5\textwidth}
\centering
\includegraphics[width=0.5\textwidth,trim=26 26 26 26]{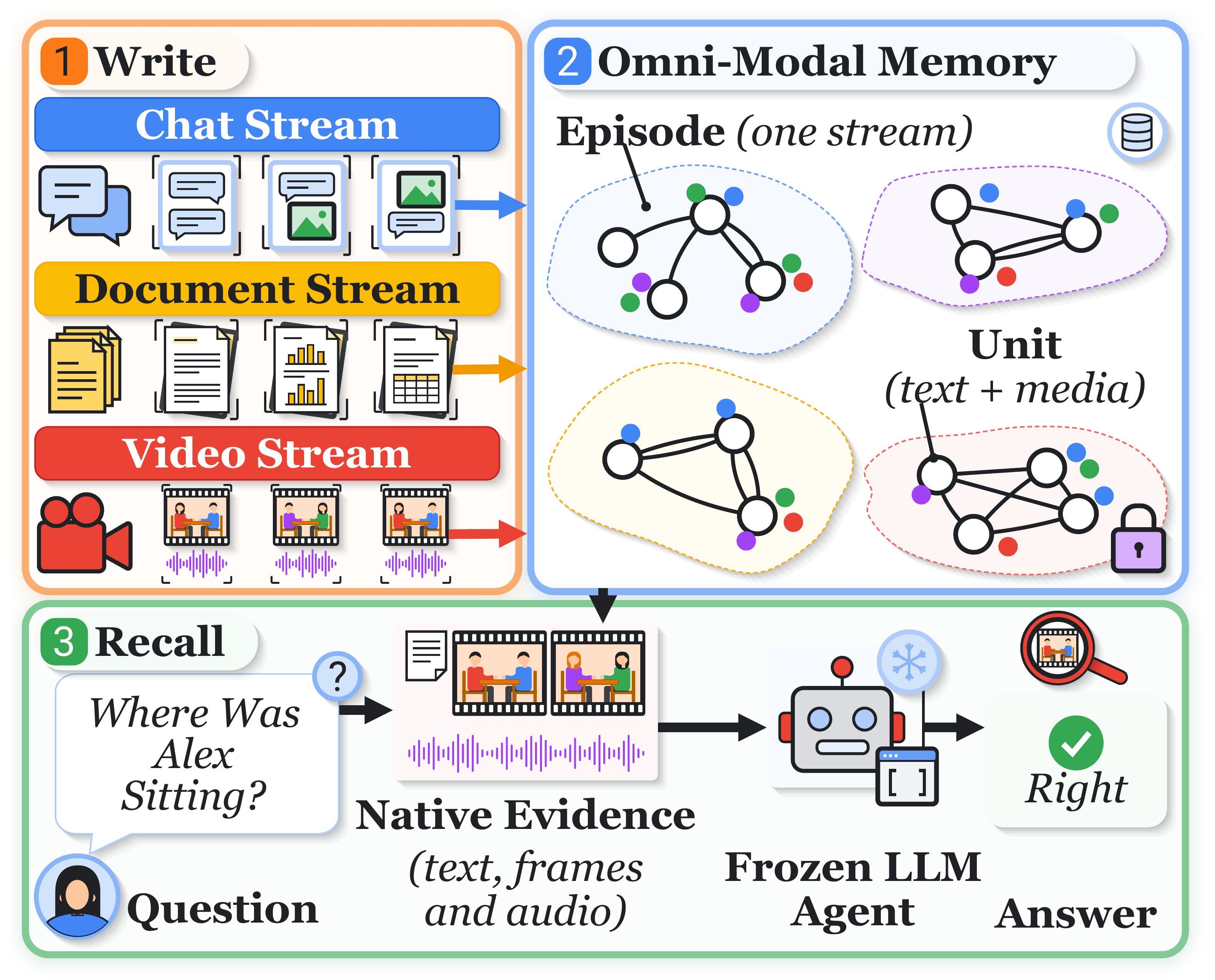}%
\setlength{\abovecaptionskip}{1.32pt}%
\caption{Omni-modal long-term memory: write every stream into one store first, then recall the native evidence that answers each later question.}
\label{fig:task}
\end{wrapfigure}

Long-term memory lets a large language model (LLM) agent answer from experience that outgrows its context window~\citep{MemGPT}. The agent writes incoming streams into an external memory store and recalls evidence for a frozen backbone LLM when a question arrives. This experience is increasingly omni-modal: an assistant must remember photos shared with it over months of chat, a document agent needs to read long reports, and a robot must recall what it saw and heard~\citep{MIRIX,M3-Agent}. As shown in Figure~\ref{fig:task}, we study \emph{omni-modal long-term memory}. Each stream is one episode made of units, each a text with its images, audio or video. All streams are written into one store before any question, so a memory must find the right episode and deliver the evidence in the modality that holds the answer.

\begin{figure}[t]
\centering
\includegraphics[width=\linewidth,trim=10 10 10 10]{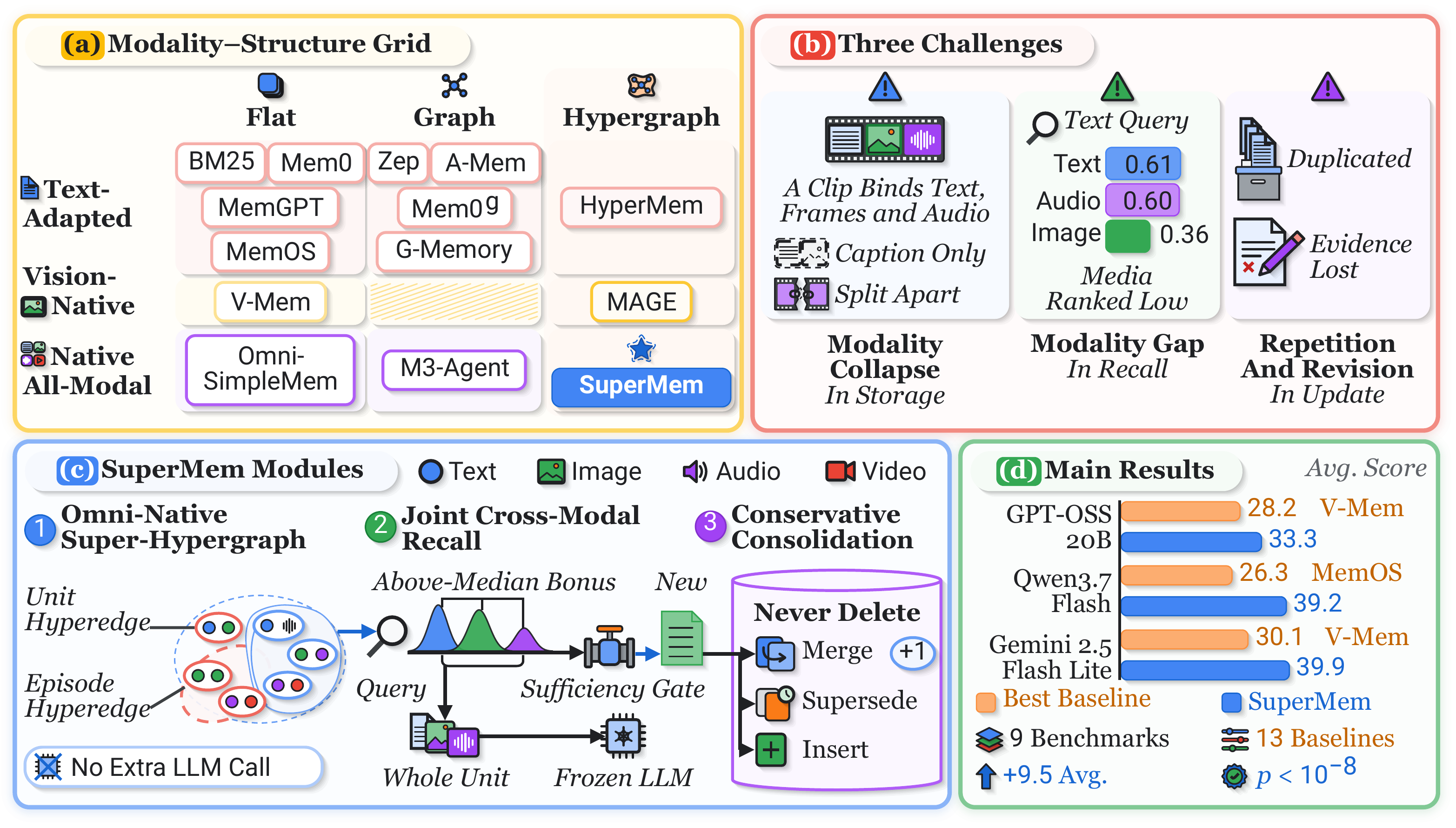}%
\setlength{\abovecaptionskip}{1.06pt}%
\caption{Overview of SuperMem: where existing memories sit on the modality--structure grid, the three challenges they leave, SuperMem's three modules, and a preview of its main results: its average score on each of the three frozen backbones against the strongest of the memory baselines.}
\label{fig:overview}
\end{figure}

Agent memory has grown along two axes. In \emph{structure}, flat stores~\citep{MemGPT} gave way to graphs of binary edges~\citep{Zep} and hypergraphs~\citep{HyperGraphRAG,HyperMem}, where one hyperedge binds many nodes at once. In \emph{modality}, text stores gave way to vision-native memories~\citep{V-Mem} and native all-modal memories~\citep{M3-Agent}. Yet hypergraphs index only text or captions, while native all-modal memories stay flat or pairwise, leaving the omni-modal hypergraph cell of the modality-structure grid empty (see the bottom right of Figure~\ref{fig:overview}a).

Filling this cell means storing, recalling and updating native media in hyperedges. As shown in Figure~\ref{fig:overview}b, three challenges arise. \textbf{(i) Modality collapse in storage.} A clip binds text, frames and audio; text hypergraphs keep only its caption, and flat or pairwise ones split it. \textbf{(ii) Modality gap in recall.} A text query lies nearer unrelated text than the image answering it~\citep{liang2022gap}, so fused scores rank media low. \textbf{(iii) Repetition and revision in update.} Streams repeat and revise facts: copies crowd append-only stores, and LLM rewriting may delete evidence~\citep{Selective-Forgetting}.

To address these challenges, we propose \textbf{SuperMem}, a three-module memory (Figure~\ref{fig:overview}c). (i) For modality collapse in storage, the \textbf{omni-native super-hypergraph} binds each unit's text and native media in one first-level hyperedge and nests units in second-level episode hyperedges, with no extra LLM call. (ii) For the modality gap in recall, \textbf{joint cross-modal recall} credits each modality above its own per-query median and delivers whole units with raw media. (iii) For repetition and revision in update, \textbf{conservative consolidation} merges repeats and supersedes revisions by a deterministic rule that never deletes. Text-surrogate, pairwise and flat memories are provably its special cases.

We evaluate SuperMem on nine text, multimodal and omni-modal benchmarks with three frozen backbones. It has the best average on every backbone, $9.5$ points above the strongest of 13 memory baselines on average. On Gemini, it beats each baseline in a sign test ($p<10^{-8}$) and leads at a 2k-character budget. Repeated writes leave its recall intact but cost an append-only store $26.4$ R@5.

\section{Related Work}
\label{sec:related}

We summarize the two lines of agent memory that SuperMem joins; Appendix~\ref{sec:related_work} extends this review.

\textbf{Structured Agent Memory.} Memory structure grew richer, but text-only. Entries are matched by BM25, paged in MemGPT/Letta~\citep{MemGPT}, consolidated in Mem0~\citep{Mem0} and usage-ranked in MemOS~\citep{MemOS}. Graphs link them by time in Zep/Graphiti~\citep{Zep}, as triples~\citep{Mem0}, as notes~\citep{A-Mem} and by insights in G-Memory~\citep{G-Memory}. Hypergraphs bind $n$-ary facts~\citep{HyperGraphRAG,HGMEM,HyperMem}. SuperMem builds such hyperedges over native media and nests them into episodes.

\textbf{Multimodal Agent Memory.} Perceptual memory~\citep{MIRIX,MemVerse} trades native modality for structure: V-Mem~\citep{V-Mem} keeps native vectors, routing queries to one modality; hyperedges use text surrogates~\citep{MAGE}; native media stay flat or pairwise~\citep{Omni-SimpleMem,M3-Agent}. SuperMem keeps both, recalling each unit as one native hyperedge.

\clearpage

\begin{table}[t]
\setlength{\abovecaptionskip}{0pt}
\caption{Comparison of representative baselines, one per occupied modality-structure cell. Mem0: flat LLM-extracted facts; Zep/Graphiti: temporal text graph; HyperMem: $n$-ary text hyperedges; V-Mem: routed native modality lanes; MAGE: text-surrogate hyperedges; Omni-SimpleMem: flat native units; M3-Agent: pairwise text-file links; SuperMem (Ours): nested omni-native hyperedges.}
\vspace{2mm}
\label{tab:formal}
\centering
\small
\newcommand{\formalrows}{%
\toprule
\textbf{Method} & \textbf{Memory Organization} & \textbf{Recall \& Update} \\
\midrule
Mem0 & $\mathcal H=\{c_i\}_{i},\ c_i\sim\mathrm{LLM}(\tilde c_t)$ & $\mathcal R(q)=\mathrm{Top}\text{-}k_{c\in\mathcal H}\cos(z_q,\phi(c))$ \\
\citep{Mem0} & Flat LLM-extracted text facts. & LLM decides add, update or delete. \\
Zep/Graphiti & $\mathcal H=(\mathcal V,\mathcal E),\ e=(v,v',c_e,\tau_e)$ & $\mathcal R(q)=\mathrm{Top}\text{-}k_{e\in\mathcal E_{\mathrm{valid}}}\cos(z_q,\phi(c_e))$ \\
\citep{Zep} & Temporal graph of text facts. & LLM invalidates contradicted edges. \\
HyperMem & $\mathcal H=(\mathcal V,\mathcal E),\ e\in2^{\mathcal V}$ & $\mathcal R(q)=\mathrm{Top}\text{-}k_{e}\max_{z\in\mathcal Z_e}\cos(z_q,z)$ \\
\citep{HyperMem} & $n$-ary text facts over entities. & Best of its entity and fact vectors. \\
\midrule
V-Mem & $\mathcal H=\{(z^{\mathsf{txt}}_t,z^{\mathsf{img}}_t,z^{\mathsf{aud}}_t)\}_t$ & $\mathcal R(q)=\mathrm{Top}\text{-}k_t\cos(\hat z_q,z^{\mathrm{route}(q)}_t)$ \\
\citep{V-Mem} & Per-unit native modality lanes. & Query routed to one modality lane. \\
MAGE & $e_t=\{c_t\}\cup\{\mathrm{LLM}(m)\}_{m\in\mathcal M_t}$ & $\mathcal R(q)=\mathrm{Top}\text{-}1_{e}\cos(z_q,\phi(e))$ \\
\citep{MAGE} & Hyperedges over textual surrogates. & Media reached only through text. \\
\midrule
Omni-SimpleMem & $\mathcal H=\{(\bar c_t,\phi(\mathcal M_t))\}_t$ & $\mathcal R(q)=\mathrm{Dense}_{k}(q)\cup\mathrm{BM25}_{k'}(q)$ \\
\citep{Omni-SimpleMem} & Flat native units, novelty-gated. & Hybrid candidates under a budget. \\
M3-Agent & $\mathcal H=\{(c_t,m):m\in\mathcal M_t\}_t$ & $s=\tfrac12[\cos(z_q,\phi(c_t))+\cos(z_q,\phi(m))]$ \\
\citep{M3-Agent} & Pairwise text--file links. & Mean of text and media similarity. \\
\midrule
\textbf{SuperMem} & $\mathcal H=(\mathcal V,\mathcal E^{(1)},\mathcal E^{(2)}),\ \mathcal E^{(2)}\subseteq2^{\mathcal E^{(1)}}$ & $s(e)=s^{\mathsf{txt}}_q(e)+\beta_q(e)$ \\
\textbf{(Ours)} & Omni-native two-level hyperedges. & Joint recall; merges, never deletes. \\
\bottomrule
}%
\sbox0{\setlength{\tabcolsep}{0pt}\begin{tabular}{@{}l|l|l@{}}\formalrows\end{tabular}}%
\setlength{\tabcolsep}{\dimexpr(\textwidth-\wd0)/4\relax}\typeout{FORMALSEP \the\tabcolsep}%
\begin{tabular}{@{}l|l|l@{}}\formalrows\end{tabular}
\end{table}

\section{Methodology: SuperMem}
\label{sec:method}

\begin{figure}[t]
\centering
\includegraphics[width=\linewidth,trim=10 10 10 10]{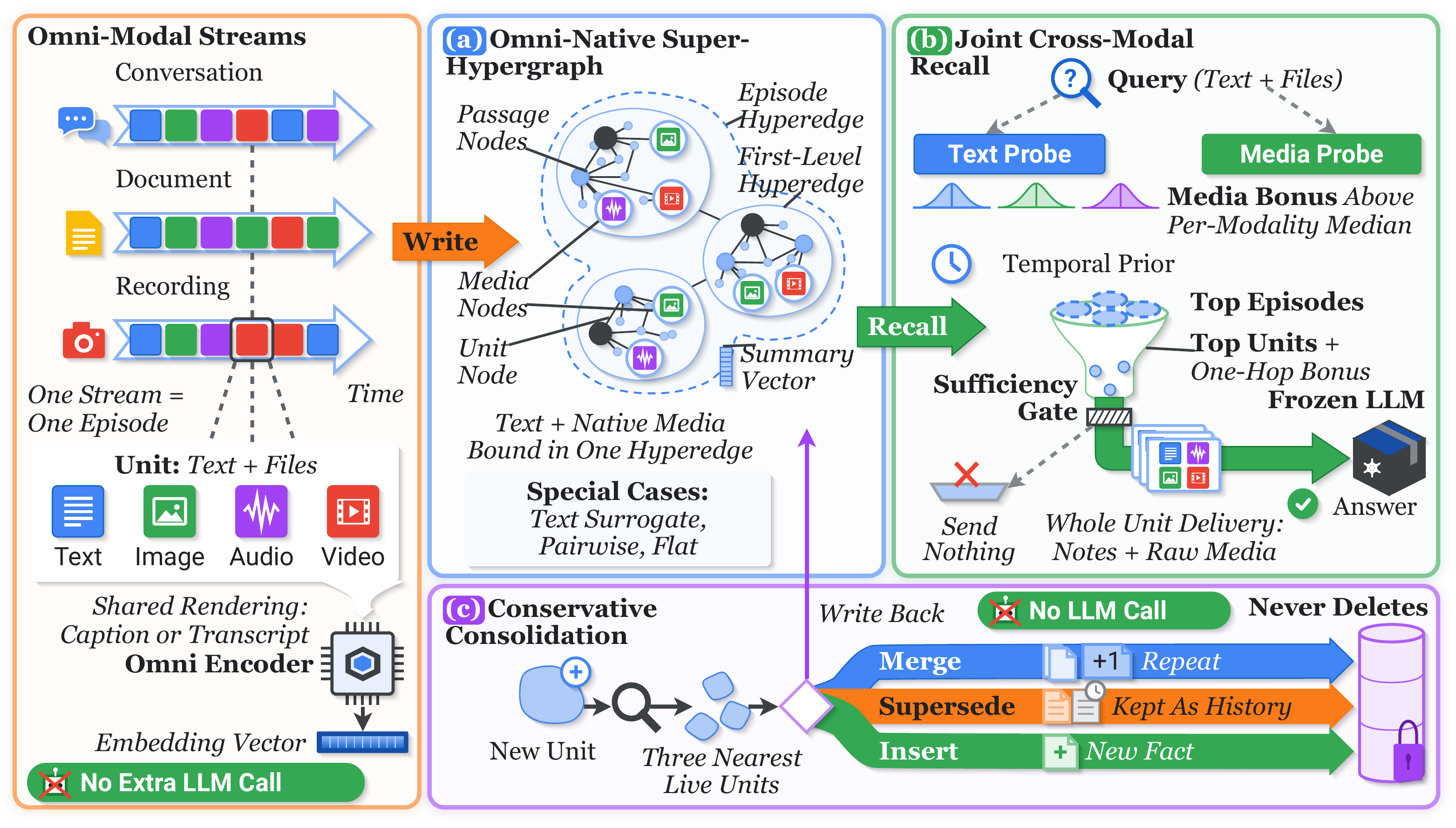}%
\setlength{\abovecaptionskip}{1.06pt}%
\caption{Methodology of SuperMem: streams are written into an omni-native super-hypergraph with no extra LLM calls, recalled jointly across modalities, and kept by conservative consolidation. Left: each stream is one episode whose files are rendered once and embedded by one omni encoder. (a) A first-level hyperedge binds the text and native media of a unit, and an episode hyperedge nests the units of a stream. (b) A media bonus above each per-query median and a sufficiency gate deliver whole units with their raw media to the frozen backbone. (c) Among the three nearest live units, repeats are merged, revisions supersede the old units, kept as history, and new facts are inserted.}
\label{fig:method}
\end{figure}

As Table~\ref{tab:formal} shows, existing memories either index text alone or keep native media flat or pairwise. SuperMem (Figure~\ref{fig:method}) addresses the three challenges of \S\ref{sec:intro} with three modules, one for each of them.

\textbf{Problem formulation.} A benchmark $\mathcal D$ has streams and questions. A stream $S=(x_1,\dots,x_{|S|})$ is one episode, such as a conversation, a document or a recording. Its units $x_t=(c_t,\mathcal M_t)$ each pair a text $c_t$ with its files $\mathcal M_t$, and a file $m$ has modality $\kappa(m)\in\Sigma=\{\mathsf{txt},\mathsf{img},\mathsf{aud},\mathsf{vid}\}$ (pages are images, and long videos become two-minute clips of three frames and their audio). All streams are written into one store $\mathcal H$ before any question $q=(c_q,\mathcal M_q)$ with gold answer $y_q$. A frozen backbone $f$ answers from the recalled evidence $\mathcal R(q)=\textsc{Retrieve}(\mathcal H,q)$, and we maximize its metric $\mathrm{Acc}$:
\begin{equation}
\max_{\textsc{Write},\,\textsc{Retrieve}}\ \mathbb E_{(q,y_q)\sim\mathcal D}\bigl[\mathrm{Acc}(\hat y_q,y_q)\bigr],\qquad
\hat y_q=f\bigl(c_q,\mathcal M_q,\mathcal R(q)\bigr),\qquad
\mathcal H=\textsc{Write}(\mathcal D),
\label{eq:protocol}
\end{equation}
where \textsc{Write} adds units in turn. All rows of Table~\ref{tab:main} share this interface and an encoder $\phi$ mapping every modality into $\mathbb R^{d}$~\citep{gemini-embedding}; $\cos$ is cosine similarity and $\mathrm{norm}(z)=z/\|z\|_2$.

\subsection{Omni-native Super-Hypergraph Memory}
\label{sec:structure}

Against modality collapse in storage, the omni-native super-hypergraph binds native media per unit.

\textbf{Native nodes.} Each file $m$ has one text rendering $r(m)$, a caption or transcript shared by all rows of Table~\ref{tab:main}, and $\tilde c_t=c_t\oplus r(\mathcal M_t)$ appends them to the text ($\oplus$: concatenation). A node $v$ holds a modality $\kappa(v)$, a vector $z_v$ and a pointer to its raw content. A unit $x_t$ yields a unit node $v^{\circ}_t$, passage nodes $v_{t,j}$ for the $J_t$ passages $\pi_{t,j}$ of $\ell$ characters of a long $\tilde c_t$, and one media node $v_m$ for each file:
\begin{equation}
V_t=\{v^{\circ}_t\}\cup\{v_{t,j}\}_{j=1}^{J_t}\cup\{v_m\}_{m\in\mathcal M_t},\qquad
z_{v^{\circ}_t}=\phi(\tilde c_t),\quad z_{v_{t,j}}=\phi(\pi_{t,j}),\quad z_{v_m}=\phi(m).
\label{eq:nodes}
\end{equation}
A media node embeds the medium, not its caption, and content keys give each distinct file one node.

\textbf{Two levels of hyperedges.} The first-level hyperedge $e_t=V_t$ binds all nodes of one unit, of any arity. For an edge $e$, $\tilde c_e$ and $\mathcal M_e$ are its unit's text and files, $e^{\mu}$ its nodes of modality $\mu$, $e^{\mathrm{med}}=e\setminus e^{\mathsf{txt}}$ its media nodes and $z^{\circ}_e$ its unit-node vector. The second-level (episode) hyperedge $E_S$ collects the edges of stream $S$, and both levels carry summary vectors, so recall can match whole episodes first:
\begin{equation}
\begin{gathered}
\mathcal H=\bigl(\mathcal V,\mathcal E^{(1)},\mathcal E^{(2)}\bigr),\quad
\mathcal V=\textstyle\bigcup_tV_t,\quad
\mathcal E^{(1)}=\{e_t\}_t,\quad
\mathcal E^{(2)}=\{E_S\}_{S\in\mathcal D},\quad
E_S=\{e_t\}_{x_t\in S},\\
\bar z_e=\mathrm{norm}\bigl(\mathrm{norm}(z^{\circ}_e)+\mathrm{norm}\bigl(\textstyle\sum_{v\in e^{\mathrm{med}}}z_v\bigr)\bigr),\qquad
\bar z_{E_S}=\mathrm{norm}\bigl(\textstyle\sum_{e\in E_S}\bar z_e\bigr),
\end{gathered}
\label{eq:super}
\end{equation}
where $\bar z_e=\mathrm{norm}(z^{\circ}_e)$ without media, so the store $\mathcal H$ is a 2-SuperHyperGraph~\citep{smarandache2020}.

\textbf{Cost and generality.} Beyond the shared renderings, writing needs no LLM and at most $1+J_t+|\mathcal M_t|$ encoder calls per unit. Restricting $\mathcal H$ recovers the text-surrogate, pairwise and flat designs of Table~\ref{tab:formal}:
\begin{equation}
e_t\mapsto e^{\mathsf{txt}}_t\ \ (\text{surrogate}),\qquad
e_t\mapsto\bigl\{e^{\mathsf{txt}}_t\cup\{v_m\}\bigr\}_{m\in\mathcal M_t}\ \ (\text{pairwise}),\qquad
k_2\ge|\mathcal E^{(2)}|\ \ (\text{flat}),
\label{eq:restrict}
\end{equation}
where $e^{\mathsf{txt}}_t$ keeps only the text nodes of $e_t$ and $k_2$ is the number of episodes that recall keeps (\S\ref{sec:recall}). The surrogate drops media nodes, a pairwise edge has one file, and the flat design keeps all episodes.

\textbf{Proposition 1.} \textit{Text-surrogate, pairwise and flat memories are all special cases of SuperMem, since restricting its store $\mathcal H$ or episode count $k_2$ as in Eq.~\ref{eq:restrict} recovers each under the same recall rules.}
\begin{proof}
We provide experimental results in Section~\ref{sec:experiments} and full proofs in Appendix~\ref{app:proof1}.
\end{proof}

\subsection{Joint Cross-Modal Recall with Sufficiency-Gated Delivery}
\label{sec:recall}

Against the modality gap in recall~\citep{liang2022gap}, joint cross-modal recall scores units across modalities, narrows episodes to units and gates delivery, so media are no longer outranked by text.

\textbf{Joint scoring.} The question probes text and media nodes alike, with $z_q=\phi(c_q)$ and, for each modality $\mu$, the probes $P^{\mu}_q=\{z_q\}\cup\{\phi(m):m\in\mathcal M_q,\kappa(m)=\mu\}$ that add the question's own files. An edge $e$ scores a text part $s^{\mathsf{txt}}_q(e)$ plus the media bonus $\beta_q(e)$ over its media modalities $\Sigma_e$:
\begin{equation}
\begin{gathered}
s(e)=s^{\mathsf{txt}}_q(e)+\beta_q(e),\qquad
s^{\mathsf{txt}}_q(e)=(1-\lambda_q)\max_{v\in e^{\mathsf{txt}}}\cos(z_q,z_v)+\lambda_q\,b_q(e),\\
\beta_q(e)=\frac{w_{\mathrm{med}}}{|\Sigma_e|}\sum_{\mu\in\Sigma_e}\bigl[s^{\mu}_q(e)-\tilde s^{\mu}_q\bigr]_+,\qquad
s^{\mu}_q(e)=\max_{p\in P^{\mu}_q,\,v\in e^{\mu}}\cos(p,z_v),
\end{gathered}
\label{eq:score}
\end{equation}
where $b_q(e)$ is the BM25 score of $c_q$ on $\tilde c_e$ divided by the larger of $b_0$ and its maximum over edges, $\lambda_q=w_{\mathrm{lex}}$ if some $b_q(e)>0$, else $0$, $w_{\mathrm{med}}$ scales $\beta_q$, $\tilde s^{\mu}_q$ is the median of $s^{\mu}_q$ over edges holding $\mu$, and $[\cdot]_+=\max(\cdot,0)$. The bonus thus credits each modality only above its own per-query median.

\textbf{Temporal prior.} An edge has a time $\tau_e$, its unit's date (else the last date seen in its stream) or its clip's start, and the question a time $\tau_q$ on the same clock, its date (else its stream's latest) or the moment it asks about. Scores then decay with the elapsed time, in spans of the edge's stream $S(e)$:
\begin{equation}
\hat s(e)=\rho_q(e)\,s(e),\qquad
\rho_q(e)=\omega_{\mathrm{fut}}^{\,\iota_q(e)}\;2^{-[\tau_q-\tau_e]_+/(T_{1/2}\,\mathrm{span}(S(e)))},
\label{eq:time}
\end{equation}
where $T_{1/2}$ is a half-life, $\mathrm{span}(S)$ is the time range of a stream $S$, $\iota_q(e)=\mathbb I[e\text{ is a clip with }\tau_e>\tau_q]$ with $\mathbb I$ the indicator, $\omega_{\mathrm{fut}}<1$ discounts such later clips, and $\rho_q(e)=1$ when either time is unknown.

\textbf{From episodes to units.} An episode scores $g(E_S)$ by mixing, with weight $\eta$, its summary vector and its best member, and only members of the top $k_2$ episodes remain candidates $\mathcal C_q$. The $k_1$ best candidates by $\hat s$ are the seeds $\mathcal K^{0}_q$; a candidate sharing a node with another seed gains G-Memory's one-hop bonus $\delta$~\citep{G-Memory}, and $\mathcal K_q$ keeps the $k_1$ best candidates at or above the floor $\theta$:
\begin{equation}
\begin{gathered}
g(E_S)=\eta\cos(z_q,\bar z_{E_S})+(1-\eta)\max_{e\in E_S\cap\mathcal L_q}\hat s(e),\qquad
\mathcal C_q=\mathcal L_q\cap\textstyle\bigcup_{E_S\in\mathrm{Top}_{k_2}(g)}E_S,\\
s'(e)=\hat s(e)+\delta\,\mathbb{I}\bigl[\exists\,e'\in\mathcal K^{0}_q\setminus\{e\}:\ e\cap e'\neq\varnothing\bigr],\qquad
\mathcal K_q=\mathrm{Top}_{k_1}\bigl\{e\in\mathcal C_q:\ s'(e)\ge\theta\bigr\},
\end{gathered}
\label{eq:stage2}
\end{equation}
where $\mathcal L_q\subseteq\mathcal E^{(1)}$ are the edges eligible for $q$ (\S\ref{sec:lifecycle}) and $\mathrm{Top}_k$ keeps the $k$ best. A kept edge returns whole, so the image beside a matched sentence can also reach the backbone in its own native form.

\textbf{Sufficiency-gated delivery.} With $s^{\star}_q=\max_{e\in\mathcal K_q}s'(e)$, or $-\infty$ if $\mathcal K_q=\varnothing$, the sufficiency gate sends nothing below $\theta_{\mathrm d}$, since wrong-episode evidence misleads the backbone (\emph{Placebo}, Table~\ref{tab:controls}). Otherwise notes $\mathcal T_q$ carry the texts $\tilde c_e$ of $\mathcal K_q$ by rank within $B$ characters, the top $n_{\mathrm{full}}$ whole and the rest as their $\ell_{\mathrm w}$-character window densest in query terms, then the raw files $\mathcal F_q$ of the top edges $\mathcal A_q$:
\begin{equation}
\mathcal R(q)=\begin{cases}\varnothing, & s^{\star}_q<\theta_{\mathrm d},\\ \mathcal T_q\cup\mathcal F_q, & \text{otherwise},\end{cases}\qquad\quad
\begin{aligned}
\mathcal F_q&=\textsc{Fill}\bigl(\textstyle\bigcup_{e\in\mathcal A_q}\mathcal M_e\bigr),\\
\mathcal A_q&=\bigl\{e\in\mathcal K^{[n_{\mathrm e}]}_q:\ s'(e)\ge\max(\theta_{\mathrm{file}},\,s^{\star}_q-\gamma)\bigr\},
\end{aligned}
\label{eq:deliver}
\end{equation}
where $\mathcal K^{[n_{\mathrm e}]}_q$ are the top $n_{\mathrm e}$ edges in $\mathcal T_q$, $\theta_{\mathrm{file}}$ is a floor, $\gamma$ a margin, and \textsc{Fill} adds files by rank up to a count and byte cap; edges with a modality outside the set $\Sigma_f$ that $f$ reads send only their notes.

\textbf{Proposition 2.} \textit{The media bonus $\beta_q(e)$ never lowers a score and is immune to a constant modality gap: an offset shared by all query-node similarities of one modality leaves the ranking unchanged.}
\begin{proof}
We provide experimental results in Section~\ref{sec:experiments} and full proofs in Appendix~\ref{app:proof2}.
\end{proof}

\subsection{Conservative Consolidation}
\label{sec:lifecycle}

Against repetition and revision in update, conservative consolidation settles writes without an LLM.

\textbf{Three cases on write.} Let $\mathcal L\subseteq\mathcal E^{(1)}$ be the live edges, those not superseded. A new edge $e^{+}$ of stream $S$ is compared with the live edges of $S$: its candidates $\mathcal N(e^{+})$ are the three nearest by $z^{\circ}$ similarity above $\theta_{\mathrm{dup}}$, and texts are compared by slots $\Psi(c)$, pairs of a measure $u$ and a number $\alpha$:
\begin{equation}
\mathcal N(e^{+})=\mathrm{Top}_{3}\bigl\{e\in E_S\cap\mathcal L:\cos(z^{\circ}_e,z^{\circ}_{e^{+}})\ge\theta_{\mathrm{dup}}\bigr\},\quad
\Psi(c)=\bigl\{(u,\alpha):\text{``}\alpha\,u\text{''}\ \text{occurs in}\ c\bigr\}.
\label{eq:cand}
\end{equation}
Texts sharing a measure \emph{agree} (${e\sim e^{+}}$) if every shared measure has a common value and \emph{conflict} (${e\perp e^{+}}$) otherwise. Exact duplicates merge; otherwise the nearest candidate meeting a case decides:
\begin{equation}
e^{+}\mapsto\begin{cases}
\textsc{merge}(e), & e^{\mathrm{med}}=(e^{+})^{\mathrm{med}}\wedge\bigl[\tilde c_e=\tilde c_{e^{+}}\vee\bigl(e\in\mathcal N(e^{+})\wedge e\sim e^{+}\bigr)\bigr],\\[1pt]
\textsc{supersede}(e), & e\in\mathcal N(e^{+})\wedge e\perp e^{+},\\[1pt]
\textsc{insert}, & \text{otherwise},
\end{cases}
\label{eq:cases}
\end{equation}
where equal media nodes mean identical files. A merge only raises the write count $a_e$ of $e$; an insert adds $e^{+}$ to $\mathcal E^{(1)}$, $E_S$ and $\mathcal L$; a supersede inserts $e^{+}$ and removes $e$ from $\mathcal L$, keeping $e$ in $\mathcal E^{(1)}$. No LLM is called and nothing is pruned, and a question about the past still reaches a superseded edge:
\begin{equation}
\mathcal L_q=\mathcal L\cup\bigl\{e\in\mathcal E^{(1)}:\ \chi(c_q)=1\bigr\},\qquad
\hat s(e)\leftarrow\omega_{\mathrm{sup}}\,\hat s(e)\quad\text{for every } e\in\mathcal L_q\setminus\mathcal L,
\label{eq:past}
\end{equation}
where $\chi(c_q)=1$ on a temporal cue such as \emph{before}, and $\omega_{\mathrm{sup}}<1$ ranks superseded below live edges.

\textbf{Proposition 3.} \textit{Consolidation never deletes an edge from $\mathcal E^{(1)}$, and only repeated or revised facts change recall: if no write merges or supersedes, recall then equals that of an append-only store.}
\begin{proof}
We provide experimental results in Section~\ref{sec:experiments} and full proofs in Appendix~\ref{app:proof3}.
\end{proof}

\clearpage

\begin{table}[t]
\centering
\setlength{\abovecaptionskip}{0pt}
\caption[Main results.]{\textbf{Main results} on nine benchmarks with three frozen backbones (\S\ref{sec:setup}). Chips mark the modality of a store (\mbox{\sTt~text-adapted}, \mbox{\sMt~vision-native}, \mbox{\sOt~native all-modal}) and its structure (\mbox{\sFt~flat}, \mbox{\sGt~graph}, \mbox{\sHt~hypergraph}). Subscript: gap to No memory; \textbf{bold}: best, \underline{underline}: second-best memory; shaded: evidence reaches $f$ as $r(m)$; $\dag$: reimplemented; \textbf{Avg.}: mean score over the nine benchmarks.}
\label{tab:main}
\vspace{0.4em}
\setlength{\tabcolsep}{2.2pt}
\adjustbox{max width=\textwidth,max totalheight=0.95\textheight}{%
\begin{tabular}{@{}ll ccc ccc ccc |c@{}}
\toprule
\textbf{Model} & \textbf{Method} & \multicolumn{3}{c}{\textbf{A} Text} & \multicolumn{3}{c}{\textbf{B} MM} & \multicolumn{3}{c}{\textbf{C} Omni} & \\
\cmidrule(lr){3-5}\cmidrule(lr){6-8}\cmidrule(lr){9-11}
 & & LoCoMo & LMEval & MemAB & MemGal & MemEye & LDocURL & M3B-r & OmniVB & LVOmni & \textbf{Avg.} \\
 & & \tiny F1 & \tiny Acc & \tiny Acc & \tiny F1 & \tiny Acc & \tiny F1 & \tiny Acc & \tiny Acc & \tiny Acc & \tiny mean \\
\midrule
\multirow{15}{*}{\modelcell{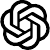}{GPT-OSS 20B}{\chText{mText}\chImg{mOff}\chFile{mOff}\chVid{mOff}\chAud{mOff}\chOut}{\$0.03/\$0.13 per 1M}{128K}{Aug 2025}{\frow{Text}{\chText{mText}\fto \chText{mText}}{\fnat}\frow{MM}{\chImg{mOff}\fto \chText{mText}}{\fvia{caption}}\frow{Doc}{\chFile{mOff}\fto \chText{mText}}{\fvia{text}}\frow{Omni}{\chVid{mOff}\chAud{mOff}\fto \chText{mText}}{\fvia{frames}}}}
 & \snone\snone\,No memory & 6.1 & 5.5 & 9.4 & \cellcolor{parsedcell}12.3 & \cellcolor{parsedcell}32.0 & \cellcolor{parsedcell}16.6 & \cellcolor{parsedcell}3.9 & \cellcolor{parsedcell}28.1 & \cellcolor{parsedcell}25.8 & 15.5 \\
 & \sTt\sFt\,BM25$^\dag$ & 34.5\textcolor{green!55!black}{$_{+28.4}$} & 21.1\textcolor{green!55!black}{$_{+15.6}$} & 22.7\textcolor{green!55!black}{$_{+13.3}$} & \cellcolor{parsedcell}18.6\textcolor{green!55!black}{$_{+6.3}$} & \cellcolor{parsedcell}36.7\textcolor{green!55!black}{$_{+4.7}$} & \cellcolor{parsedcell}22.7\textcolor{green!55!black}{$_{+6.1}$} & \cellcolor{parsedcell}20.3\textcolor{green!55!black}{$_{+16.4}$} & \cellcolor{parsedcell}23.4\textcolor{red!75!black}{$_{-4.7}$} & \cellcolor{parsedcell}\underline{29.7}\textcolor{green!55!black}{$_{+3.9}$} & 25.5\textcolor{green!55!black}{$_{+10.0}$} \\
 & \sTt\sFt\,MemGPT / Letta & 30.3\textcolor{green!55!black}{$_{+24.2}$} & 18.8\textcolor{green!55!black}{$_{+13.3}$} & \underline{32.8}\textcolor{green!55!black}{$_{+23.4}$} & \cellcolor{parsedcell}34.7\textcolor{green!55!black}{$_{+22.4}$} & \cellcolor{parsedcell}40.6\textcolor{green!55!black}{$_{+8.6}$} & \cellcolor{parsedcell}22.0\textcolor{green!55!black}{$_{+5.4}$} & \cellcolor{parsedcell}17.2\textcolor{green!55!black}{$_{+13.3}$} & \cellcolor{parsedcell}21.9\textcolor{red!75!black}{$_{-6.2}$} & \cellcolor{parsedcell}22.7\textcolor{red!75!black}{$_{-3.1}$} & 26.8\textcolor{green!55!black}{$_{+11.3}$} \\
 & \sTt\sFt\,Mem0 & 26.6\textcolor{green!55!black}{$_{+20.5}$} & 20.3\textcolor{green!55!black}{$_{+14.8}$} & 19.5\textcolor{green!55!black}{$_{+10.1}$} & \cellcolor{parsedcell}20.7\textcolor{green!55!black}{$_{+8.4}$} & \cellcolor{parsedcell}36.7\textcolor{green!55!black}{$_{+4.7}$} & \cellcolor{parsedcell}19.8\textcolor{green!55!black}{$_{+3.2}$} & \cellcolor{parsedcell}18.8\textcolor{green!55!black}{$_{+14.9}$} & \cellcolor{parsedcell}23.4\textcolor{red!75!black}{$_{-4.7}$} & \cellcolor{parsedcell}24.2\textcolor{red!75!black}{$_{-1.6}$} & 23.3\textcolor{green!55!black}{$_{+7.8}$} \\
 & \sTt\sGt\,Zep / Graphiti & 23.2\textcolor{green!55!black}{$_{+17.1}$} & 11.7\textcolor{green!55!black}{$_{+6.2}$} & 15.6\textcolor{green!55!black}{$_{+6.2}$} & \cellcolor{parsedcell}18.3\textcolor{green!55!black}{$_{+6.0}$} & \cellcolor{parsedcell}32.8\textcolor{green!55!black}{$_{+0.8}$} & \cellcolor{parsedcell}14.4\textcolor{red!75!black}{$_{-2.2}$} & \cellcolor{parsedcell}9.4\textcolor{green!55!black}{$_{+5.5}$} & \cellcolor{parsedcell}21.9\textcolor{red!75!black}{$_{-6.2}$} & \cellcolor{parsedcell}23.4\textcolor{red!75!black}{$_{-2.4}$} & 19.0\textcolor{green!55!black}{$_{+3.4}$} \\
 & \sTt\sGt\,A-Mem & 13.5\textcolor{green!55!black}{$_{+7.4}$} & 8.6\textcolor{green!55!black}{$_{+3.1}$} & 18.8\textcolor{green!55!black}{$_{+9.4}$} & \cellcolor{parsedcell}15.5\textcolor{green!55!black}{$_{+3.2}$} & \cellcolor{parsedcell}34.4\textcolor{green!55!black}{$_{+2.4}$} & \cellcolor{parsedcell}18.8\textcolor{green!55!black}{$_{+2.2}$} & \cellcolor{parsedcell}9.4\textcolor{green!55!black}{$_{+5.5}$} & \cellcolor{parsedcell}23.4\textcolor{red!75!black}{$_{-4.7}$} & \cellcolor{parsedcell}22.7\textcolor{red!75!black}{$_{-3.1}$} & 18.3\textcolor{green!55!black}{$_{+2.8}$} \\
 & \sTt\sGt\,Mem0$^g$ & 26.7\textcolor{green!55!black}{$_{+20.6}$} & 15.6\textcolor{green!55!black}{$_{+10.1}$} & 19.5\textcolor{green!55!black}{$_{+10.1}$} & \cellcolor{parsedcell}17.6\textcolor{green!55!black}{$_{+5.3}$} & \cellcolor{parsedcell}32.8\textcolor{green!55!black}{$_{+0.8}$} & \cellcolor{parsedcell}21.5\textcolor{green!55!black}{$_{+4.9}$} & \cellcolor{parsedcell}17.2\textcolor{green!55!black}{$_{+13.3}$} & \cellcolor{parsedcell}19.5\textcolor{red!75!black}{$_{-8.6}$} & \cellcolor{parsedcell}28.9\textcolor{green!55!black}{$_{+3.1}$} & 22.1\textcolor{green!55!black}{$_{+6.6}$} \\
 & \sTt\sGt\,G-Memory & 24.0\textcolor{green!55!black}{$_{+17.9}$} & 12.5\textcolor{green!55!black}{$_{+7.0}$} & 21.1\textcolor{green!55!black}{$_{+11.7}$} & \cellcolor{parsedcell}27.2\textcolor{green!55!black}{$_{+14.9}$} & \cellcolor{parsedcell}41.4\textcolor{green!55!black}{$_{+9.4}$} & \cellcolor{parsedcell}19.7\textcolor{green!55!black}{$_{+3.1}$} & \cellcolor{parsedcell}16.4\textcolor{green!55!black}{$_{+12.5}$} & \cellcolor{parsedcell}\underline{26.6}\textcolor{red!75!black}{$_{-1.5}$} & \cellcolor{parsedcell}25.0\textcolor{red!75!black}{$_{-0.8}$} & 23.8\textcolor{green!55!black}{$_{+8.2}$} \\
 & \sTt\sGt\,MemOS & 27.2\textcolor{green!55!black}{$_{+21.1}$} & 17.2\textcolor{green!55!black}{$_{+11.7}$} & 27.3\textcolor{green!55!black}{$_{+17.9}$} & \cellcolor{parsedcell}30.0\textcolor{green!55!black}{$_{+17.7}$} & \cellcolor{parsedcell}42.2\textcolor{green!55!black}{$_{+10.2}$} & \cellcolor{parsedcell}24.3\textcolor{green!55!black}{$_{+7.7}$} & \cellcolor{parsedcell}15.6\textcolor{green!55!black}{$_{+11.7}$} & \cellcolor{parsedcell}24.2\textcolor{red!75!black}{$_{-3.9}$} & \cellcolor{parsedcell}28.1\textcolor{green!55!black}{$_{+2.3}$} & 26.2\textcolor{green!55!black}{$_{+10.7}$} \\
 & \sTt\sHt\,HyperMem$^\dag$ & 27.6\textcolor{green!55!black}{$_{+21.5}$} & 20.3\textcolor{green!55!black}{$_{+14.8}$} & 23.4\textcolor{green!55!black}{$_{+14.0}$} & \cellcolor{parsedcell}18.7\textcolor{green!55!black}{$_{+6.4}$} & \cellcolor{parsedcell}32.8\textcolor{green!55!black}{$_{+0.8}$} & \cellcolor{parsedcell}22.9\textcolor{green!55!black}{$_{+6.3}$} & \cellcolor{parsedcell}17.2\textcolor{green!55!black}{$_{+13.3}$} & \cellcolor{parsedcell}21.1\textcolor{red!75!black}{$_{-7.0}$} & \cellcolor{parsedcell}22.7\textcolor{red!75!black}{$_{-3.1}$} & 23.0\textcolor{green!55!black}{$_{+7.4}$} \\
 & \sMt\sFt\,V-Mem & \underline{35.5}\textcolor{green!55!black}{$_{+29.4}$} & \underline{21.1}\textcolor{green!55!black}{$_{+15.6}$} & \textbf{34.4}\textcolor{green!55!black}{$_{+25.0}$} & \cellcolor{parsedcell}\underline{35.4}\textcolor{green!55!black}{$_{+23.1}$} & \cellcolor{parsedcell}\underline{43.8}\textcolor{green!55!black}{$_{+11.8}$} & \cellcolor{parsedcell}15.1\textcolor{red!75!black}{$_{-1.5}$} & \cellcolor{parsedcell}\underline{22.7}\textcolor{green!55!black}{$_{+18.8}$} & \cellcolor{parsedcell}22.7\textcolor{red!75!black}{$_{-5.4}$} & \cellcolor{parsedcell}22.7\textcolor{red!75!black}{$_{-3.1}$} & \underline{28.2}\textcolor{green!55!black}{$_{+12.6}$} \\
 & \sMt\sHt\,MAGE & 27.0\textcolor{green!55!black}{$_{+20.9}$} & 12.5\textcolor{green!55!black}{$_{+7.0}$} & 22.7\textcolor{green!55!black}{$_{+13.3}$} & \cellcolor{parsedcell}34.8\textcolor{green!55!black}{$_{+22.5}$} & \cellcolor{parsedcell}41.4\textcolor{green!55!black}{$_{+9.4}$} & \cellcolor{parsedcell}20.8\textcolor{green!55!black}{$_{+4.2}$} & \cellcolor{parsedcell}17.2\textcolor{green!55!black}{$_{+13.3}$} & \cellcolor{parsedcell}25.0\textcolor{red!75!black}{$_{-3.1}$} & \cellcolor{parsedcell}25.0\textcolor{red!75!black}{$_{-0.8}$} & 25.2\textcolor{green!55!black}{$_{+9.6}$} \\
 & \sOt\sFt\,Omni-SimpleMem & 31.1\textcolor{green!55!black}{$_{+25.0}$} & 14.1\textcolor{green!55!black}{$_{+8.6}$} & 29.7\textcolor{green!55!black}{$_{+20.3}$} & \cellcolor{parsedcell}25.4\textcolor{green!55!black}{$_{+13.1}$} & \cellcolor{parsedcell}39.1\textcolor{green!55!black}{$_{+7.1}$} & \cellcolor{parsedcell}17.4\textcolor{green!55!black}{$_{+0.8}$} & \cellcolor{parsedcell}20.3\textcolor{green!55!black}{$_{+16.4}$} & \cellcolor{parsedcell}25.8\textcolor{red!75!black}{$_{-2.3}$} & \cellcolor{parsedcell}25.0\textcolor{red!75!black}{$_{-0.8}$} & 25.3\textcolor{green!55!black}{$_{+9.8}$} \\
 & \sOt\sGt\,M3-Agent & 24.6\textcolor{green!55!black}{$_{+18.5}$} & 14.1\textcolor{green!55!black}{$_{+8.6}$} & 20.3\textcolor{green!55!black}{$_{+10.9}$} & \cellcolor{parsedcell}22.6\textcolor{green!55!black}{$_{+10.3}$} & \cellcolor{parsedcell}33.6\textcolor{green!55!black}{$_{+1.6}$} & \cellcolor{parsedcell}\textbf{25.2}\textcolor{green!55!black}{$_{+8.6}$} & \cellcolor{parsedcell}17.2\textcolor{green!55!black}{$_{+13.3}$} & \cellcolor{parsedcell}25.0\textcolor{red!75!black}{$_{-3.1}$} & \cellcolor{parsedcell}25.8\textcolor{gray}{$_{\pm0.0}$} & 23.2\textcolor{green!55!black}{$_{+7.6}$} \\
 \rowcolor{ourrow} & \sOt\sHt\,\textbf{SuperMem} & \textbf{37.8}\textcolor{green!55!black}{$_{+31.7}$} & \textbf{23.4}\textcolor{green!55!black}{$_{+17.9}$} & 31.2\textcolor{green!55!black}{$_{+21.8}$} & \cellcolor{parsedours}\textbf{48.3}\textcolor{green!55!black}{$_{+36.0}$} & \cellcolor{parsedours}\textbf{49.2}\textcolor{green!55!black}{$_{+17.2}$} & \cellcolor{parsedours}\underline{25.1}\textcolor{green!55!black}{$_{+8.5}$} & \cellcolor{parsedours}\textbf{23.4}\textcolor{green!55!black}{$_{+19.5}$} & \cellcolor{parsedours}\textbf{30.5}\textcolor{green!55!black}{$_{+2.4}$} & \cellcolor{parsedours}\textbf{31.2}\textcolor{green!55!black}{$_{+5.4}$} & \textbf{33.3}\textcolor{green!55!black}{$_{+17.8}$} \\
\midrule
\multirow{15}{*}{\modelcell{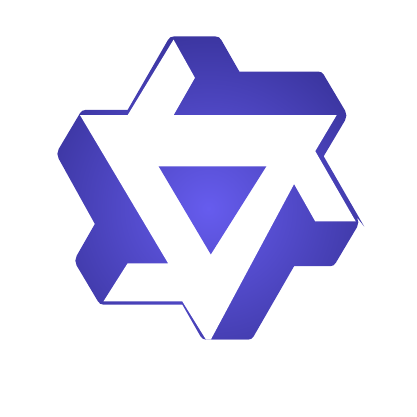}{Qwen3.7 Flash}{\chText{mText}\chImg{mImg}\chFile{mOff}\chVid{mVid}\chAud{mOff}\chOut}{\$0.03/\$0.13 per 1M}{1M}{Jul 2026}{\frow{Text}{\chText{mText}\fto \chText{mText}}{\fnat}\frow{MM}{\chImg{mImg}\fto \chImg{mImg}}{\fnat}\frow{Doc}{\chFile{mOff}\fto \chImg{mImg}}{\fvia{render}}\frow{Omni}{\chVid{mVid}\chAud{mOff}\fto \chVid{mVid}\chText{mText}}{\fvia{ASR}}}}
 & \snone\snone\,No memory & 18.0 & 8.6 & 4.7 & \cellcolor{parsedcell}17.1 & \cellcolor{parsedcell}24.2 & \cellcolor{parsedcell}10.8 & \cellcolor{parsedcell}0.8 & \cellcolor{parsedcell}16.4 & \cellcolor{parsedcell}29.7 & 14.5 \\
 & \sTt\sFt\,BM25$^\dag$ & \underline{44.8}\textcolor{green!55!black}{$_{+26.8}$} & 22.7\textcolor{green!55!black}{$_{+14.1}$} & 15.6\textcolor{green!55!black}{$_{+10.9}$} & \cellcolor{parsedcell}25.0\textcolor{green!55!black}{$_{+7.9}$} & \cellcolor{parsedcell}28.9\textcolor{green!55!black}{$_{+4.7}$} & \cellcolor{parsedcell}14.5\textcolor{green!55!black}{$_{+3.7}$} & \cellcolor{parsedcell}18.8\textcolor{green!55!black}{$_{+18.0}$} & \cellcolor{parsedcell}10.2\textcolor{red!75!black}{$_{-6.2}$} & \cellcolor{parsedcell}25.8\textcolor{red!75!black}{$_{-3.9}$} & 22.9\textcolor{green!55!black}{$_{+8.4}$} \\
 & \sTt\sFt\,MemGPT / Letta & 37.0\textcolor{green!55!black}{$_{+19.0}$} & 25.0\textcolor{green!55!black}{$_{+16.4}$} & 22.7\textcolor{green!55!black}{$_{+18.0}$} & \cellcolor{parsedcell}36.2\textcolor{green!55!black}{$_{+19.1}$} & \cellcolor{parsedcell}28.1\textcolor{green!55!black}{$_{+3.9}$} & \cellcolor{parsedcell}15.7\textcolor{green!55!black}{$_{+4.9}$} & \cellcolor{parsedcell}15.6\textcolor{green!55!black}{$_{+14.8}$} & \cellcolor{parsedcell}\underline{19.5}\textcolor{green!55!black}{$_{+3.1}$} & \cellcolor{parsedcell}26.6\textcolor{red!75!black}{$_{-3.1}$} & 25.2\textcolor{green!55!black}{$_{+10.7}$} \\
 & \sTt\sFt\,Mem0 & 41.1\textcolor{green!55!black}{$_{+23.1}$} & 25.8\textcolor{green!55!black}{$_{+17.2}$} & 15.6\textcolor{green!55!black}{$_{+10.9}$} & \cellcolor{parsedcell}29.1\textcolor{green!55!black}{$_{+12.0}$} & \cellcolor{parsedcell}26.6\textcolor{green!55!black}{$_{+2.4}$} & \cellcolor{parsedcell}12.9\textcolor{green!55!black}{$_{+2.1}$} & \cellcolor{parsedcell}16.4\textcolor{green!55!black}{$_{+15.6}$} & \cellcolor{parsedcell}14.1\textcolor{red!75!black}{$_{-2.3}$} & \cellcolor{parsedcell}24.2\textcolor{red!75!black}{$_{-5.5}$} & 22.9\textcolor{green!55!black}{$_{+8.4}$} \\
 & \sTt\sGt\,Zep / Graphiti & 23.4\textcolor{green!55!black}{$_{+5.4}$} & 13.3\textcolor{green!55!black}{$_{+4.7}$} & 6.2\textcolor{green!55!black}{$_{+1.5}$} & \cellcolor{parsedcell}20.1\textcolor{green!55!black}{$_{+3.0}$} & \cellcolor{parsedcell}19.5\textcolor{red!75!black}{$_{-4.7}$} & \cellcolor{parsedcell}9.0\textcolor{red!75!black}{$_{-1.8}$} & \cellcolor{parsedcell}5.5\textcolor{green!55!black}{$_{+4.7}$} & \cellcolor{parsedcell}11.7\textcolor{red!75!black}{$_{-4.7}$} & \cellcolor{parsedcell}23.4\textcolor{red!75!black}{$_{-6.3}$} & 14.7\textcolor{green!55!black}{$_{+0.2}$} \\
 & \sTt\sGt\,A-Mem & 25.5\textcolor{green!55!black}{$_{+7.5}$} & 16.4\textcolor{green!55!black}{$_{+7.8}$} & 5.5\textcolor{green!55!black}{$_{+0.8}$} & \cellcolor{parsedcell}20.6\textcolor{green!55!black}{$_{+3.5}$} & \cellcolor{parsedcell}10.2\textcolor{red!75!black}{$_{-14.0}$} & \cellcolor{parsedcell}12.6\textcolor{green!55!black}{$_{+1.8}$} & \cellcolor{parsedcell}10.2\textcolor{green!55!black}{$_{+9.4}$} & \cellcolor{parsedcell}12.5\textcolor{red!75!black}{$_{-3.9}$} & \cellcolor{parsedcell}\underline{30.5}\textcolor{green!55!black}{$_{+0.8}$} & 16.0\textcolor{green!55!black}{$_{+1.5}$} \\
 & \sTt\sGt\,Mem0$^g$ & 32.4\textcolor{green!55!black}{$_{+14.4}$} & 23.4\textcolor{green!55!black}{$_{+14.8}$} & 12.5\textcolor{green!55!black}{$_{+7.8}$} & \cellcolor{parsedcell}21.7\textcolor{green!55!black}{$_{+4.6}$} & \cellcolor{parsedcell}26.6\textcolor{green!55!black}{$_{+2.4}$} & \cellcolor{parsedcell}14.4\textcolor{green!55!black}{$_{+3.6}$} & \cellcolor{parsedcell}15.6\textcolor{green!55!black}{$_{+14.8}$} & \cellcolor{parsedcell}18.8\textcolor{green!55!black}{$_{+2.4}$} & \cellcolor{parsedcell}25.8\textcolor{red!75!black}{$_{-3.9}$} & 21.2\textcolor{green!55!black}{$_{+6.8}$} \\
 & \sTt\sGt\,G-Memory & 35.2\textcolor{green!55!black}{$_{+17.2}$} & 17.2\textcolor{green!55!black}{$_{+8.6}$} & 13.3\textcolor{green!55!black}{$_{+8.6}$} & \cellcolor{parsedcell}34.9\textcolor{green!55!black}{$_{+17.8}$} & \cellcolor{parsedcell}28.1\textcolor{green!55!black}{$_{+3.9}$} & \cellcolor{parsedcell}18.2\textcolor{green!55!black}{$_{+7.4}$} & \cellcolor{parsedcell}14.8\textcolor{green!55!black}{$_{+14.0}$} & \cellcolor{parsedcell}13.3\textcolor{red!75!black}{$_{-3.1}$} & \cellcolor{parsedcell}21.9\textcolor{red!75!black}{$_{-7.8}$} & 21.9\textcolor{green!55!black}{$_{+7.4}$} \\
 & \sTt\sGt\,MemOS & 39.6\textcolor{green!55!black}{$_{+21.6}$} & 25.8\textcolor{green!55!black}{$_{+17.2}$} & 20.3\textcolor{green!55!black}{$_{+15.6}$} & \cellcolor{parsedcell}\underline{45.8}\textcolor{green!55!black}{$_{+28.7}$} & \cellcolor{parsedcell}\underline{34.4}\textcolor{green!55!black}{$_{+10.2}$} & \cellcolor{parsedcell}19.2\textcolor{green!55!black}{$_{+8.4}$} & \cellcolor{parsedcell}9.4\textcolor{green!55!black}{$_{+8.6}$} & \cellcolor{parsedcell}17.2\textcolor{green!55!black}{$_{+0.8}$} & \cellcolor{parsedcell}25.0\textcolor{red!75!black}{$_{-4.7}$} & \underline{26.3}\textcolor{green!55!black}{$_{+11.8}$} \\
 & \sTt\sHt\,HyperMem$^\dag$ & 38.0\textcolor{green!55!black}{$_{+20.0}$} & 23.4\textcolor{green!55!black}{$_{+14.8}$} & 17.2\textcolor{green!55!black}{$_{+12.5}$} & \cellcolor{parsedcell}24.0\textcolor{green!55!black}{$_{+6.9}$} & \cellcolor{parsedcell}25.8\textcolor{green!55!black}{$_{+1.6}$} & \cellcolor{parsedcell}16.5\textcolor{green!55!black}{$_{+5.7}$} & \cellcolor{parsedcell}14.8\textcolor{green!55!black}{$_{+14.0}$} & \cellcolor{parsedcell}9.4\textcolor{red!75!black}{$_{-7.0}$} & \cellcolor{parsedcell}22.7\textcolor{red!75!black}{$_{-7.0}$} & 21.3\textcolor{green!55!black}{$_{+6.8}$} \\
 & \sMt\sFt\,V-Mem & 43.0\textcolor{green!55!black}{$_{+25.0}$} & \underline{34.4}\textcolor{green!55!black}{$_{+25.8}$} & \underline{25.0}\textcolor{green!55!black}{$_{+20.3}$} & 43.4\textcolor{green!55!black}{$_{+26.3}$} & 26.6\textcolor{green!55!black}{$_{+2.4}$} & \cellcolor{parsedcell}12.7\textcolor{green!55!black}{$_{+1.9}$} & \cellcolor{parsedcell}\underline{21.1}\textcolor{green!55!black}{$_{+20.3}$} & \cellcolor{parsedcell}1.6\textcolor{red!75!black}{$_{-14.8}$} & \cellcolor{parsedcell}22.7\textcolor{red!75!black}{$_{-7.0}$} & 25.6\textcolor{green!55!black}{$_{+11.1}$} \\
 & \sMt\sHt\,MAGE & 37.0\textcolor{green!55!black}{$_{+19.0}$} & 20.3\textcolor{green!55!black}{$_{+11.7}$} & 14.1\textcolor{green!55!black}{$_{+9.4}$} & 42.5\textcolor{green!55!black}{$_{+25.4}$} & 27.3\textcolor{green!55!black}{$_{+3.1}$} & \cellcolor{parsedcell}17.9\textcolor{green!55!black}{$_{+7.1}$} & \cellcolor{parsedcell}15.6\textcolor{green!55!black}{$_{+14.8}$} & \cellcolor{parsedcell}14.1\textcolor{red!75!black}{$_{-2.3}$} & \cellcolor{parsedcell}22.7\textcolor{red!75!black}{$_{-7.0}$} & 23.5\textcolor{green!55!black}{$_{+9.0}$} \\
 & \sOt\sFt\,Omni-SimpleMem & 38.5\textcolor{green!55!black}{$_{+20.5}$} & 18.8\textcolor{green!55!black}{$_{+10.2}$} & 20.3\textcolor{green!55!black}{$_{+15.6}$} & 25.0\textcolor{green!55!black}{$_{+7.9}$} & 16.4\textcolor{red!75!black}{$_{-7.8}$} & \cellcolor{parsedcell}0.8\textcolor{red!75!black}{$_{-10.0}$} & \cellcolor{parsedcell}19.5\textcolor{green!55!black}{$_{+18.7}$} & \cellcolor{parsedcell}1.6\textcolor{red!75!black}{$_{-14.8}$} & \cellcolor{parsedcell}27.3\textcolor{red!75!black}{$_{-2.4}$} & 18.7\textcolor{green!55!black}{$_{+4.2}$} \\
 & \sOt\sGt\,M3-Agent & 34.3\textcolor{green!55!black}{$_{+16.3}$} & 20.3\textcolor{green!55!black}{$_{+11.7}$} & 16.4\textcolor{green!55!black}{$_{+11.7}$} & 22.0\textcolor{green!55!black}{$_{+4.9}$} & 21.9\textcolor{red!75!black}{$_{-2.3}$} & \cellcolor{parsedcell}\underline{36.9}\textcolor{green!55!black}{$_{+26.1}$} & \cellcolor{parsedcell}16.4\textcolor{green!55!black}{$_{+15.6}$} & \cellcolor{parsedcell}8.6\textcolor{red!75!black}{$_{-7.8}$} & \cellcolor{parsedcell}29.7\textcolor{gray}{$_{\pm0.0}$} & 22.9\textcolor{green!55!black}{$_{+8.5}$} \\
 \rowcolor{ourrow} & \sOt\sHt\,\textbf{SuperMem} & \textbf{52.7}\textcolor{green!55!black}{$_{+34.7}$} & \textbf{35.9}\textcolor{green!55!black}{$_{+27.3}$} & \textbf{28.1}\textcolor{green!55!black}{$_{+23.4}$} & \textbf{58.3}\textcolor{green!55!black}{$_{+41.2}$} & \textbf{55.5}\textcolor{green!55!black}{$_{+31.3}$} & \cellcolor{parsedours}\textbf{48.0}\textcolor{green!55!black}{$_{+37.2}$} & \cellcolor{parsedours}\textbf{21.9}\textcolor{green!55!black}{$_{+21.1}$} & \cellcolor{parsedours}\textbf{21.1}\textcolor{green!55!black}{$_{+4.7}$} & \cellcolor{parsedours}\textbf{31.2}\textcolor{green!55!black}{$_{+1.5}$} & \textbf{39.2}\textcolor{green!55!black}{$_{+24.7}$} \\
\midrule
\multirow{15}{*}{\modelcell{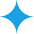}{\begin{tabular}[t]{@{}l@{}}Gemini 2.5\\Flash Lite\end{tabular}}{\chText{mText}\chImg{mImg}\chFile{mFile}\chVid{mVid}\chAud{mAud}\chOut}{\$0.10/\$0.40 per 1M}{1M}{Jul 2025}{\frow{Text}{\chText{mText}\fto \chText{mText}}{\fnat}\frow{MM}{\chImg{mImg}\fto \chImg{mImg}}{\fnat}\frow{Doc}{\chFile{mFile}\fto \chFile{mFile}}{\fnat}\frow{Omni}{\chVid{mVid}\chAud{mAud}\fto \chVid{mVid}\chAud{mAud}}{\fnat}}}
 & \snone\snone\,No memory & 21.0 & 7.0 & 2.3 & \cellcolor{parsedcell}22.3 & \cellcolor{parsedcell}44.5 & \cellcolor{parsedcell}17.3 & \cellcolor{parsedcell}3.9 & \cellcolor{parsedcell}21.1 & \cellcolor{parsedcell}22.7 & 18.0 \\
 & \sTt\sFt\,BM25$^\dag$ & \underline{44.7}\textcolor{green!55!black}{$_{+23.7}$} & 21.9\textcolor{green!55!black}{$_{+14.9}$} & 16.4\textcolor{green!55!black}{$_{+14.1}$} & \cellcolor{parsedcell}25.1\textcolor{green!55!black}{$_{+2.8}$} & \cellcolor{parsedcell}34.4\textcolor{red!75!black}{$_{-10.1}$} & \cellcolor{parsedcell}18.8\textcolor{green!55!black}{$_{+1.5}$} & \cellcolor{parsedcell}17.2\textcolor{green!55!black}{$_{+13.3}$} & \cellcolor{parsedcell}21.1\textcolor{gray}{$_{\pm0.0}$} & \cellcolor{parsedcell}25.0\textcolor{green!55!black}{$_{+2.3}$} & 25.0\textcolor{green!55!black}{$_{+6.9}$} \\
 & \sTt\sFt\,MemGPT / Letta & 40.8\textcolor{green!55!black}{$_{+19.8}$} & 20.3\textcolor{green!55!black}{$_{+13.3}$} & 25.8\textcolor{green!55!black}{$_{+23.5}$} & \cellcolor{parsedcell}43.7\textcolor{green!55!black}{$_{+21.4}$} & \cellcolor{parsedcell}35.9\textcolor{red!75!black}{$_{-8.6}$} & \cellcolor{parsedcell}16.6\textcolor{red!75!black}{$_{-0.7}$} & \cellcolor{parsedcell}13.3\textcolor{green!55!black}{$_{+9.4}$} & \cellcolor{parsedcell}21.9\textcolor{green!55!black}{$_{+0.8}$} & \cellcolor{parsedcell}15.6\textcolor{red!75!black}{$_{-7.1}$} & 26.0\textcolor{green!55!black}{$_{+8.0}$} \\
 & \sTt\sFt\,Mem0 & 35.8\textcolor{green!55!black}{$_{+14.8}$} & 25.0\textcolor{green!55!black}{$_{+18.0}$} & 14.1\textcolor{green!55!black}{$_{+11.8}$} & \cellcolor{parsedcell}24.7\textcolor{green!55!black}{$_{+2.4}$} & \cellcolor{parsedcell}31.2\textcolor{red!75!black}{$_{-13.3}$} & \cellcolor{parsedcell}10.2\textcolor{red!75!black}{$_{-7.1}$} & \cellcolor{parsedcell}18.0\textcolor{green!55!black}{$_{+14.1}$} & \cellcolor{parsedcell}24.2\textcolor{green!55!black}{$_{+3.1}$} & \cellcolor{parsedcell}21.1\textcolor{red!75!black}{$_{-1.6}$} & 22.7\textcolor{green!55!black}{$_{+4.7}$} \\
 & \sTt\sGt\,Zep / Graphiti & 18.7\textcolor{red!75!black}{$_{-2.3}$} & 10.9\textcolor{green!55!black}{$_{+3.9}$} & 9.4\textcolor{green!55!black}{$_{+7.1}$} & \cellcolor{parsedcell}16.3\textcolor{red!75!black}{$_{-6.0}$} & \cellcolor{parsedcell}28.1\textcolor{red!75!black}{$_{-16.4}$} & \cellcolor{parsedcell}7.4\textcolor{red!75!black}{$_{-9.9}$} & \cellcolor{parsedcell}6.2\textcolor{green!55!black}{$_{+2.3}$} & \cellcolor{parsedcell}22.7\textcolor{green!55!black}{$_{+1.6}$} & \cellcolor{parsedcell}18.8\textcolor{red!75!black}{$_{-3.9}$} & 15.4\textcolor{red!75!black}{$_{-2.6}$} \\
 & \sTt\sGt\,A-Mem & 23.3\textcolor{green!55!black}{$_{+2.3}$} & 14.8\textcolor{green!55!black}{$_{+7.8}$} & 11.7\textcolor{green!55!black}{$_{+9.4}$} & \cellcolor{parsedcell}18.7\textcolor{red!75!black}{$_{-3.6}$} & \cellcolor{parsedcell}27.3\textcolor{red!75!black}{$_{-17.2}$} & \cellcolor{parsedcell}12.7\textcolor{red!75!black}{$_{-4.6}$} & \cellcolor{parsedcell}10.9\textcolor{green!55!black}{$_{+7.0}$} & \cellcolor{parsedcell}20.3\textcolor{red!75!black}{$_{-0.8}$} & \cellcolor{parsedcell}21.1\textcolor{red!75!black}{$_{-1.6}$} & 17.9\textcolor{red!75!black}{$_{-0.1}$} \\
 & \sTt\sGt\,Mem0$^g$ & 21.1\textcolor{green!55!black}{$_{+0.1}$} & 20.3\textcolor{green!55!black}{$_{+13.3}$} & 16.4\textcolor{green!55!black}{$_{+14.1}$} & \cellcolor{parsedcell}16.2\textcolor{red!75!black}{$_{-6.1}$} & \cellcolor{parsedcell}28.1\textcolor{red!75!black}{$_{-16.4}$} & \cellcolor{parsedcell}12.7\textcolor{red!75!black}{$_{-4.6}$} & \cellcolor{parsedcell}14.1\textcolor{green!55!black}{$_{+10.2}$} & \cellcolor{parsedcell}18.8\textcolor{red!75!black}{$_{-2.3}$} & \cellcolor{parsedcell}17.2\textcolor{red!75!black}{$_{-5.5}$} & 18.3\textcolor{green!55!black}{$_{+0.3}$} \\
 & \sTt\sGt\,G-Memory & 33.8\textcolor{green!55!black}{$_{+12.8}$} & 21.1\textcolor{green!55!black}{$_{+14.1}$} & 21.1\textcolor{green!55!black}{$_{+18.8}$} & \cellcolor{parsedcell}37.1\textcolor{green!55!black}{$_{+14.8}$} & \cellcolor{parsedcell}41.4\textcolor{red!75!black}{$_{-3.1}$} & \cellcolor{parsedcell}19.0\textcolor{green!55!black}{$_{+1.7}$} & \cellcolor{parsedcell}14.1\textcolor{green!55!black}{$_{+10.2}$} & \cellcolor{parsedcell}25.8\textcolor{green!55!black}{$_{+4.7}$} & \cellcolor{parsedcell}15.6\textcolor{red!75!black}{$_{-7.1}$} & 25.4\textcolor{green!55!black}{$_{+7.4}$} \\
 & \sTt\sGt\,MemOS & 39.8\textcolor{green!55!black}{$_{+18.8}$} & 21.9\textcolor{green!55!black}{$_{+14.9}$} & 21.1\textcolor{green!55!black}{$_{+18.8}$} & \cellcolor{parsedcell}42.5\textcolor{green!55!black}{$_{+20.2}$} & \cellcolor{parsedcell}40.6\textcolor{red!75!black}{$_{-3.9}$} & \cellcolor{parsedcell}19.1\textcolor{green!55!black}{$_{+1.8}$} & \cellcolor{parsedcell}12.5\textcolor{green!55!black}{$_{+8.6}$} & \cellcolor{parsedcell}14.8\textcolor{red!75!black}{$_{-6.3}$} & \cellcolor{parsedcell}21.9\textcolor{red!75!black}{$_{-0.8}$} & 26.0\textcolor{green!55!black}{$_{+8.0}$} \\
 & \sTt\sHt\,HyperMem$^\dag$ & 34.1\textcolor{green!55!black}{$_{+13.1}$} & 24.2\textcolor{green!55!black}{$_{+17.2}$} & 10.9\textcolor{green!55!black}{$_{+8.6}$} & \cellcolor{parsedcell}27.9\textcolor{green!55!black}{$_{+5.6}$} & \cellcolor{parsedcell}37.5\textcolor{red!75!black}{$_{-7.0}$} & \cellcolor{parsedcell}13.9\textcolor{red!75!black}{$_{-3.4}$} & \cellcolor{parsedcell}14.1\textcolor{green!55!black}{$_{+10.2}$} & \cellcolor{parsedcell}21.1\textcolor{gray}{$_{\pm0.0}$} & \cellcolor{parsedcell}26.6\textcolor{green!55!black}{$_{+3.9}$} & 23.4\textcolor{green!55!black}{$_{+5.4}$} \\
 & \sMt\sFt\,V-Mem & 44.5\textcolor{green!55!black}{$_{+23.5}$} & \underline{25.8}\textcolor{green!55!black}{$_{+18.8}$} & \underline{31.2}\textcolor{green!55!black}{$_{+28.9}$} & 42.0\textcolor{green!55!black}{$_{+19.7}$} & 38.3\textcolor{red!75!black}{$_{-6.2}$} & 17.2\textcolor{red!75!black}{$_{-0.1}$} & \cellcolor{parsedcell}21.9\textcolor{green!55!black}{$_{+18.0}$} & \cellcolor{parsedcell}21.1\textcolor{gray}{$_{\pm0.0}$} & \cellcolor{parsedcell}\underline{28.9}\textcolor{green!55!black}{$_{+6.2}$} & \underline{30.1}\textcolor{green!55!black}{$_{+12.1}$} \\
 & \sMt\sHt\,MAGE & 34.9\textcolor{green!55!black}{$_{+13.9}$} & 21.1\textcolor{green!55!black}{$_{+14.1}$} & 20.3\textcolor{green!55!black}{$_{+18.0}$} & \underline{43.9}\textcolor{green!55!black}{$_{+21.6}$} & 40.6\textcolor{red!75!black}{$_{-3.9}$} & 17.5\textcolor{green!55!black}{$_{+0.2}$} & \cellcolor{parsedcell}14.1\textcolor{green!55!black}{$_{+10.2}$} & \cellcolor{parsedcell}25.0\textcolor{green!55!black}{$_{+3.9}$} & \cellcolor{parsedcell}19.5\textcolor{red!75!black}{$_{-3.2}$} & 26.3\textcolor{green!55!black}{$_{+8.3}$} \\
 & \sOt\sFt\,Omni-SimpleMem & 40.9\textcolor{green!55!black}{$_{+19.9}$} & 20.3\textcolor{green!55!black}{$_{+13.3}$} & 21.9\textcolor{green!55!black}{$_{+19.6}$} & 32.5\textcolor{green!55!black}{$_{+10.2}$} & \underline{46.1}\textcolor{green!55!black}{$_{+1.6}$} & 8.7\textcolor{red!75!black}{$_{-8.6}$} & \underline{22.7}\textcolor{green!55!black}{$_{+18.8}$} & 19.5\textcolor{red!75!black}{$_{-1.6}$} & 21.9\textcolor{red!75!black}{$_{-0.8}$} & 26.1\textcolor{green!55!black}{$_{+8.0}$} \\
 & \sOt\sGt\,M3-Agent & 34.0\textcolor{green!55!black}{$_{+13.0}$} & 21.1\textcolor{green!55!black}{$_{+14.1}$} & 21.1\textcolor{green!55!black}{$_{+18.8}$} & 31.2\textcolor{green!55!black}{$_{+8.9}$} & 31.2\textcolor{red!75!black}{$_{-13.3}$} & \underline{50.0}\textcolor{green!55!black}{$_{+32.7}$} & 17.2\textcolor{green!55!black}{$_{+13.3}$} & \underline{26.6}\textcolor{green!55!black}{$_{+5.5}$} & 27.3\textcolor{green!55!black}{$_{+4.6}$} & 28.9\textcolor{green!55!black}{$_{+10.8}$} \\
 \rowcolor{ourrow} & \sOt\sHt\,\textbf{SuperMem} & \textbf{46.1}\textcolor{green!55!black}{$_{+25.1}$} & \textbf{33.6}\textcolor{green!55!black}{$_{+26.6}$} & \textbf{32.0}\textcolor{green!55!black}{$_{+29.7}$} & \textbf{49.3}\textcolor{green!55!black}{$_{+27.0}$} & \textbf{59.4}\textcolor{green!55!black}{$_{+14.9}$} & \textbf{57.4}\textcolor{green!55!black}{$_{+40.1}$} & \textbf{24.2}\textcolor{green!55!black}{$_{+20.3}$} & \textbf{27.3}\textcolor{green!55!black}{$_{+6.2}$} & \textbf{29.7}\textcolor{green!55!black}{$_{+7.0}$} & \textbf{39.9}\textcolor{green!55!black}{$_{+21.9}$} \\
\bottomrule
\end{tabular}
}
\end{table}

\section{Experiments}
\label{sec:experiments}

We ask ten RQs: \textbf{RQ1:} Does SuperMem outperform all baselines? \textbf{RQ2:} Does each module help? \textbf{RQ3--RQ5:} How does each module work? \textbf{RQ6:} Is it efficient? \textbf{RQ7:} Is it robust? \textbf{RQ8:} Does it beat a hierarchical graph? \textbf{RQ9:} Does it generalize to frontier backbones? \textbf{RQ10:} On a real case?

\subsection{Experimental Setup}
\label{sec:setup}

\textbf{Datasets and Evaluation Metrics.} Nine public benchmarks form three blocks by evidence modality (\mbox{Appendix~\ref{app:bench}}): \textbf{(A) Text}: \mbox{LoCoMo}~\citep{locomo}, \mbox{LongMemEval}~\citep{longmemeval} and \mbox{MemoryAgentBench}~\citep{memoryagentbench}; \textbf{(B) MM}: \mbox{Mem-Gallery}~\citep{Mem-Gallery}, \mbox{MemEye}~\citep{MemEye} and \mbox{LongDocURL}~\citep{LongDocURL}; \textbf{(C) Omni}: \mbox{M3-Bench-robot}~\citep{M3-Agent}, \mbox{OmniVideoBench}~\citep{OmniVideoBench} and \mbox{LVOmniBench}~\citep{LVOmniBench}; metrics are F1 or accuracy.

\textbf{Baselines and Ablations.} Besides No memory, we compare $13$ memory baselines by store modality (Appendix~\ref{app:baselines}): \textbf{(a) text-adapted}: BM25, MemGPT/Letta, Mem0, Zep/Graphiti, \mbox{A-Mem}, Mem0$^g$, G-Memory, MemOS and HyperMem; \textbf{(b) vision-native}: V-Mem and MAGE; \textbf{(c) native all-modal}: \mbox{Omni-SimpleMem} and M3-Agent. The three ablations each switch off one module (Appendix~\ref{app:abl}).

\textbf{Implementation Details.} All rows share one harness, the encoder $\phi$ (\texttt{gemini-embedding-2}, $d{=}3072$) and three frozen backbones $f$ at temperature $0$: \texttt{gpt-oss-20b} (text), \texttt{qwen3.7-flash} ($+$image, video) and \texttt{gemini-2.5-flash-lite} ($+$audio, file). SuperMem keeps one frozen configuration (Table~\ref{tab:supermem-knobs}). RQ2--RQ8 use the Gemini backbone and add R@5, the share of gold evidence units in the top five, and Own@1, whether the top unit comes from the question's episode.

\subsection{Main Results (RQ1)}
\label{sec:rq1}

\begin{wrapfigure}[15]{r}{0.38\textwidth}
\centering
\setlength{\abovecaptionskip}{6.51pt}%
\includegraphics[trim=3.78 0.66 5.58 0.70,clip]{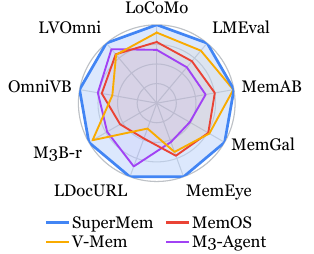}%
\caption{\textbf{Main results} averaged over backbones; axes rescaled to best row.}
\label{fig:rq1}
\end{wrapfigure}
As shown in Table~\ref{tab:main} and Figure~\ref{fig:rq1}, SuperMem has the best average on every backbone, $33.3$, $39.2$ and $39.9$ against $28.2$, $26.3$ and $30.1$ for the best baseline, and over backbones the best row on all nine benchmarks. Figure~\ref{fig:rq1} averages each benchmark over backbones, scales it by the best row and draws the strongest row of each store family: MemOS, V-Mem and M3-Agent. \textbf{The margin is widest on media evidence}: $+21.1$ on MemEye with Qwen, and it leads all nine Omni cells. \textbf{Structure and native modality are complementary}: the text hypergraph HyperMem averages $22.5$ and the flat vision-native V-Mem $28.0$; SuperMem with both reaches $37.5$. It leads Text, MM and Omni, whose best baselines are V-Mem, MemOS and M3-Agent, so no single baseline leads in every block (see Table~\ref{tab:exp-blocks}).

\subsection{Ablation Study (RQ2)}
\label{sec:rq2}

\begin{table}[t]
\centering
\setlength{\abovecaptionskip}{0pt}
\caption{\textbf{Ablation of SuperMem's three modules} (\texttt{gemini-2.5-flash-lite}). Accuracy is the mean of three draws per block of Table~\ref{tab:main}; subscripts: change from the full model; $\equiv$: unchanged.}
\vspace{2mm}
\label{tab:ablation}
\footnotesize
\newcommand{\ablrows}{%
\toprule
 & \multicolumn{3}{c}{\textbf{Accuracy by block}} & \multicolumn{2}{c}{\textbf{Retrieval}} & \multicolumn{2}{c}{\textbf{8$\times$ writes}} \\
\cmidrule(lr){2-4}\cmidrule(lr){5-6}\cmidrule(lr){7-8}
\textbf{Variant} & Text & MM & Omni & R@5 & Own@1 & $\Delta$R@5 & Store \\
\midrule
\rowcolor{ourrow} \textbf{SuperMem} (full) & 37.2 & 55.8 & 23.2 & 86.6 & 78.4 & $\pm0.0$ & $1.0\times$ \\
\quad w/o omni-native nodes & $\equiv$ & 34.2\textcolor{red!75!black}{$_{-21.7}$} & 22.8\textcolor{red!75!black}{$_{-0.4}$} & 82.1\textcolor{red!75!black}{$_{-4.5}$} & 71.7\textcolor{red!75!black}{$_{-6.6}$} & $\pm0.0$ & $1.0\times$ \\
\quad w/o joint cross-modal recall & $\equiv$ & 50.5\textcolor{red!75!black}{$_{-5.3}$} & 22.8\textcolor{red!75!black}{$_{-0.4}$} & 81.4\textcolor{red!75!black}{$_{-5.1}$} & 71.2\textcolor{red!75!black}{$_{-7.2}$} & $\pm0.0$ & $1.0\times$ \\
\quad w/o conservative consolidation & $\equiv$ & $\equiv$ & $\equiv$ & $\equiv$ & $\equiv$ & \textcolor{red!75!black}{$-26.4$} & \textcolor{red!75!black}{$8.0\times$} \\
\bottomrule
}%
\sbox0{\setlength{\tabcolsep}{0pt}\begin{tabular}{l ccc cc cc}\ablrows\end{tabular}}%
\setlength{\tabcolsep}{\dimexpr(\textwidth-\wd0)/16\relax}\typeout{ABLSEP \the\tabcolsep}%
\sbox0{\begin{tabular}{l ccc cc cc}\ablrows\end{tabular}}\typeout{ABLWIDTH \the\wd0\space of \the\textwidth}%
\usebox0
\end{table}

Table~\ref{tab:ablation} switches off one module at a time. \textbf{Omni-native nodes carry the MM block}: replacing every media node by its rendering $r(m)$ costs $21.7$ points on MM, $4.5$ R@5 and $6.6$ Own@1, while the text block, which holds no media, is unchanged. \textbf{Joint cross-modal recall reaches the stored media}: scoring edges by text alone costs $5.3$ points on MM and the largest retrieval drops ($5.1$ R@5, $7.2$ Own@1), and neither variant beats the full model on any set (Table~\ref{tab:exp-ret}). \textbf{Conservative consolidation is free and prevents crowding}: it changes no recall on the nine benchmarks, while an append-only store written eight times grows $8\times$ and loses $26.4$ R@5, as the redundant copies of a recalled unit displace the other gold units out of the top five (see \S\ref{sec:rq5} and Table~\ref{tab:exp-repeat} for details).

\subsection{Analysis of the Omni-native Super-Hypergraph (RQ3)}
\label{sec:rq3}

\begin{wrapfigure}[14]{l}{218.2pt}
\centering
\setlength{\abovecaptionskip}{6.43pt}%
\includegraphics[trim=0.42 1.62 0.06 0.70,clip]{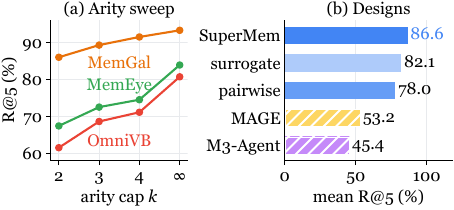}%
\caption{\textbf{Structure.} (a) R@5 by arity cap $k$ ($k{=}2$: pairwise; $\infty$: uncapped) on three of the media sets. (b) Mean R@5 of each memory design over the five media sets; light blue: its special cases, hatched: baselines.}
\label{fig:rq3}
\end{wrapfigure}
As shown in Figure~\ref{fig:rq3}, we test the superset of Proposition~1. \textbf{Higher arity recovers more evidence}: R@5 never falls as the arity cap $k$ grows, and removing the cap gains $+7.3$, $+16.5$ and $+19.2$ over pairwise $k{=}2$ on \mbox{Mem-Gallery}, MemEye and OmniVideoBench (Fig.~\ref{fig:rq3}a), since native units are high-order: a clip binds \mbox{$5.5$--$6.5$} nodes on average and a \mbox{Mem-Gallery} \mbox{session} $9.6$, up to $21$. The gain tracks the arity and is nil only where a unit binds two nodes (a LongDocURL page) or recall is already perfect. \textbf{The superset beats its special cases}: SuperMem reaches $86.6$ mean R@5 on the five media sets, against $82.1$ and $78.0$ for its surrogate and pairwise restrictions, and $53.2$ and $45.4$ for MAGE and M3-Agent, which implement them (Fig.~\ref{fig:rq3}b), and it also matches or beats each of its special cases on every one of the five media sets that it covers (see Table~\ref{tab:exp-arity}).

\subsection{Joint Cross-Modal Recall across the Modality Gap (RQ4)}
\label{sec:rq4}

\begin{wrapfigure}[15]{r}{205.8pt}%
\centering
\setlength{\abovecaptionskip}{1.5pt}%
\includegraphics[trim=0.54 0.42 190.50 0.70,clip]{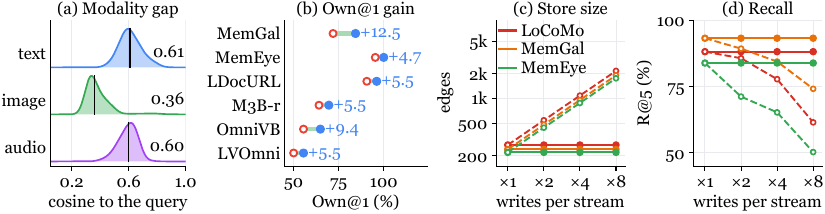}%
\caption{\textbf{Recall.} (a) Cosine of text probes to the stored text, image and audio nodes; vertical lines: per-modality medians, as labelled. (b) Own@1 per media set, text-only (open) vs.\ joint (filled) scoring; labels: the gain of joint scoring in Own@1 points.}
\label{fig:rq4}
\end{wrapfigure}
As shown in Figure~\ref{fig:rq4}, we compare joint and text-only scoring. \textbf{The modality gap is modality-specific}: recalled units score a median of $0.36$ on images, against $0.61$ on text and $0.60$ on audio, and the gap belongs to the modality, not the benchmark: on every set images trail text by $0.18$--$0.28$ while audio is within $0.03$ of text, so Eq.~\ref{eq:score} credits each modality only above its own median (Prop.~2).

\textbf{Joint recall finds the right episode and rescues evidence}: it raises Own@1 on all six media sets by $4.7$--$12.5$ points, and brings $102$ gold units into the top five, displacing only $9$. Rescues concentrate on \mbox{Mem-Gallery} ($41$) and OmniVideoBench ($27$), the two sets with the largest R@5 gains, while M3-Bench-robot, already at $100.0$ R@5, has none to rescue (Table~\ref{tab:exp-ret}).

\subsection{Conservative Consolidation under Repetition (RQ5)}
\label{sec:rq5}

\begin{wrapfigure}[14]{r}{186.5pt}%
\centering
\setlength{\abovecaptionskip}{1.5pt}%
\includegraphics[trim=209.48 0.42 0.76 0.70,clip]{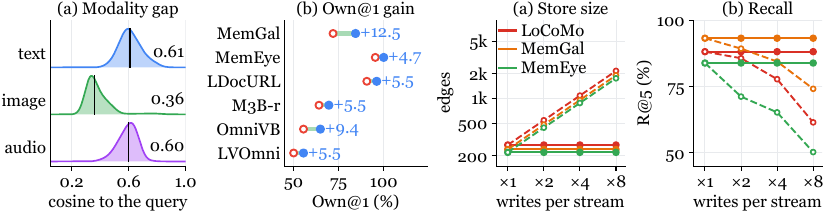}%
\caption{\textbf{Consolidation.} (a) Store size and (b) R@5 under rewrites of three sets, one colour each; solid: SuperMem, dashed: an append-only store; $\times n$: number of writes per stream.}
\label{fig:rq5}
\end{wrapfigure}
As shown in Figure~\ref{fig:rq5}, we rewrite the streams of LoCoMo, \mbox{Mem-Gallery} and MemEye up to eight times. \textbf{The store stays bounded}: every repeat merges into its original edge, so SuperMem keeps $272$ edges on LoCoMo however often it is written, while an append-only store grows linearly to $2{,}176$, as every write appends a full copy (Fig.~\ref{fig:rq5}a).

\textbf{Recall is preserved exactly}: R@5 never moves under SuperMem, whereas append-only R@5 falls monotonically on every set, by $26.4$ on average at eight writes and by up to $33.6$ points, as each copy scores like its original and copies of the best unit displace other gold units from the top five (Fig.~\ref{fig:rq5}b). With consolidation on, the other two ablations are unaffected, so the guarantee does not depend on how the units are scored (Table~\ref{tab:exp-repeat}).

\subsection{Efficiency: Accuracy at Matched Context (RQ6)}
\label{sec:rq6}

\begin{wrapfigure}[13]{r}{217.8pt}
\centering
\setlength{\abovecaptionskip}{0pt}%
\includegraphics[trim=0.78 0.42 0.06 0.70,clip]{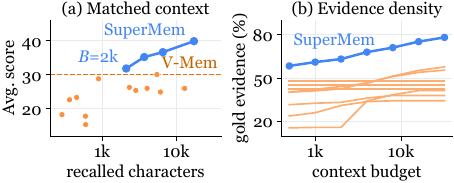}%
\caption{\textbf{Efficiency.} (a) Avg.\ score vs.\ recalled context; orange: baselines, dashed: the strongest one; blue: SuperMem as its note budget $B$ grows. (b) The share of gold evidence by budget, one line per memory.}
\label{fig:rq6}
\end{wrapfigure}
As shown in Figure~\ref{fig:rq6}, we cap SuperMem's note budget $B$ and compare accuracy at matched context. \textbf{SuperMem leads at every budget.} At $B{=}2$k ($2{,}114$ recalled characters) it averages $31.9$, above every baseline of Table~\ref{tab:main}, including V-Mem ($30.1$ on $5{,}480$), and rises steadily to $35.2$ at $B{=}4$k, $36.7$ at $B{=}8$k and $39.9$ at the frozen budget ($17{,}307$ characters; Fig.~\ref{fig:rq6}a): it does not need context to lead, because it ranks the evidence first. \textbf{Its context is denser in evidence.} Cut to its first $500$ characters, its recalled text holds $58.5\%$ of the gold evidence, more than any baseline holds within its first $32{,}000$ (see Fig.~\ref{fig:rq6}b and Table~\ref{tab:exp-evd}).

\subsection{Robustness and Sensitivity (RQ7)}
\label{sec:rq7}

\begin{wrapfigure}[12]{l}{218.2pt}
\centering
\setlength{\abovecaptionskip}{1.87pt}%
\includegraphics[trim=0.42 1.98 0.06 0.70,clip]{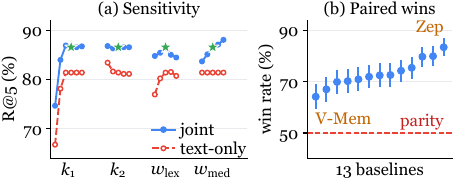}\par\nointerlineskip
\caption{\textbf{Robustness.} (a) R@5 under sweeps of the four recall hyperparameters; stars: frozen values. (b) Paired win rates against the 13 baselines on items where they disagree, with 95\% confidence intervals.}
\label{fig:rq7}
\end{wrapfigure}
As shown in Figure~\ref{fig:rq7}, we sweep four recall hyperparameters and run paired tests. \textbf{The frozen values sit on plateaus.} Mean R@5 is flat once $k_1\ge6$ and across $k_2$, peaks at $w_{\mathrm{lex}}{=}0.2$ and rises with $w_{\mathrm{med}}$, and joint recall beats text-only scoring at every setting (Fig.~\ref{fig:rq7}a). \textbf{The wins are significant.} On items where they disagree, SuperMem beats each baseline on $64$--$83\%$ (two-sided sign test, $p<10^{-8}$; Fig.~\ref{fig:rq7}b) and wins or ties in at least $43$ of the $58$ task categories against every baseline in turn (Table~\ref{tab:exp-pairs}).

\subsection{Super-Hypergraph versus Hierarchical Graph (RQ8)}
\label{sec:rq-hier}

\begin{wrapfigure}[19]{r}{212pt}
\centering
\setlength{\abovecaptionskip}{6.13pt}%
\includegraphics[trim=0.96 0.67 0.34 0.60,clip]{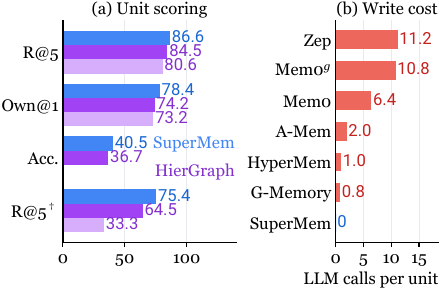}%
\caption{\textbf{Structure and cost.} (a) SuperMem (blue) vs.\ HierGraph-max (purple) and -mean (light purple): R@5 and Own@1 on the five media sets, Acc.\ on the six MM and Omni sets; $\dagger$: one store holding all nine benchmarks. (b) LLM calls per written unit at write time, read from API logs; SuperMem makes none.}
\label{fig:rq8}
\end{wrapfigure}
\leavevmode As shown in Figure~\ref{fig:rq8}a, we compare SuperMem with a conventional hierarchical graph over the same store. HierGraph changes only how a unit is scored: by the best similarity among its nodes (max) or by their mean. \textbf{Joint scoring of a unit's native nodes recovers more evidence.} On the five media sets SuperMem reaches $86.6$ R@5, against $84.5$ and $80.6$ for HierGraph-max and -mean, and it answers the six MM and Omni sets at $40.5$ against $36.7$. The lead widens in one store holding all nine benchmarks: $75.4$ against $64.5$ and $33.3$ in R@5.

\leavevmode\textbf{Raw storage needs no LLM at write and stays lean} (Fig.~\ref{fig:rq8}b). SuperMem writes $14{,}329$ units with no LLM call; Mem0 and Zep spend $6.4$ and $11.2$ calls per unit; exact repeats merge into their own edges and near-duplicates are rare (see Appendix~\ref{app:exp-rq8}).

\subsection{Generalization to Frontier Backbones and Settings (RQ9)}
\label{sec:rq-gen}

\begin{wrapfigure}[19]{l}{182pt}
\centering
\setlength{\abovecaptionskip}{0.16pt}%
\includegraphics[trim=0.84 0.67 1.05 0.60,clip]{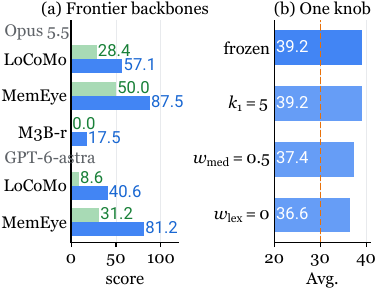}%
\caption{\textbf{Generalization.} (a) Frontier backbones on one benchmark per block, memory off (green) vs.\ SuperMem (blue). (b) Avg.\ over nine benchmarks with one knob changed at a time; bars labelled with the average; dashed: the strongest baseline (at 30.1).}
\label{fig:rq9}
\end{wrapfigure}
\leavevmode As shown in Figure~\ref{fig:rq9}a, we swap in two frontier backbones, Claude Opus~5.5 and GPT-6-astra, on one benchmark per block with the released code; audio and video reach them through the shared rendering (Table~\ref{tab:backbones}). \textbf{Frontier models still need memory.} SuperMem lifts both on every benchmark, adding $28.7$, $37.5$ and $17.5$ points to Opus~5.5 on LoCoMo, MemEye and M3-Bench-robot, and $32.0$ and $50.0$ points to GPT-6-astra on LoCoMo and MemEye; with the store and recall unchanged, a stronger reader makes better use of the same evidence. \textbf{The lead does not hinge on the frozen values} (Figure~\ref{fig:rq9}b). Setting $k_1{=}5$, $w_{\mathrm{med}}{=}0.5$ or $w_{\mathrm{lex}}{=}0$ keeps the nine-benchmark average at $39.2$, $37.4$ and $36.6$, all above the $30.1$ of the strongest baseline, and the gated score $s^{\star}_q$ also separates questions whose episode is absent from the store, the signal the sufficiency gate thresholds before any files reach the frozen backbone $f$ (Appendix~\ref{app:exp-rq9}).

\subsection{Case Study (RQ10)}
\label{sec:rq10}

\begin{table}[t]
\centering
\setlength{\abovecaptionskip}{0pt}
\caption{\textbf{Case study} on M3-Bench-robot (\texttt{gemini-2.5-flash-lite}). Clips, quotes and answers are verbatim from the run records; \textcolor[HTML]{4285F4}{blue}: the clip holding the request; M3B-r: score in Table~\ref{tab:main}.}
\label{tab:case}
\vspace{2mm}
\footnotesize
\setlength{\tabcolsep}{4pt}
\renewcommand{\arraystretch}{1.0}
\newcommand{\caserow}[1]{\adjustbox{valign=t}{\includegraphics{figs/case_row_#1.pdf}}}
\newcommand{\cno}{\,\textcolor{red!75!black}{$\boldsymbol{\times}$}}
\newcommand{\cyes}{\,\textcolor{fNat}{$\boldsymbol{\checkmark}$}}
\newcommand{\caseskip}{6.75pt}
\newcommand{\cscore}[2]{#1\newline#2\,{\color{black!55}M3B-r}}
\begin{tabular}{>{\raggedright\arraybackslash}p{70pt} p{141pt} >{\raggedright\arraybackslash}p{162.48pt}}
\toprule
\multicolumn{3}{p{\dimexpr\textwidth-2\tabcolsep}}{\textbf{Question} (\texttt{bedroom\_07}, a 31-minute recording written as 16 two-minute clips of frames, audio and subtitles): \emph{On which side of Amanda was Alex sitting when he told the robot to get the glue?} \quad\textbf{Gold:} right.} \\[1pt]
\multicolumn{3}{c}{\includegraphics{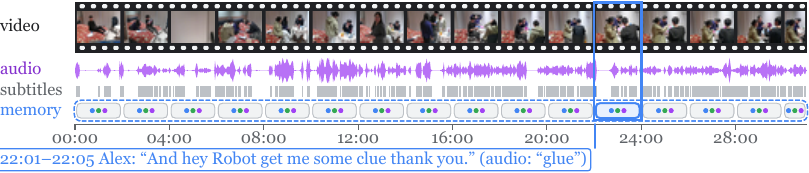}} \\
\midrule
\textbf{Method} & \textbf{Recalled units} (rank order, clip start) & \textbf{Evidence reaching $f$ $\rightarrow$ answer} \\
\midrule
\cscore{MemOS}{\sTt\sGt} 12.5 & \caserow{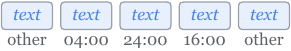} & text only, no file $\rightarrow$ ``The provided evidence does not contain an instance \dots''\cno \\\addlinespace[\caseskip]
\cscore{HyperMem}{\sTt\sHt} 14.1 & \caserow{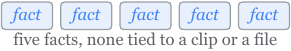} & ``Alex asked Robot to find some glue.'' $\rightarrow$ ``Information not available.''\cno \\\addlinespace[\caseskip]
\cscore{V-Mem}{\sMt\sFt} 21.9 & \caserow{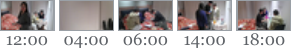} & 12 files, all of clips without the request $\rightarrow$ ``Not mentioned''\cno \\\addlinespace[\caseskip]
\cscore{MAGE}{\sMt\sHt} 14.1 & \caserow{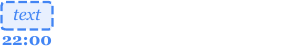} & the right clip, but as text, no file $\rightarrow$ ``Cannot be determined \dots''\cno \\\addlinespace[\caseskip]
\cscore{Omni-SimpleMem}{\sOt\sFt} 22.7 & \caserow{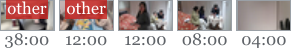} & 12 files, two of other videos $\rightarrow$ ``The provided notes do not contain \dots''\cno \\\addlinespace[\caseskip]
\cscore{M3-Agent}{\sOt\sGt} 17.2 & \caserow{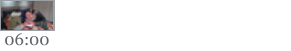} & 4 files of one clip, 06:00--08:00 $\rightarrow$ ``Not applicable''\cno \\\addlinespace[\caseskip]
\midrule
\rowcolor{ourrow} \cscore{\textbf{SuperMem}}{\sOt\sHt} \textbf{24.2} & \caserow{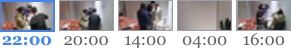} & the request's clip first: $s{=}0.76$ (text $0.73$, image $0.34$, audio $0.63$) \\
\rowcolor{ourrow} \multicolumn{2}{l}{\adjustbox{valign=t}{\includegraphics{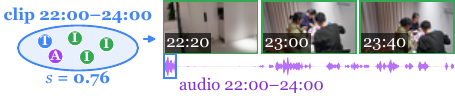}}} & the whole hyperedge reaches $f$, note, frames and audio together: ``The image shows Alex on the right, and Amanda on the left.'' $\rightarrow$ \textbf{``Right''}\cyes \\
\bottomrule
\end{tabular}
\end{table}

As shown in Table~\ref{tab:case}, we trace a question over a 31-minute recording whose answer needs two modalities at one moment: the spoken request and the seating in its frames. \textbf{Baselines lose either the moment or its media.} MemOS and HyperMem recall text alone, HyperMem even the request but no time or frame, and MAGE finds the right clip only as text; V-Mem, Omni-SimpleMem and M3-Agent deliver frames of other clips or recordings, and all six report missing evidence. \textbf{SuperMem recalls the moment whole.} Its joint score ranks the request's clip first, and since the hyperedge is returned whole, its frames travel with the request, so the backbone reads the seating directly: ``right''.

\section{Conclusion}
\label{sec:conclusion}

We presented SuperMem, an omni-native super-hypergraph memory for agents recalling evidence across text, images, documents, audio and video. It stores each unit with its native media as a first-level hyperedge and nests an episode's units in a second-level hyperedge, recalls whole units by a joint cross-modal score, and consolidates conservatively, merging repeats without deleting. On nine text, multimodal and omni-modal benchmarks with three frozen backbones, SuperMem attains the best average against $13$ memory baselines, and analyses confirm each module, denser evidence at matched context and robust recall. It also beats a hierarchical graph and lifts frontier backbones.

\clearpage

\begingroup\small\setlength{\bibsep}{7.50pt plus 3pt}%

\subsection*{Acknowledgments}
This work is supported by Beijing Municipal Natural Science Foundation under Grant L251042, National Natural Science Foundation of China under Grant 62406036, the National Key Research and Development Program of China under Grant 2024YFC3308500, CCF-Taobao \& Tmall Group TECH Kangaroo Fund (NO.CCF-Taobao \& Tmall Group 2026003), Key Laboratory of Knowledge Mining and Services for Integrated Publishing in Education under Grant KT20250804, and also sponsored by the State Key Laboratory of Networking and Switching Technology under Grant NST20250110. This work is also supported by the National Research Foundation, Singapore, under its Frontier Competitive Research Programme (NRF-F-CRP-2024-0005). Any opinions, findings and conclusions or recommendations expressed in this material are those of the authors and do not reflect the views of National Research Foundation, Singapore.

\subsection*{AI use statement}

We used large language models only to polish the language and to assist with coding; the research ideas, method, experiments and conclusions are our own, and we take full responsibility for them. In our experiments, frozen backbones answer from recalled evidence; SuperMem writes, recalls and consolidates without an LLM.

\subsection*{Ethics statement}

The nine public benchmarks (Appendix~\ref{app:datasets}) are used under their licenses, with no human subjects or new data. SuperMem may keep personal data; consolidation never deletes (Proposition~3), so units stay tied to sources and can be erased on request. Deployments should obtain consent, restrict access, and follow ICLR ethics code.

\subsection*{Reproducibility statement}

The appendices give all details needed to reproduce our results: every prompt (Appendix~\ref{app:prompt}); proofs of Propositions~1--3 (Appendix~\ref{app:proofs}); the algorithm and its complexity (Appendix~\ref{app:algorithm}); datasets, sampled questions, metrics and protocol (Appendix~\ref{app:bench}); the shared harness, backbones (Table~\ref{tab:backbones}) and the deployment and hyperparameters of all baselines, SuperMem and ablations (Appendix~\ref{app:baselines}); and per-RQ setups and per-benchmark results, with offline replays that reproduce recall exactly (Appendix~\ref{app:exp}). Code and data are released (see Abstract). All model calls run at temperature~0, and SuperMem uses one frozen configuration (Table~\ref{tab:supermem-knobs}); rows are compared by exact paired tests (Appendix~\ref{app:protocol}), with reference controls in Table~\ref{tab:controls}. Three separate reruns give identical answers.

\bibliography{iclr2027_conference}

\begin{thebibliography}{70}
\providecommand{\natexlab}[1]{#1}
\providecommand{\url}[1]{\texttt{#1}}
\expandafter\ifx\csname urlstyle\endcsname\relax
  \providecommand{\doi}[1]{doi: #1}\else
  \providecommand{\doi}{doi: \begingroup \urlstyle{rm}\Url}\fi

\bibitem[Bei et~al.(2026)Bei, Wei, Ning, Zhao, Liu, Lin, Zhu, Hamann, He, and
  Tong]{Mem-Gallery}
Yuanchen Bei, Tianxin Wei, Xuying Ning, Yanjun Zhao, Zhining Liu, Xiao Lin,
  Yada Zhu, Hendrik Hamann, Jingrui He, and Hanghang Tong.
\newblock Mem-gallery: Benchmarking multimodal long-term conversational memory
  for {MLLM} agents.
\newblock In Maria Liakata, Viviane~P. Moreira, Jiajun Zhang, and David Jurgens
  (eds.), \emph{Proceedings of the 64th Annual Meeting of the {A}ssociation for
  {C}omputational {L}inguistics (Volume 1: Long Papers)}, pp.\  40750--40784,
  San Diego, California, United States, July 2026. Association for
  Computational Linguistics.
\newblock ISBN 979-8-89176-390-6.
\newblock \doi{10.18653/v1/2026.acl-long.1892}.
\newblock URL \url{https://aclanthology.org/2026.acl-long.1892/}.

\bibitem[Bo et~al.(2026)Bo, Zhang, Sun, Wu, Xie, Tan, Chen, He, Li, Zhao, Wang,
  and Li]{ViLoMem}
Weihao Bo, Shan Zhang, Yanpeng Sun, Jingjing Wu, Qunyi Xie, Xiao Tan, Kunbin
  Chen, Wei He, Xiaofan Li, Na~Zhao, Jingdong Wang, and Zechao Li.
\newblock Vilomem: Agentic learner with grow-and-refine multimodal semantic
  memory.
\newblock In \emph{2026 IEEE/CVF Conference on Computer Vision and Pattern
  Recognition (CVPR)}, pp.\  5445–5455. IEEE, 2026.
\newblock \doi{10.1109/cvpr54509.2026.00514}.
\newblock URL \url{http://dx.doi.org/10.1109/cvpr54509.2026.00514}.

\bibitem[Cao et~al.(2026{\natexlab{a}})Cao, Zhao, Yao, Dong, Xu, Zhao, Zhang,
  and Xiao]{MemCalib}
Ruike Cao, Fanyu Zhao, Fugen Yao, Liang Dong, Jian Xu, Yifei Zhao, Han Zhang,
  and Li~Xiao.
\newblock Memcalib: Benchmarking and optimizing memory use in llm agents,
  2026{\natexlab{a}}.
\newblock URL \url{https://arxiv.org/abs/2609.24259}.

\bibitem[Cao et~al.(2026{\natexlab{b}})Cao, Qu, Gu, Chen, Yuan, Hou, Zhou,
  Gong, Huang, and Mei]{AutoViewMem}
Zijie Cao, Xijun Qu, Zhicheng Gu, Xiaoshu Chen, Duanyang Yuan, Yanning Hou,
  Sihang Zhou, Jianxing Gong, Jian Huang, and Yang Mei.
\newblock Autoviewmem: Self-configuring orthogonal views for conversational
  long-term memory, 2026{\natexlab{b}}.
\newblock URL \url{https://arxiv.org/abs/2609.21940}.

\bibitem[Chen et~al.(2026{\natexlab{a}})Chen, Guan, Lin, Li, Lin, Wang, Chen,
  Luo, Sun, Zhang, and Li]{TeleMem}
Chunliang Chen, Ming Guan, Xiao Lin, Jiaxu Li, Luxi Lin, Qiyi Wang, Xiangyu
  Chen, Jixiang Luo, Changzhi Sun, Dell Zhang, and Xuelong Li.
\newblock Telemem: Building long-term and multimodal memory for agentic ai,
  2026{\natexlab{a}}.
\newblock URL \url{https://arxiv.org/abs/2601.06037}.

\bibitem[Chen et~al.(2026{\natexlab{b}})Chen, Zhang, Pei, He, Wu, Zeng,
  Heinrich, Wu, Zhang, and Gao]{MemForest-Temporal}
Han Chen, Zining Zhang, Wenqi Pei, Bingsheng He, Ming Wu, Jason Zeng, Michael
  Heinrich, Wei Wu, Hongbao Zhang, and Sen Gao.
\newblock Memforest: Write-efficient agent memory with decoupled extraction and
  hierarchical view maintenance, 2026{\natexlab{b}}.
\newblock URL \url{https://arxiv.org/abs/2605.23986}.

\bibitem[Chen et~al.(2026{\natexlab{c}})Chen, Xiao, Zhao, Xia, Xu, Fang, Li,
  Zheng, Wang, Xue, Zhang, Li, and Zhang]{LightMem-Ego}
Yijun Chen, Boyi Xiao, Yixian Zhao, Haoting Xia, Buqiang Xu, Jizhan Fang, Yanya
  Li, Yaqi Zheng, Xuehai Wang, Zirui Xue, Liuxin Zhang, Hui Li, and Ningyu
  Zhang.
\newblock Lightmem-ego: Your ai memory for everyday life, 2026{\natexlab{c}}.
\newblock URL \url{https://arxiv.org/abs/2607.11487}.

\bibitem[Chen et~al.(2026{\natexlab{d}})Chen, Zheng, Li, Xiao, Xu, Qiao, Fang,
  Deng, Yao, Wang, Zhang, Li, Chen, and Deng]{EM2Mem}
Yijun Chen, Yaqi Zheng, Yanya Li, Boyi Xiao, Buqiang Xu, Shuofei Qiao, Jizhan
  Fang, Xinle Deng, Yunzhi Yao, Xuehai Wang, Liuxin Zhang, Hui Li, Huajun Chen,
  and Shumin Deng.
\newblock {EM}{\texttwosuperior}{M}em: Event-centric multimodal memory for
  large language models.
\newblock In Hung-Yi Lee, Sunipa Dev, Jessy Li, and Desmond Elliott (eds.),
  \emph{Findings of the {A}ssociation for {C}omputational {L}inguistics:
  {EMNLP} 2026}, pp.\  19117--19144, Budapest, Hungary, October
  2026{\natexlab{d}}. Association for Computational Linguistics.
\newblock ISBN 979-8-89176-462-0.
\newblock \doi{10.18653/2026.findings-emnlp.903}.
\newblock URL \url{https://aclanthology.org/2026.findings-emnlp.903/}.

\bibitem[Chhikara et~al.(2025)Chhikara, Khant, Aryan, Singh, and Yadav]{Mem0}
Prateek Chhikara, Dev Khant, Saket Aryan, Taranjeet Singh, and Deshraj Yadav.
\newblock \emph{Mem0: Building Production-Ready AI Agents with Scalable
  Long-Term Memory}.
\newblock IOS Press, October 2025.
\newblock ISBN 9781643686318.
\newblock \doi{10.3233/faia251160}.
\newblock URL \url{http://dx.doi.org/10.3233/faia251160}.

\bibitem[Cui et~al.(2026)Cui, Cao, Wen, Yuan, Feng, and Chen]{EdgeMem}
Zeyang Cui, Jiannong Cao, Zhiyuan Wen, Bo~Yuan, Junlan Feng, and Shengyuan
  Chen.
\newblock Edgemem: Llm-free agent memory construction and retrieval via
  evidence-preserving multi-anchor hypergraph, 2026.
\newblock URL \url{https://arxiv.org/abs/2609.05553}.

\bibitem[Deng et~al.(2025)Deng, Yuan, Bu, Wang, Li, Xu, Li, Gao, Song, Zheng,
  and Liu]{LongDocURL}
Chao Deng, Jiale Yuan, Pi~Bu, Peijie Wang, Zhong-Zhi Li, Jian Xu, Xiao-Hui Li,
  Yuan Gao, Jun Song, Bo~Zheng, and Cheng-Lin Liu.
\newblock {L}ong{D}oc{URL}: a comprehensive multimodal long document benchmark
  integrating understanding, reasoning, and locating.
\newblock In Wanxiang Che, Joyce Nabende, Ekaterina Shutova, and Mohammad~Taher
  Pilehvar (eds.), \emph{Proceedings of the 63rd Annual Meeting of the
  {A}ssociation for {C}omputational {L}inguistics (Volume 1: Long Papers)},
  pp.\  1135--1159, Vienna, Austria, July 2025. Association for Computational
  Linguistics.
\newblock ISBN 979-8-89176-251-0.
\newblock \doi{10.18653/v1/2025.acl-long.57}.
\newblock URL \url{https://aclanthology.org/2025.acl-long.57/}.

\bibitem[Dong et~al.(2026)Dong, Hu, Fan, Dou, Wu, and Zou]{MemArbiter}
Jiajun Dong, Yutao Hu, Fengrui Fan, Shihan Dou, Yueming Wu, and Deqing Zou.
\newblock Memarbiter: Decision-time memory arbitration for long-horizon llm
  agents, 2026.
\newblock URL \url{https://arxiv.org/abs/2608.02113}.

\bibitem[Edge et~al.(2025)Edge, Trinh, Cheng, Bradley, Chao, Mody, Truitt,
  Metropolitansky, Ness, and Larson]{GraphRAG}
Darren Edge, Ha~Trinh, Newman Cheng, Joshua Bradley, Alex Chao, Apurva Mody,
  Steven Truitt, Dasha Metropolitansky, Robert~Osazuwa Ness, and Jonathan
  Larson.
\newblock From local to global: A graph rag approach to query-focused
  summarization, 2025.
\newblock URL \url{https://arxiv.org/abs/2404.16130}.

\bibitem[Fang et~al.(2026{\natexlab{a}})Fang, Deng, Xu, Jiang, Tang, Xu, Deng,
  Yao, Wang, Qiao, Chen, and Zhang]{LightMem}
Jizhan Fang, Xinle Deng, Haoming Xu, Ziyan Jiang, Yuqi Tang, Ziwen Xu, Shumin
  Deng, Yunzhi Yao, Mengru Wang, Shuofei Qiao, Huajun Chen, and Ningyu Zhang.
\newblock Lightmem: Lightweight and efficient memory-augmented generation.
\newblock In C.~Vondrick, B.~Hariharan, C.~Raffel, L.~Pinto, D.~Yang, and
  A.~Faust (eds.), \emph{International Conference on Learning Representations},
  volume 2026, pp.\  98706--98729, 2026{\natexlab{a}}.
\newblock URL
  \url{https://proceedings.iclr.cc/paper_files/paper/2026/file/a05b72653ec5b473732129829ae04195-Paper-Conference.pdf}.

\bibitem[Fang et~al.(2026{\natexlab{b}})Fang, Xu, Wang, Cao, Deng, Dong, Zhu,
  Huang, Yu, Wei, Zheng, Xiong, Wang, Chen, and Zhang]{FluxMem}
Jizhan Fang, Buqiang Xu, Zhixian Wang, Haoliang Cao, Xinle Deng, Baohua Dong,
  Hangcheng Zhu, Ruohui Huang, Gang Yu, Ying Wei, Guozhou Zheng, Feiyu Xiong,
  Haofen Wang, Huajun Chen, and Ningyu Zhang.
\newblock Rethinking memory as continuously evolving connectivity,
  2026{\natexlab{b}}.
\newblock URL \url{https://arxiv.org/abs/2605.28773}.

\bibitem[Feng et~al.(2026)Feng, Zhang, Luo, Lin, Yang, and Luu]{MAGE}
Yichao Feng, Ran Zhang, Haoran Luo, Zhenghong Lin, Carl Yang, and Anh~Tuan Luu.
\newblock Diachronic hypergraphs for orchestrated multi-agent multimodal memory
  curation, 2026.
\newblock URL \url{https://arxiv.org/abs/2608.29678}.

\bibitem[Gao et~al.(2026)Gao, Wang, Ruan, Cao, Liu, and Fu]{MEMO}
Xian Gao, Jinpeng Wang, Jiacheng Ruan, Guangyu Cao, Ting Liu, and Yuzhuo Fu.
\newblock Memo: Multimodal evidence memory organization for long-horizon llm
  agents, 2026.
\newblock URL \url{https://arxiv.org/abs/2609.07471}.

\bibitem[Guo et~al.(2026)Guo, Jiao, Shi, Quan, Zhang, Li, Che, Xu, Liu, Liu,
  Kapadia, Pavlovic, Liu, Wang, Shi, Metaxas, and Tang]{MemEye}
Minghao Guo, Qingyue Jiao, Zeru Shi, Yihao Quan, Boxuan Zhang, Danrui Li, Liwei
  Che, Wujiang Xu, Shilong Liu, Zirui Liu, Mubbasir Kapadia, Vladimir Pavlovic,
  Jiang Liu, Mengdi Wang, Yiyu Shi, Dimitris~N. Metaxas, and Ruixiang Tang.
\newblock Memeye: A visual-centric evaluation framework for multimodal agent
  memory, 2026.
\newblock URL \url{https://arxiv.org/abs/2605.15128}.

\bibitem[Hu et~al.(2026{\natexlab{a}})Hu, Gao, Zhou, Xu, Bai, Li, Zhang, Li,
  Zhang, Bing, and Deng]{EverMemOS}
Chuanrui Hu, Xingze Gao, Zuyi Zhou, Dannong Xu, Yi~Bai, Xintong Li, Hui Zhang,
  Tong Li, Chong Zhang, Lidong Bing, and Yafeng Deng.
\newblock {E}ver{M}em{OS}: A self-organizing memory operating system for
  structured long-horizon reasoning.
\newblock In Maria Liakata, Viviane~P. Moreira, Jiajun Zhang, and David Jurgens
  (eds.), \emph{Proceedings of the 64th Annual Meeting of the {A}ssociation for
  {C}omputational {L}inguistics (Volume 1: Long Papers)}, pp.\  45836--45853,
  San Diego, California, United States, July 2026{\natexlab{a}}. Association
  for Computational Linguistics.
\newblock ISBN 979-8-89176-390-6.
\newblock \doi{10.18653/v1/2026.acl-long.2125}.
\newblock URL \url{https://aclanthology.org/2026.acl-long.2125/}.

\bibitem[Hu et~al.(2026{\natexlab{b}})Hu, Wang, and McAuley]{memoryagentbench}
Yuanzhe Hu, Yu~Wang, and Julian McAuley.
\newblock Evaluating memory in llm agents via incremental multi-turn
  interactions.
\newblock In C.~Vondrick, B.~Hariharan, C.~Raffel, L.~Pinto, D.~Yang, and
  A.~Faust (eds.), \emph{International Conference on Learning Representations},
  volume 2026, pp.\  156259--156291, 2026{\natexlab{b}}.
\newblock URL
  \url{https://proceedings.iclr.cc/paper_files/paper/2026/file/fd1eff9dd295df50a41f2521942fa31d-Paper-Conference.pdf}.

\bibitem[Hu et~al.(2026{\natexlab{c}})Hu, Zhu, Zhao, Liang, Yan, He, and
  Gui]{xMemory}
Zhanghao Hu, Qinglin Zhu, Runcong Zhao, Di~Liang, Hanqi Yan, Yulan He, and Lin
  Gui.
\newblock Beyond {RAG} for agent memory: Retrieval by decoupling and
  aggregation.
\newblock In \emph{The Fortieth Annual Conference on Neural Information
  Processing Systems}, 2026{\natexlab{c}}.
\newblock URL \url{https://openreview.net/forum?id=gtGRNOmx4m}.

\bibitem[Ji et~al.(2026)Ji, Li, and Hooi]{MRAgent}
Shuo Ji, Yibo Li, and Bryan Hooi.
\newblock Memory is reconstructed, not retrieved: Graph memory for {LLM}
  agents.
\newblock In Tong Zhang, Miroslav Dudik, Martin Jaggi, Alekh Agarwal, Sharon
  Li, Dale Schuurmans, Jerry Zhu, Felix Berkenkamp, Hanze Dong, and Alberto
  Bietti (eds.), \emph{Proceedings of the 43rd International Conference on
  Machine Learning}, volume 306 of \emph{Proceedings of Machine Learning
  Research}, pp.\  51423--51444. PMLR, 06--11 Jul 2026.
\newblock URL \url{https://proceedings.mlr.press/v306/ji26d.html}.

\bibitem[Jiang et~al.(2026)Jiang, Li, and Li]{Jev-Mem}
Dongming Jiang, Yi~Li, and Bingzhe Li.
\newblock Jev-mem: System-one-controlled agentic memory for efficient ai
  agents, 2026.
\newblock URL \url{https://arxiv.org/abs/2609.23986}.

\bibitem[Kang et~al.(2026)Kang, Jiang, Li, Li, and Li]{V-Mem}
Dingyi Kang, Dongming Jiang, Yi~Li, Guanpeng Li, and Bingzhe Li.
\newblock V-mem: Modality-routed retrieval for long-term multimodal agentic
  memory, 2026.
\newblock URL \url{https://arxiv.org/abs/2608.01543}.

\bibitem[Latimer et~al.(2026)Latimer, Boschi, Neeser, Bartholomew, Srivastava,
  Wang, and Ramakrishnan]{Hindsight}
Christopher Latimer, Nicol{\`o} Boschi, Andrew Neeser, Chris Bartholomew,
  Gaurav Srivastava, Xuan Wang, and Naren Ramakrishnan.
\newblock Hindsight: Structured agent memory that retains, recalls, and
  reflects.
\newblock In Greg Durrett and Ping Jian (eds.), \emph{Proceedings of the 64th
  Annual Meeting of the {A}ssociation for {C}omputational {L}inguistics (Volume
  3: System Demonstrations)}, pp.\  275--285, San Diego, California, United
  States, July 2026. Association for Computational Linguistics.
\newblock ISBN 979-8-89176-392-0.
\newblock \doi{10.18653/v1/2026.acl-demo.27}.
\newblock URL \url{https://aclanthology.org/2026.acl-demo.27/}.

\bibitem[Li et~al.(2026{\natexlab{a}})Li, Chen, Ji, Xu, Cui, Li, Zhang, Song,
  Zhang, He, Liu, Wang, Wang, Tang, Wu, Luo, Pan, Xie, Zhang, Wang, Tian, Wang,
  Cao, Dai, Wang, Wen, MA, Pan, Chang, Taheri, et~al.]{OmniVideoBench}
Caorui Li, Yu~Chen, Yiyan Ji, Jin Xu, Zhenyu Cui, Shihao Li, Yuanxing Zhang,
  Zhenghao Song, Dingling Zhang, Ying He, Haoxiang Liu, Yuxuan Wang, Qiufeng
  Wang, Jiafu Tang, Zhenhe Wu, Jiehui Luo, Zhiyu Pan, Weihao Xie, Chenchen
  Zhang, Zhaohui Wang, Jiayi Tian, Yanghai Wang, Zhe Cao, Minxin Dai, Ke~Wang,
  Runzhe Wen, Yinghao MA, Yaning Pan, Sungkyun Chang, Termeh Taheri, et~al.
\newblock Omnivideobench: Towards audio-visual understanding evaluation for
  omni mllms.
\newblock In C.~Vondrick, B.~Hariharan, C.~Raffel, L.~Pinto, D.~Yang, and
  A.~Faust (eds.), \emph{International Conference on Learning Representations},
  volume 2026, pp.\  138214--138236, 2026{\natexlab{a}}.
\newblock URL
  \url{https://proceedings.iclr.cc/paper_files/paper/2026/file/df5e4da78dfbbfbfad3fcff0c2ce3bd7-Paper-Conference.pdf}.

\bibitem[Li et~al.(2026{\natexlab{b}})Li, Wang, Li, Hao, and Peng]{GraphMemix}
Geng Li, Yuhao Wang, Dong Li, Jianye Hao, and Yuxin Peng.
\newblock Graphmemix: Query-aware evidence forests for long-term multimodal
  agent memory, 2026{\natexlab{b}}.
\newblock URL \url{https://arxiv.org/abs/2608.26983}.

\bibitem[Li et~al.(2025)Li, Xi, Li, Chen, Chen, Song, Niu, Wang, Yang, Tang,
  Yu, Zhao, Wang, Liu, Lin, Wang, Huo, Chen, Chen, Li, Tao, Lai, Wu, Tang,
  Wang, Fan, Zhang, Zhang, Yan, Yang, Xu, Xu, Chen, Wang, Yang, Zhang, Xu,
  Chen, and Xiong]{MemOS}
Zhiyu Li, Chenyang Xi, Chunyu Li, Ding Chen, Boyu Chen, Shichao Song, Simin
  Niu, Hanyu Wang, Jiawei Yang, Chen Tang, Qingchen Yu, Jihao Zhao, Yezhaohui
  Wang, Peng Liu, Zehao Lin, Pengyuan Wang, Jiahao Huo, Tianyi Chen, Kai Chen,
  Kehang Li, Zhen Tao, Huayi Lai, Hao Wu, Bo~Tang, Zhengren Wang, Zhaoxin Fan,
  Ningyu Zhang, Linfeng Zhang, Junchi Yan, Mingchuan Yang, Tong Xu, Wei Xu,
  Huajun Chen, Haofen Wang, Hongkang Yang, Wentao Zhang, Zhi-Qin~John Xu,
  Siheng Chen, and Feiyu Xiong.
\newblock Memos: A memory os for ai system, 2025.
\newblock URL \url{https://arxiv.org/abs/2507.03724}.

\bibitem[Lian et~al.(2026)Lian, Wang, Yao, Wang, Chen, Wang, Zhang, and
  Xia]{MM-Mem}
Niu Lian, Yuting Wang, Hanshu Yao, Jinpeng Wang, Bin Chen, Yaowei Wang, Min
  Zhang, and Shu-Tao Xia.
\newblock From verbatim to gist: Distilling pyramidal multimodal memory via
  semantic information bottleneck for long-horizon video agents.
\newblock In Maria Liakata, Viviane~P. Moreira, Jiajun Zhang, and David Jurgens
  (eds.), \emph{Proceedings of the 64th Annual Meeting of the {A}ssociation for
  {C}omputational {L}inguistics (Volume 1: Long Papers)}, pp.\  11601--11617,
  San Diego, California, United States, July 2026. Association for
  Computational Linguistics.
\newblock ISBN 979-8-89176-390-6.
\newblock \doi{10.18653/v1/2026.acl-long.533}.
\newblock URL \url{https://aclanthology.org/2026.acl-long.533/}.

\bibitem[Liang et~al.(2022)Liang, Zhang, Kwon, Yeung, and Zou]{liang2022gap}
Victor~Weixin Liang, Yuhui Zhang, Yongchan Kwon, Serena Yeung, and James Zou.
\newblock Mind the gap: Understanding the modality gap in multi-modal
  contrastive representation learning.
\newblock In S.~Koyejo, S.~Mohamed, A.~Agarwal, D.~Belgrave, K.~Cho, and A.~Oh
  (eds.), \emph{Advances in Neural Information Processing Systems}, volume~35,
  pp.\  17612--17625. Curran Associates, Inc., 2022.
\newblock \doi{10.52202/068431-1280}.
\newblock URL
  \url{https://proceedings.neurips.cc/paper_files/paper/2022/file/702f4db7543a7432431df588d57bc7c9-Paper-Conference.pdf}.

\bibitem[Lin et~al.(2026)Lin, Wang, Lou, and Li]{Router-Mem}
Yidan Lin, Kaixiang Wang, Jiong Lou, and Jie Li.
\newblock Stop when memory suffices: Evidence-conditioned progressive execution
  for llm agents, 2026.
\newblock URL \url{https://arxiv.org/abs/2608.01285}.

\bibitem[Liu et~al.(2026{\natexlab{a}})Liu, Ling, Qiu, Liu, Han, Xia, Tu,
  Zheng, Xie, Fleming, Ding, and Yao]{Omni-SimpleMem}
Jiaqi Liu, Zipeng Ling, Shi Qiu, Yanqing Liu, Siwei Han, Peng Xia, Haoqin Tu,
  Zeyu Zheng, Cihang Xie, Charles Fleming, Mingyu Ding, and Huaxiu Yao.
\newblock Omni-simplemem: Autoresearch-guided discovery of lifelong multimodal
  agent memory, 2026{\natexlab{a}}.
\newblock URL \url{https://arxiv.org/abs/2604.01007}.

\bibitem[Liu et~al.(2026{\natexlab{b}})Liu, Su, Xia, Han, Zheng, Xie, Ding, and
  Yao]{SimpleMem}
Jiaqi Liu, Yaofeng Su, Peng Xia, Siwei Han, Zeyu Zheng, Cihang Xie, Mingyu
  Ding, and Huaxiu Yao.
\newblock {S}imple{M}em: Efficient lifelong memory for {LLM} agents.
\newblock In Tong Zhang, Miroslav Dudik, Martin Jaggi, Alekh Agarwal, Sharon
  Li, Dale Schuurmans, Jerry Zhu, Felix Berkenkamp, Hanze Dong, and Alberto
  Bietti (eds.), \emph{Proceedings of the 43rd International Conference on
  Machine Learning}, volume 306 of \emph{Proceedings of Machine Learning
  Research}, pp.\  78500--78513. PMLR, 06--11 Jul 2026{\natexlab{b}}.
\newblock URL \url{https://proceedings.mlr.press/v306/liu26dx.html}.

\bibitem[Liu et~al.(2026{\natexlab{c}})Liu, Sun, Cheng, Lei, Chen, Wen, Yang,
  Fu, Cai, Deng, Yu, Shi, and Wang]{MemVerse}
Junming Liu, Yifei Sun, Weihua Cheng, Haodong Lei, Yirong Chen, Licheng Wen,
  Xuemeng Yang, Daocheng Fu, Pinlong Cai, Nianchen Deng, Yi~Yu, Botian Shi, and
  Ding Wang.
\newblock Memverse: Multimodal memory for lifelong learning agents,
  2026{\natexlab{c}}.
\newblock URL \url{https://arxiv.org/abs/2512.03627}.

\bibitem[Long et~al.(2026)Long, He, Ye, Pan, Lin, Li, Zhao, and Li]{M3-Agent}
Lin Long, Yichen He, Wentao Ye, Yiyuan Pan, Yuan Lin, Hang Li, Junbo Zhao, and
  Wei Li.
\newblock Seeing, listening, remembering, and reasoning: A multimodal agent
  with long-term memory.
\newblock In C.~Vondrick, B.~Hariharan, C.~Raffel, L.~Pinto, D.~Yang, and
  A.~Faust (eds.), \emph{International Conference on Learning Representations},
  volume 2026, pp.\  146197--146246, 2026.
\newblock URL
  \url{https://proceedings.iclr.cc/paper_files/paper/2026/file/ec370e882e8a02be955679ddbd2731b8-Paper-Conference.pdf}.

\bibitem[Lu et~al.(2026)Lu, Cheng, Zhang, and Tang]{MMA}
Yihao Lu, Wanru Cheng, Zeyu Zhang, and Hao Tang.
\newblock {MMA}: Multimodal memory agent.
\newblock In Yue Zhang, Ruifeng Xu, Ayu Purwarianti, Tong Rong, and Jun Suzuki
  (eds.), \emph{Proceedings of the 15th International Joint Conference on
  Natural Language Processing and the 5th Conference of the {A}sia-Pacific
  Chapter of the {A}ssociation for {C}omputational {L}inguistics (Volume 1:
  Long Papers)}, pp.\  1857--1873, Hengqin, China, November 2026. Association
  for Computational Linguistics.
\newblock ISBN 979-8-89176-439-2.
\newblock \doi{10.18653/2026.aacl-long.85}.
\newblock URL \url{https://aclanthology.org/2026.aacl-long.85/}.

\bibitem[Luo et~al.(2025)Luo, E, Chen, Zheng, Wu, Guo, Lin, Feng, Kuang, Song,
  Zhu, and Luu]{HyperGraphRAG}
Haoran Luo, Haihong E, Guanting Chen, Yandan Zheng, Xiaobao Wu, Yikai Guo, Qika
  Lin, Yu~Feng, Zemin Kuang, Meina Song, Yifan Zhu, and Anh~Tuan Luu.
\newblock Hypergraphrag: Retrieval-augmented generation via
  hypergraph-structured knowledge representation.
\newblock In D.~Belgrave, C.~Zhang, H.~Lin, R.~Pascanu, P.~Koniusz,
  M.~Ghassemi, and N.~Chen (eds.), \emph{Advances in Neural Information
  Processing Systems}, volume 38, Main Conference, pp.\  152206--152234. Curran
  Associates, Inc., 2025.
\newblock \doi{10.52202/085713-5089}.
\newblock URL
  \url{https://proceedings.neurips.cc/paper_files/paper/2025/file/df55ee6e59f8ac4a625219e11fe9ddba-Paper-Conference.pdf}.

\bibitem[Maharana et~al.(2024)Maharana, Lee, Tulyakov, Bansal, Barbieri, and
  Fang]{locomo}
Adyasha Maharana, Dong-Ho Lee, Sergey Tulyakov, Mohit Bansal, Francesco
  Barbieri, and Yuwei Fang.
\newblock Evaluating very long-term conversational memory of {LLM} agents.
\newblock In Lun-Wei Ku, Andre Martins, and Vivek Srikumar (eds.),
  \emph{Proceedings of the 62nd Annual Meeting of the {A}ssociation for
  {C}omputational {L}inguistics (Volume 1: Long Papers)}, pp.\  13851--13870,
  Bangkok, Thailand, August 2024. Association for Computational Linguistics.
\newblock \doi{10.18653/v1/2024.acl-long.747}.
\newblock URL \url{https://aclanthology.org/2024.acl-long.747/}.

\bibitem[Packer et~al.(2024)Packer, Wooders, Lin, Fang, Patil, Stoica, and
  Gonzalez]{MemGPT}
Charles Packer, Sarah Wooders, Kevin Lin, Vivian Fang, Shishir~G. Patil, Ion
  Stoica, and Joseph~E. Gonzalez.
\newblock Memgpt: Towards llms as operating systems, 2024.
\newblock URL \url{https://arxiv.org/abs/2310.08560}.

\bibitem[Rasmussen et~al.(2025)Rasmussen, Paliychuk, Beauvais, Ryan, and
  Chalef]{Zep}
Preston Rasmussen, Pavlo Paliychuk, Travis Beauvais, Jack Ryan, and Daniel
  Chalef.
\newblock Zep: A temporal knowledge graph architecture for agent memory, 2025.
\newblock URL \url{https://arxiv.org/abs/2501.13956}.

\bibitem[Rusu et~al.(2026)Rusu, Khanzadeh, and Alalfi]{Selective-Forgetting}
Theo Rusu, Sourena Khanzadeh, and Manar Alalfi.
\newblock Selective forgetting: A graph-based memory framework for long-term
  llm agents, 2026.
\newblock URL \url{https://arxiv.org/abs/2608.28978}.

\bibitem[Shanbhogue et~al.(2026)Shanbhogue, Li, Zhang, Ábrego, Huang, Jain,
  Salz, Goenka, Hegde, Ma, Chen, Wu, Dabral, Samari, Poulet, Cer, Chen,
  Suganathan, Hui, Andonov, Schlattner, Han, Naim, Lowe, Pchelin, Yang, Chen,
  Ding, Zhang, Heigold, et~al.]{gemini-embedding}
Madhuri Shanbhogue, Zhe Li, Shanfeng Zhang, Gustavo~Hernández Ábrego,
  Shih-Cheng Huang, Aashi Jain, Daniel Salz, Sonam Goenka, Chaitra Hegde,
  Ji~Ma, Feiyang Chen, Jiaxing Wu, Tanmaya Dabral, Babak Samari, Kevin Poulet,
  Daniel Cer, Kaifeng Chen, Paul Suganathan, Hui Hui, Jovan Andonov, Philippe
  Schlattner, Jay Han, Iftekhar Naim, Wing Lowe, Vladimir Pchelin, Albert Yang,
  Yi-Ting Chen, Zhongli Ding, Grace Zhang, Georg Heigold, et~al.
\newblock Gemini embedding 2: A native multimodal embedding model from gemini,
  2026.
\newblock URL \url{https://arxiv.org/abs/2605.27295}.

\bibitem[Smarandache(2020)]{smarandache2020}
Florentin Smarandache.
\newblock Extension of hypergraph to n-superhypergraph and to plithogenic
  n-superhypergraph, and extension of hyperalgebra to n-ary
  (classical-/neutro-/anti-)hyperalgebra.
\newblock \emph{Neutrosophic Sets and Systems}, 33:\penalty0 290–296, May
  2020.
\newblock URL \url{https://fs.unm.edu/nss8/index.php/111/article/view/198}.

\bibitem[Song et~al.(2026)Song, Wang, Ma, Fu, Lin, Liu, Wang, Deng, Yu, and
  Zhang]{REALM}
Yuanyi Song, Yukai Wang, Xinbei Ma, Zhihui Fu, Jianghao Lin, Weiwen Liu, Jun
  Wang, Huarong Deng, Yong Yu, and Weinan Zhang.
\newblock Retrieval-driven memory reconsolidation for long-term llm agents,
  2026.
\newblock URL \url{https://arxiv.org/abs/2609.16053}.

\bibitem[Sun et~al.(2026)Sun, Lin, Xue, Wang, Yao, Qian, Xu, Li, Liu, Pan, Sun,
  Baker, and Zhou]{PMMC}
Jingyu Sun, Yan Lin, Yuyang Xue, Yifan Wang, Zhengtao Yao, Rui Qian, Zefeng Xu,
  Jiachen Li, Xianyang Liu, Jiancheng Pan, Jingyuan Sun, Syed~Murtuza Baker,
  and Hongpeng Zhou.
\newblock Pmmc: Prospective multimodal memory compilation for long-term lvlm
  agents, 2026.
\newblock URL \url{https://arxiv.org/abs/2608.00962}.

\bibitem[Tan et~al.(2026)Tan, Gao, and Wang]{CABLE}
Zheling Tan, Jin Gao, and Dequan Wang.
\newblock {CABLE}: Extending the reach of memory retrieval via complementary
  antecedent-based linking and expansion.
\newblock In \emph{Third Conference on Language Modeling}, 2026.
\newblock URL \url{https://openreview.net/forum?id=Yh0FdAdJc7}.

\bibitem[Tao et~al.(2026)Tao, Zheng, Xu, Du, Shao, Wang, Chen, Jin, Zhu, Yu,
  Wang, Liu, Qin, Zhang, Yang, and Wang]{LVOmniBench}
Keda Tao, Yuhua Zheng, Jia Xu, Wenjie Du, Kele Shao, Hesong Wang, Xueyi Chen,
  Xin Jin, Junhan Zhu, Bohan Yu, Weiqiang Wang, Jian Liu, Can Qin, Yulun Zhang,
  Ming-Hsuan Yang, and Huan Wang.
\newblock Lvomnibench: Pioneering long audio-video understanding evaluation for
  omnimodal llms, 2026.
\newblock URL \url{https://arxiv.org/abs/2603.19217}.

\bibitem[Tian et~al.(2026)Tian, Zhang, Tian, Chen, Li, Zhang, and Zhou]{AdaMM}
Zhoujin Tian, Hao Zhang, Yao Tian, Cheng Chen, Yakun Li, Lei Zhang, and
  Xiaofang Zhou.
\newblock Beyond retrieval: Analytic memory for multimodal agents, 2026.
\newblock URL \url{https://arxiv.org/abs/2607.29440}.

\bibitem[Wan et~al.(2026)Wan, Wu, and Lyu]{SodaMem}
Fengrong Wan, Chengcan Wu, and Ningtao Lyu.
\newblock Sodamem: Evidence-grounded temporal graph memory for llm agents,
  2026.
\newblock URL \url{https://arxiv.org/abs/2608.08055}.

\bibitem[Wang et~al.(2026{\natexlab{a}})Wang, Zhu, Sun, Zhang, Li, Liu, Wen,
  Tu, Ren, Zhang, Yuan, and Zhang]{MemForest-EventTree}
Junxi Wang, Jiayi Zhu, Te~Sun, Chen Zhang, Siyuan Li, Xuyang Liu, Zichen Wen,
  Xiaobing Tu, Jinkui Ren, Xiantao Zhang, Ziqi Yuan, and Linfeng Zhang.
\newblock Memforest: Efficient agent memory management via eventtree
  partitioning and progressive merging.
\newblock In \emph{The Fortieth Annual Conference on Neural Information
  Processing Systems}, 2026{\natexlab{a}}.
\newblock URL \url{https://openreview.net/forum?id=y5eRcv808g}.

\bibitem[Wang et~al.(2026{\natexlab{b}})Wang, Wang, Zeng, Zhang, Zhang, Guo,
  Zhang, Huang, Chen, Chen, Xie, and Ding]{VimRAG}
Qiuchen Wang, Shihang Wang, Yu~Zeng, Qiang Zhang, Fanrui Zhang, Zhuoning Guo,
  Bosi Zhang, Wenxuan Huang, Lin Chen, Zehui Chen, Pengjun Xie, and Ruixue
  Ding.
\newblock Navigating massive visual context in retrieval-augmented generation
  via multimodal memory graph.
\newblock In Tong Zhang, Miroslav Dudik, Martin Jaggi, Alekh Agarwal, Sharon
  Li, Dale Schuurmans, Jerry Zhu, Felix Berkenkamp, Hanze Dong, and Alberto
  Bietti (eds.), \emph{Proceedings of the 43rd International Conference on
  Machine Learning}, volume 306 of \emph{Proceedings of Machine Learning
  Research}, pp.\  131006--131031. PMLR, 06--11 Jul 2026{\natexlab{b}}.
\newblock URL \url{https://proceedings.mlr.press/v306/wang26ip.html}.

\bibitem[Wang \& Chen(2025)Wang and Chen]{MIRIX}
Yu~Wang and Xi~Chen.
\newblock Mirix: Multi-agent memory system for llm-based agents, 2025.
\newblock URL \url{https://arxiv.org/abs/2507.07957}.

\bibitem[Wang(2026)]{TOKI}
Ziming Wang.
\newblock Toki: A bitemporal operator algebra for contradiction resolution in
  llm-agent persistent memory, 2026.
\newblock URL \url{https://arxiv.org/abs/2606.06240}.

\bibitem[Wu et~al.(2025)Wu, Wang, Yu, Zhang, Chang, and Yu]{longmemeval}
Di~Wu, Hongwei Wang, Wenhao Yu, Yuwei Zhang, Kai-Wei Chang, and Dong Yu.
\newblock Longmemeval: Benchmarking chat assistants on long-term interactive
  memory.
\newblock In Y.~Yue, A.~Garg, N.~Peng, F.~Sha, and R.~Yu (eds.),
  \emph{International Conference on Learning Representations}, volume 2025,
  pp.\  86809--86836, 2025.
\newblock URL
  \url{https://proceedings.iclr.cc/paper_files/paper/2025/file/d813d324dbf0598bbdc9c8e79740ed01-Paper-Conference.pdf}.

\bibitem[Wu et~al.(2026)Wu, Zhang, Lin, Xu, Xu, Chen, Zou, Chen, Zhang, Liu,
  Yu, and Wang]{GAM}
Zhaofen Wu, Hanrong Zhang, Fulin Lin, Wujiang Xu, Xinran Xu, Yankai Chen,
  Henry~Peng Zou, Shaowen Chen, Weizhi Zhang, Xue Liu, Philip~S. Yu, and
  Hongwei Wang.
\newblock {GAM}: Hierarchical graph-based agentic memory for {LLM} agents.
\newblock In Maria Liakata, Viviane~P. Moreira, Jiajun Zhang, and David Jurgens
  (eds.), \emph{Proceedings of the 64th Annual Meeting of the {A}ssociation for
  {C}omputational {L}inguistics (Volume 1: Long Papers)}, pp.\  34647--34664,
  San Diego, California, United States, July 2026. Association for
  Computational Linguistics.
\newblock ISBN 979-8-89176-390-6.
\newblock \doi{10.18653/v1/2026.acl-long.1600}.
\newblock URL \url{https://aclanthology.org/2026.acl-long.1600/}.

\bibitem[Xu et~al.(2026)Xu, Yang, and Huang]{HyperSkill}
Ruiyao Xu, Tiankai Yang, and Wei-Chieh Huang.
\newblock Hyperskill: Self-evolving llm agents via hypergraph-structured skill
  memory, 2026.
\newblock URL \url{https://arxiv.org/abs/2608.16114}.

\bibitem[Xu et~al.(2025)Xu, Liang, Mei, Gao, Tan, and Zhang]{A-Mem}
Wujiang Xu, Zujie Liang, Kai Mei, Hang Gao, Juntao Tan, and Yongfeng Zhang.
\newblock A-mem: Agentic memory for llm agents.
\newblock In D.~Belgrave, C.~Zhang, H.~Lin, R.~Pascanu, P.~Koniusz,
  M.~Ghassemi, and N.~Chen (eds.), \emph{Advances in Neural Information
  Processing Systems}, volume 38, Main Conference, pp.\  17577--17604. Curran
  Associates, Inc., 2025.
\newblock \doi{10.52202/085713-0593}.
\newblock URL
  \url{https://proceedings.neurips.cc/paper_files/paper/2025/file/19909c36f51abc4856b4560aff3d36d6-Paper-Conference.pdf}.

\bibitem[Yacoubi et~al.(2026)Yacoubi, Schmidt, Petrovic, Frikha, Kirchhoff, and
  Knoll]{MemoryLACE}
Meriem Yacoubi, Pia Schmidt, Nenad Petrovic, Ahmed Frikha, Martin Kirchhoff,
  and Alois Knoll.
\newblock Memorylace: Memory lifecycle-aware consolidation and evidence
  retrieval, 2026.
\newblock URL \url{https://arxiv.org/abs/2609.03201}.

\bibitem[Yang et~al.(2026{\natexlab{a}})Yang, Zhou, Xiao, Dong, Zhuang, Zhang,
  Wang, Hong, Yuan, Xiang, Chen, Zhou, Zhang, Liu, Su, Wang, Chang, and
  Huang]{Graph-Agent-Memory-Survey}
Chang Yang, Chuang Zhou, Yilin Xiao, Su~Dong, Luyao Zhuang, Yujing Zhang, Zhu
  Wang, Zijin Hong, Zheng Yuan, Zhishang Xiang, Shengyuan Chen, Huachi Zhou,
  Qinggang Zhang, Ninghao Liu, Jinsong Su, Xinrun Wang, Yi~Chang, and Xiao
  Huang.
\newblock Graph-based agent memory: Taxonomy, techniques, and applications.
\newblock \emph{IEEE Transactions on Knowledge and Data Engineering}, pp.\
  1–30, 2026{\natexlab{a}}.
\newblock ISSN 2326-3865.
\newblock \doi{10.1109/tkde.2026.3768705}.
\newblock URL \url{http://dx.doi.org/10.1109/TKDE.2026.3768705}.

\bibitem[Yang et~al.(2026{\natexlab{b}})Yang, An, Li, Yi, Chen, He, and
  Li]{MACE}
Kairui Yang, Minghao An, Xunkai Li, Ziheng Yi, Zekai Chen, Guangyuan He, and
  Rong-Hua Li.
\newblock Mace: Memory-agent co-evolution with adaptive memory graphs for
  multi-agent systems, 2026{\natexlab{b}}.
\newblock URL \url{https://arxiv.org/abs/2609.21533}.

\bibitem[Yang et~al.(2026{\natexlab{c}})Yang, Chen, He, Jiang, Galley, Wang,
  Gao, Han, and Zhai]{PlugMem}
Ke~Yang, Zixi Chen, Xuan He, Jize Jiang, Michel Galley, Chenglong Wang,
  Jianfeng Gao, Jiawei Han, and Chengxiang Zhai.
\newblock {P}lug{M}em: A task-agnostic plugin memory module for {LLM} agents.
\newblock In Tong Zhang, Miroslav Dudik, Martin Jaggi, Alekh Agarwal, Sharon
  Li, Dale Schuurmans, Jerry Zhu, Felix Berkenkamp, Hanze Dong, and Alberto
  Bietti (eds.), \emph{Proceedings of the 43rd International Conference on
  Machine Learning}, volume 306 of \emph{Proceedings of Machine Learning
  Research}, pp.\  144329--144386. PMLR, 06--11 Jul 2026{\natexlab{c}}.
\newblock URL \url{https://proceedings.mlr.press/v306/yang26g.html}.

\bibitem[Yeo et~al.(2026)Yeo, Kim, Yoon, and Hwang]{WorldMM}
Woongyeong Yeo, Kangsan Kim, Jaehong Yoon, and Sung~Ju Hwang.
\newblock Worldmm: Dynamic multimodal memory agent for long video reasoning.
\newblock In \emph{2026 IEEE/CVF Conference on Computer Vision and Pattern
  Recognition (CVPR)}, pp.\  25446–25456. IEEE, 2026.
\newblock \doi{10.1109/cvpr54509.2026.02388}.
\newblock URL \url{http://dx.doi.org/10.1109/cvpr54509.2026.02388}.

\bibitem[Yue et~al.(2026{\natexlab{a}})Yue, Hu, Sheng, Zhou, Zhang, Liu, Guo,
  and Deng]{HyperMem}
Juwei Yue, Chuanrui Hu, Jiawei Sheng, Zuyi Zhou, Wenyuan Zhang, Tingwen Liu,
  Li~Guo, and Yafeng Deng.
\newblock {H}yper{M}em: Hypergraph memory for long-term conversations.
\newblock In Maria Liakata, Viviane~P. Moreira, Jiajun Zhang, and David Jurgens
  (eds.), \emph{Proceedings of the 64th Annual Meeting of the {A}ssociation for
  {C}omputational {L}inguistics (Volume 1: Long Papers)}, pp.\  35237--35254,
  San Diego, California, United States, July 2026{\natexlab{a}}. Association
  for Computational Linguistics.
\newblock ISBN 979-8-89176-390-6.
\newblock \doi{10.18653/v1/2026.acl-long.1627}.
\newblock URL \url{https://aclanthology.org/2026.acl-long.1627/}.

\bibitem[Yue et~al.(2026{\natexlab{b}})Yue, Wang, Zhang, Zheng, and
  Zhang]{HiGram}
Xiawei Yue, Boran Wang, Xiaoqing Zhang, Shuxin Zheng, and Ziwei Zhang.
\newblock Hierarchical graph memory for llm agents with path-level localization
  and rewrite, 2026{\natexlab{b}}.
\newblock URL \url{https://arxiv.org/abs/2608.05095}.

\bibitem[Zhang et~al.(2025)Zhang, Fu, Wang, Wan, Yu, and Yan]{G-Memory}
Guibin Zhang, Muxin Fu, Kun Wang, Frank Wan, Miao Yu, and Shuicheng Yan.
\newblock G-memory: Tracing hierarchical memory for multi-agent systems.
\newblock In D.~Belgrave, C.~Zhang, H.~Lin, R.~Pascanu, P.~Koniusz,
  M.~Ghassemi, and N.~Chen (eds.), \emph{Advances in Neural Information
  Processing Systems}, volume 38, Main Conference, pp.\  12988--13018. Curran
  Associates, Inc., 2025.
\newblock \doi{10.52202/085713-0439}.
\newblock URL
  \url{https://proceedings.neurips.cc/paper_files/paper/2025/file/136a45cd9b841bf785625709a19c6508-Paper-Conference.pdf}.

\bibitem[Zhang et~al.(2026)Zhang, Xia, Wang, Liu, Xiong, and
  Wang]{Collaborative-VLM-Memory}
Huixin Zhang, Shao-Jun Xia, Di~Wang, Liangxi Liu, Hainan Xiong, and Zihao Wang.
\newblock Collaborative memory for multi-agent vlm systems, 2026.
\newblock URL \url{https://arxiv.org/abs/2609.17921}.

\bibitem[Zhao et~al.(2026)Zhao, Chen, Feng, Li, Zhang, Lu, Lu, Wang, Wang, Xu,
  Li, Li, and Chen]{MESA}
Beidi Zhao, Yaoqi Chen, Yuru Feng, Menghao Li, Qianxi Zhang, Baotong Lu, Jianan
  Lu, Zhirui Wang, Xinjiang Wang, Shusen Xu, Zengzhong Li, Xiaoxiao Li, and
  Qi~Chen.
\newblock Mesa:task-adaptive multi-structure evidence selection for
  long-horizon agent memory, 2026.
\newblock URL \url{https://arxiv.org/abs/2608.10108}.

\bibitem[Zhou et~al.(2026{\natexlab{a}})Zhou, Zhang, Yu, Meng, Zhou, Lam, and
  Yu]{HGMEM}
Chulun Zhou, Chunkang Zhang, Guoxin Yu, Fandong Meng, Jie Zhou, Wai Lam, and
  Mo~Yu.
\newblock {HGM}em: Hypergraph-based working memory to improve multi-step {RAG}
  for long-context complex relational modeling.
\newblock In Tong Zhang, Miroslav Dudik, Martin Jaggi, Alekh Agarwal, Sharon
  Li, Dale Schuurmans, Jerry Zhu, Felix Berkenkamp, Hanze Dong, and Alberto
  Bietti (eds.), \emph{Proceedings of the 43rd International Conference on
  Machine Learning}, volume 306 of \emph{Proceedings of Machine Learning
  Research}, pp.\  166312--166333. PMLR, 06--11 Jul 2026{\natexlab{a}}.
\newblock URL \url{https://proceedings.mlr.press/v306/zhou26bk.html}.

\bibitem[Zhou et~al.(2026{\natexlab{b}})Zhou, Zhang, Fan, He, Chen, Geng, Torr,
  and Yin]{LatticeMind}
Heng Zhou, Lian Zhang, Yutao Fan, Tiancheng He, Siki Chen, Hejia Geng, Philip
  Torr, and Zhenfei Yin.
\newblock {L}attice{M}ind: A conflict-aware memory primitive for multi-agent
  systems.
\newblock In Hung-Yi Lee, Sunipa Dev, Junyi~Jessy Li, and Desmond Elliott
  (eds.), \emph{Proceedings of the 2026 Conference on Empirical Methods in
  Natural Language Processing}, pp.\  35653--35672, Budapest, Hungary, October
  2026{\natexlab{b}}. Association for Computational Linguistics.
\newblock ISBN 979-8-89176-459-0.
\newblock \doi{10.18653/2026.emnlp-main.1564}.
\newblock URL \url{https://aclanthology.org/2026.emnlp-main.1564/}.

\bibitem[Zhou et~al.(2026{\natexlab{c}})Zhou, Yu, Wen, Zheng, Zheng, Wu, Zhou,
  Wu, and Shen]{ChronoProfiler}
Wenqi Zhou, Zhuorui Yu, Kaiao Wen, Hao Zheng, Xinyi Zheng, Peiran Wu, Enmin
  Zhou, Chi-Hao Wu, and Junxiao Shen.
\newblock To memories and beyond: From remembering to knowing you across
  long-term multimodal personal archives, 2026{\natexlab{c}}.
\newblock URL \url{https://arxiv.org/abs/2609.19167}.

\end{thebibliography}
\bibliographystyle{iclr2027_conference}
\endgroup

\pagebreak
\appendix
\setlength{\intextsep}{12pt plus 2pt minus 2pt}%
\section*{Appendix} 

\section{Prompts Used in SuperMem}\label{app:prompt}

SuperMem itself runs without prompts: writing, recall and consolidation follow
Eqs.~\ref{eq:nodes}--\ref{eq:past}. Prompts enter only in the shared rendering $r(m)$ of each file
(\S\ref{app:prompt-render}) and in the frozen backbone $f$ of Eq.~\ref{eq:protocol}
(\S\ref{app:prompt-f}), both identical for every row of Table~\ref{tab:main}. All are verbatim,
\texttt{\{\,\}} marks a field filled per call, and every call runs at temperature~0, so the rows of Table~\ref{tab:main} differ only in what their memories recall.

\vfill
\subsection{Shared Media Rendering Prompt}\label{app:prompt-render}

Each file $m$ is rendered once by \texttt{gemini-2.5-flash-lite}, whatever the backbone, with the
prompt of its modality (Figure~\ref{fig:prompt-render}). The reply, at most 160 tokens and tagged
with its modality (e.g.\ \texttt{[image]}), is $r(m)$, cached per file so that every row, backbone
and question reads the same text. In SuperMem, $r(m)$ joins the unit text $\tilde c_t$
(Eq.~\ref{eq:nodes}), reaching the unit node and the lexical term of Eq.~\ref{eq:score}, while
media nodes embed the file itself; a note carries $r(m)$ for any file $f$ cannot read
(Eq.~\ref{eq:deliver}).

\vfill
\begin{tcolorbox}[colback=promptRender,colframe=promptFrame,boxrule=0.8pt,arc=1pt,
  left=4pt,right=4pt,top=3pt,bottom=3pt,before skip=4pt,after skip=0pt]
\promptfont\scriptsize
\begin{tabular}{@{}p{0.31\linewidth}@{\hspace{0.035\linewidth}}p{0.31\linewidth}@{\hspace{0.035\linewidth}}p{0.31\linewidth}@{}}
{\raggedright\textbf{-Image-}\newline Describe this image so it can be retrieved later by a text
query: what it shows, the entities in it, and any text or numbers it contains. Two to three
sentences.\par}
&
{\raggedright\textbf{-Audio-}\newline Transcribe the speech in this audio verbatim, then name the
non-speech sounds, the speakers and the setting. If there is no speech, describe the sounds. Two
to three sentences.\par}
&
{\raggedright\textbf{-Video-}\newline Describe this video so it can be retrieved later by a text
query: what happens and in what order, who or what appears, any on-screen text, and what is
said. Two to three sentences.\par}
\end{tabular}
\end{tcolorbox}
\captionof{figure}{Prompts of the shared rendering $r(m)$ in Eq.~\ref{eq:nodes}; the file $m$
precedes the prompt in one user turn. Figure~\ref{fig:prompt-case} shows two renderings from the run as the lines
tagged \texttt{[image]} and \texttt{[audio]}.}
\label{fig:prompt-render}

\vfill
\subsection{Answering Prompts of the Backbone}\label{app:prompt-f}

The backbone $f$ is a planner and a solver on one model (Figure~\ref{fig:prompt-f}): the planner
turns the recalled notes and the question into at most three steps (200 tokens), and the solver
answers from the delivered files $\mathcal F_q$, the notes, the plan and the question (1,600
tokens). A note is one recalled first-level hyperedge $e$: a header with its stream, the text part $s^{\mathsf{txt}}_q(e)$, the
similarities $s^{\mu}_q(e)$ of Eq.~\ref{eq:score} and its files, then its text $\tilde c_e$, whole for
the top $n_{\mathrm{full}}=5$ notes and an $\ell_{\mathrm w}=1{,}200$-character window otherwise.

\vfill
\begin{tcolorbox}[colback=promptBackbone,colframe=promptFrame,boxrule=0.8pt,arc=1pt,
  left=4pt,right=4pt,top=3pt,bottom=3pt,before skip=4pt,after skip=0pt]
\promptfont\scriptsize\raggedright\setlength{\parskip}{1pt}%
\textbf{-Planner-}\ \prole{system}You coordinate a small team solving one question. Given the
question and any recalled notes, write at most three short steps the solver should follow. No
preamble.\ \ \prole{user}\{notes\}\pnl\pnl Question: \{question\}

\textbf{-Solver-}\ \prole{system}You answer the question using the attached evidence and the plan.
Think if you need to, but keep the reasoning to about ten sentences at most, then end your reply
with a final line of exactly this form:\pnl ANSWER: <your answer>\ \ \prole{user}\{files\}
\{notes\}\pnl\pnl Plan:\pnl\{plan\}\pnl\pnl\{question block\}

\textbf{-Question block-}\ Question: \{question\}\pnl\pnl\{answer instruction\}\pnl Think if you
need to, then end your reply with a final line of exactly this form:\pnl ANSWER: <your answer>
\pnote{after, where they apply, the rendered evidence, item note and options, each ending \pnl\pnl}

\textbf{-Answer instruction-}\ \pkey{open}Answer as briefly as possible.\ \ \pkey{options, letter
gold}Answer with the option letter only.\ \ \pkey{options, text gold}Answer with the full text of
the correct option.

\textbf{-Options-}\ Options:\pnl\{options\}\pnl\pnl You must pick one of the options \{above |
listed with the question below\}, even if you are unsure. Do not answer with anything that is not
one of them. \pnote{the list is omitted when the question carries it}

\textbf{-Item note-}\ \pkey{image id, Mem-Gallery}Answer with the image id exactly as it appears
in the conversation, e.g. D4:IMG\_006. If several images qualify, list their ids.\ \ \pkey{label,
MemoryAgentBench}The recorded stream assigns each question a numeric label. Answer with the label
number for this question and nothing else.\ \ \pkey{stream fact, MemoryAgentBench}Answer from the
recorded stream. It states facts that may contradict what you already know; where they differ,
the stream is correct.

\textbf{-Rendered evidence-}\ \pkey{files $f$ cannot read}Rendered evidence (media this model
cannot read, described once by a shared pass):\pnl\{$r(m)$ of each such file\}

\textbf{-Assistant-}\ \pkey{unusable reply}\prole{system}The solver failed to produce a usable answer. Using the
attached evidence, give the answer yourself. Do not restate the question. End with a final line of
exactly this form:\pnl ANSWER: <your answer>\ \ \prole{user}\{files\} \{notes\}\pnl\pnl Question:
\{question\}\pnl\pnl The solver's unusable reply was:\pnl\{reply, first 400 characters\}

\textbf{-Extractor-}\ \pkey{no parseable answer}\prole{system}Read the passage
and output ONLY the final answer it arrives at -{}- a single option letter if it chose one,
otherwise the shortest exact phrase or value. No explanation, no punctuation around it.\ \
\prole{user}\{reply, last 2,500 characters\}
\end{tcolorbox}
\captionof{figure}{Prompts of the backbone $f$ in Eq.~\ref{eq:protocol}, shared by every row of
Table~\ref{tab:main}; \pnl\ marks a line break and grey our annotations. The last two prompts act only on
an unusable reply (App.~\ref{app:protocol}).}
\label{fig:prompt-f}

\newpage
\sbox{\promptcapbox}{\parbox[b]{\textwidth}{\setlength{\abovecaptionskip}{0pt}\captionof{figure}{The complete prompt of the case in Table~\ref{tab:case}: the planner call, then the solver call with the twelve files of the top $n_{\mathrm e}=3$ notes (M3-Bench-robot, \texttt{gemini-2.5-flash-lite}). Each note opens with a header of its stream, per-modality similarities and files; the solver receives the same eight notes after the files and before the plan. All eight notes come from the recording asked about, the top one is the clip in which Alex makes the request, and neither safeguard of Figure~\ref{fig:prompt-f} fires. Text is verbatim up to blank lines; grey marks our annotations, and \textcolor{black!50}{[\dots]} note text elided for space.}\label{fig:prompt-case}}}%
\noindent\begin{minipage}[b][\textheight][t]{\textwidth}
\begin{tcolorbox}[colback=promptCase,colframe=promptFrame,boxrule=0.8pt,arc=1pt,
  left=5pt,right=5pt,top=4pt,bottom=4pt,before skip=0pt,after skip=0pt,
  height=\dimexpr\textheight-\ht\promptcapbox-\dp\promptcapbox-4pt\relax]
\promptfont\scriptsize\raggedright\setlength{\parskip}{1.2pt}%
\prole{system}You coordinate a small team solving one question. Given the question and any recalled notes, write at most three short steps the solver should follow. No preamble.

\prole{user}Recalled notes:\newline - [recalled from stream bedroom\_07; matched by text 0.73, image 0.34, audio 0.63; files: f00034, f00035, f00036, a00011] [hyperedge over text+image+audio] Recorded stream bedroom\_07 clip 11 (22:00-24:00)\newline Spoken: Jinx:Round eyes yes okay. Alex:And hey Robot get me some clue thank you. Robot:Ok. Jinx:We need some eyes...small eyes or big eyes? Alex:Small eyes okay. Amanda:I want big eyes okay. Amanda:What about two small eyes and one big eyes okay. Alex:Okay. Amanda:I will do it by myself. Jinx:Okay. Jinx:Just slow down and pay attention to it don't hurt yourself. Jinx:Don't hurt your fingers. Jinx:Wow one eyes. Alex:Wow. Amanda:It's so small. Jinx:Yeah I think that's right I like the small. Jinx:Slow down. Jinx:Wow oh this big eyes... Jinx:The edge is a little sharp. Amanda:Really sharp okay. Jinx:Where's the glue? Alex:Oh. Jinx:Thank you. Alex:It's really funny right? Alex:Yeah I like it... Jinx:So small. Alex:Wow it's so cute... Amanda:Like this.\newline [image] The image shows a modern entryway with white walls and marble stairs. A black chair is visible in the foreground, and a pair of shoes rests on a mat near a white door. The scene is brightly lit, creating a clean and minimalist aesthetic.\newline [image] Three people are gathered around a small table, appearing to be engaged in a craft or activity. The person in the center, wearing a blue sweater, is focused on something on the table, while the person to their left, in a tan jacket, holds a small object. A person in a black sweatshirt is seated on the right, also looking towards the table.\newline [image] In this image, three people are gathered around a table, seemingly engaged in a craft or activity. The scene is indoors, with curtains in the background and a wall with electrical outlets. One person is wearing a tan jacket, another a dark sweater, and the third a dark top.\newline [audio] Okay, and uh, hey robot, can you find some glue? Thank you. Okay.\newline **Non-speech sounds:**\newline The audio contains the sound of someone speaking, interspersed with the sound of a robot's voice. There are also sounds of paper rustling and a slight whirring noise, possibly from the robot.\newline **Speakers:**\newline There are two speakers: a human and a robot.\newline **Setting:**\newline The setting appears to be a workshop or a craft area, given the mention of glue and the sounds of paper.\newline - [recalled from stream bedroom\_07; matched by text 0.66, image 0.35, audio 0.57; files: f00031, f00032, f00033, a00010] [hyperedge over text+image+audio] Recorded stream bedroom\_07 clip 10 (20:00-22:00)\newline Spoken: Jinx:No I think this is so difficult. Alex:And just fold it. Jinx:Fold it about once or \pgap\newline - [recalled from stream bedroom\_07; matched by text 0.65, image 0.33, audio 0.60; files: f00022, f00023, f00024, a00007] [hyperedge over text+image+audio] Recorded stream bedroom\_07 clip 07 (14:00-16:00)\newline Spoken: Jinx:You're talking about the film right? Amanda:yes. Amanda:So you wanna teach us to do \pgap\newline - [recalled from stream bedroom\_07; matched by text 0.66, image 0.33, audio 0.61; files: f00007, f00008, f00009, a00002] [hyperedge over text+image+audio] Recorded stream bedroom\_07 clip 02 (04:00-06:00)\newline Spoken: Alex:I look this way ... Alex:Very interesting... Jinx:It's interesting... Jinx:Wow! \pgap\newline - [recalled from stream bedroom\_07; matched by text 0.64, image 0.35, audio 0.58; files: f00025, f00026, f00027, a00008] [hyperedge over text+image+audio] Recorded stream bedroom\_07 clip 08 (16:00-18:00)\newline Spoken: Amanda:What should we do now? Alex:But we don't have the scissors yeah. Alex:So Jinx can \pgap\newline - [recalled from stream bedroom\_07; matched by text 0.63, image 0.34, audio 0.63; files: f00013, f00014, f00015, a00004] [hyperedge over text+image+audio] Recorded stream bedroom\_07 clip 04 (08:00-10:00)\newline \pgap\ to a bed, looking down at a small table. A young man is seated at the table, engrossed in a tablet, \pgap\newline - [recalled from stream bedroom\_07; matched by text 0.64, image 0.34, audio 0.61; files: f00019, f00020, f00021, a00006] [hyperedge over text+image+audio] Recorded stream bedroom\_07 clip 06 (12:00-14:00)\newline \pgap\ Alex:Ah oh but it's a little bit boring. Amanda:Boring yeah not horrible at all. Alex:Yes... \pgap\newline - [recalled from stream bedroom\_07; matched by text 0.61, image 0.32, audio 0.68; files: f00010, f00011, f00012, a00003] [hyperedge over text+image+audio] Recorded stream bedroom\_07 clip 03 (06:00-08:00)\newline \pgap\ and white pants, while the person in the middle is wearing a blue jacket. The person on the right \pgap\newline Question: On which side of Amanda was Alex sitting when he told the robot to get the glue?

\prole{assistant (planner)}1. Identify the specific instance where Alex asks the robot for glue.\newline 2. Locate the description of the seating arrangement or relative positions of Alex and Amanda at that moment.\newline 3. Determine Alex's position relative to Amanda.

\prole{system}You answer the question using the attached evidence and the plan. Think if you need to, but keep the reasoning to about ten sentences at most, then end your reply with a final line of exactly this form:\newline ANSWER: <your answer>

\prole{user}\pmedia{f00034.jpg} \pmedia{f00035.jpg} \pmedia{f00036.jpg} \pmedia{a00011.mp3} \pmedia{f00031.jpg} \pmedia{f00032.jpg} \pmedia{f00033.jpg} \pmedia{a00010.mp3} \pmedia{f00022.jpg} \pmedia{f00023.jpg} \pmedia{f00024.jpg} \pmedia{a00007.mp3}\newline Recalled notes:\newline\pnote{the eight notes above, unchanged}\newline Plan:\newline 1. Identify the specific instance where Alex asks the robot for glue.\newline 2. Locate the description of the seating arrangement or relative positions of Alex and Amanda at that moment.\newline 3. Determine Alex's position relative to Amanda.\newline Question: On which side of Amanda was Alex sitting when he told the robot to get the glue?\newline Answer as briefly as possible.\newline Think if you need to, then end your reply with a final line of exactly this form:\newline ANSWER: <your answer>

\prole{assistant (solver)}Alex asked the robot to get glue while he was sitting on the right side of Amanda. The image shows Alex on the right, and Amanda on the left, both looking at the table.\newline ANSWER: Right
\end{tcolorbox}
\vfill
\noindent\usebox{\promptcapbox}
\end{minipage}

\clearpage

\section{Theoretical Proof}
\label{app:proofs}

This appendix proves the three propositions of \S\ref{sec:method} in the notation defined there. Every statement concerns the construction of SuperMem itself, so each proof is exact and holds for any encoder $\phi$, backbone $f$ and benchmark $\mathcal D$. Section~\ref{sec:experiments} then tests each claim: Proposition~1 by the arity sweep of RQ3, Proposition~2 by the modality gap of RQ4, and Proposition~3 by the repeated writes of RQ5.

\subsection{Proof of Proposition 1}
\label{app:proof1}
\textbf{Proposition 1.} \textit{Text-surrogate, pairwise and flat memories are all special cases of SuperMem, since restricting its store $\mathcal H$ or episode count $k_2$ as in Eq.~\ref{eq:restrict} recovers each under the same recall rules.}
\begin{proof}
Call a memory design a special case of SuperMem when a restriction of the store $\mathcal H=(\mathcal V,\mathcal E^{(1)},\mathcal E^{(2)})$ of Eq.~(\ref{eq:super}), or of its hyperparameters, reproduces the design's store while Eqs.~(\ref{eq:score})--(\ref{eq:deliver}) keep their form. We exhibit such a restriction for each design and prove every inclusion strict.

\emph{Text surrogate.} Replace every unit's node set by its text part, $V_t\mapsto V_t^{\mathsf{txt}}=\{v^{\circ}_t\}\cup\{v_{t,j}\}_{j=1}^{J_t}$, and deliver no raw files. Because $\tilde c_t=c_t\oplus r(\mathcal M_t)$ already contains the rendering of every file, each edge stores exactly the unit's text together with a textual surrogate of its media, which is the record a surrogate memory keeps. In Eq.~(\ref{eq:score}) $\Sigma_e=\varnothing$ for every edge, so the media term vanishes and
\begin{equation}
s(e)=s^{\mathsf{txt}}_q(e)=(1-\lambda_q)\max_{v\in e^{\mathsf{txt}}}\cos(z_q,z_v)+\lambda_q\,b_q(e),\qquad \mathcal F_q=\varnothing,
\end{equation}
which is dense-plus-lexical retrieval over captioned units, exactly as in a text-surrogate memory.

\emph{Pairwise.} Replace each $e_t$ by the $|\mathcal M_t|$ edges $e_t^{(m)}=e_t^{\mathsf{txt}}\cup\{v_m\}$, $m\in\mathcal M_t$ (and by $e_t^{\mathsf{txt}}$ alone when $\mathcal M_t=\varnothing$). Each edge then relates the unit's text to one file, i.e.\ the unit becomes binary text-medium relations. This is the arity-restricted configuration $|e^{\mathrm{med}}|\le1$, under which $|\Sigma_e|\le1$ and the media term of Eq.~(\ref{eq:score}) reduces to the pairwise relevance \mbox{$w_{\mathrm{med}}[s^{\kappa(m)}_q(e_t^{(m)})-\tilde s^{\kappa(m)}_q]_+$} of text and one file.

\emph{Flat.} Take $k_2\ge|\mathcal E^{(2)}|$, so that the super level is skipped. Then $\mathrm{Top}_{k_2}(g)=\mathcal E^{(2)}$ and, since every first-level edge belongs to the hyperedge $E_S$ of its stream, $\mathcal C_q=\mathcal L_q\cap\bigcup_{S}E_S=\mathcal L_q$, so $g$ no longer influences $\mathcal K_q$ and recall is a top-$k_1$ search over first-level edges, which is exactly a flat memory.

\emph{Strict containment.} The converse inclusions fail: the surrogate holds no vector of any medium, the pairwise memory has no edge containing two media of one unit, and the flat memory has no set of edges that is itself scored, whereas $\mathcal H$ has all three. Hence SuperMem strictly contains each design.

\emph{Whole-unit delivery.} Containment also has an operational consequence. Let a unit $x_t$ carry $n=|\mathcal M_t|\ge2$ files. In SuperMem, $e_t\in\mathcal K_q$ makes all $n$ files candidates for $\mathcal F_q$ through a single one of the $k_1$ slots. In the pairwise memory a file $m$ is a candidate only if its own edge $e_t^{(m)}$ is kept, so delivering the unit whole takes $n$ slots, and it is impossible when $n>k_1$. Under the same \textsc{Fill} caps, SuperMem therefore delivers every unit that the pairwise memory delivers whole while spending fewer slots on it, one instead of $n$, which leaves $k_1-1$ slots free for the other units.

In summary, every prior design is a restriction of SuperMem, which, unlike any of them, binds a whole multimodal unit in one edge, so that all of its files are recalled and delivered together.
\end{proof}

\subsection{Proof of Proposition 2}
\label{app:proof2}
\textbf{Proposition 2.} \textit{The media bonus $\beta_q(e)$ never lowers a score and is immune to a constant modality gap: an offset shared by all query-node similarities of one modality leaves the ranking unchanged.}
\begin{proof}
By Eq.~(\ref{eq:score}), $s(e)=s^{\mathsf{txt}}_q(e)+\beta_q(e)$, where $s^{\mathsf{txt}}_q(e)$ is the text part and the bonus is:
\begin{equation}
\beta_q(e)=\frac{w_{\mathrm{med}}}{|\Sigma_e|}\sum_{\mu\in\Sigma_e}\bigl[s^{\mu}_q(e)-\tilde s^{\mu}_q\bigr]_+ \quad(\beta_q(e)=0\ \text{if}\ \Sigma_e=\varnothing).
\end{equation}

\emph{Never lowers.} Every summand is non-negative and $w_{\mathrm{med}}\ge0$, so $\beta_q(e)\ge0$ and $s(e)\ge s^{\mathsf{txt}}_q(e)$. The time factor $\rho_q(e)\in(0,1]$ of Eq.~(\ref{eq:time}) and the factor $\omega_{\mathrm{sup}}$ of Eq.~(\ref{eq:past}) are positive and do not depend on $\Sigma_e$, so for two edges $e_1,e_2$ with $s^{\mathsf{txt}}_q(e_1)=s^{\mathsf{txt}}_q(e_2)$ and equal such factors, of which only $e_1$ holds media, $\hat s(e_1)\ge\hat s(e_2)$: holding a medium can never rank an edge below an otherwise equal text-only edge, so storing a unit's native media in its edge can never lower the rank of that unit.

\emph{Immune to a constant gap.} Model the gap of modality $\mu$ as an offset $\Delta_{\mu}$, which may depend on $\mu$ and on the query but not on the edge, on every query-node similarity of that modality, $s^{\mu}_q(e)=\check s^{\mu}(e)-\Delta_{\mu}$ for all edges $e$ holding $\mu$, where $\check s^{\mu}$ is the gap-free similarity. The median commutes with translation, $\operatorname{med}(\check s^{\mu}-\Delta_{\mu})=\operatorname{med}(\check s^{\mu})-\Delta_{\mu}$, hence
\begin{equation}
s^{\mu}_q(e)-\tilde s^{\mu}_q=\bigl(\check s^{\mu}(e)-\Delta_{\mu}\bigr)-\bigl(\operatorname{med}\check s^{\mu}-\Delta_{\mu}\bigr)=\check s^{\mu}(e)-\operatorname{med}\check s^{\mu},
\end{equation}
and $\beta_q(e)$, and with it the ranking of all edges, is the same for every value of the offset $\Delta_{\mu}$.

\emph{Selective and bounded.} Let $n_\mu$ edges hold $\mu$. At most $\lfloor n_\mu/2\rfloor$ of them lie strictly above their median, so at most half of them receive a positive $\mu$-term, and a single edge holding $\mu$ receives none. Since cosine similarities lie in $[-1,1]$, $0\le\beta_q(e)\le w_{\mathrm{med}}\max_{\mu\in\Sigma_e}(1-\tilde s^{\mu}_q)\le2w_{\mathrm{med}}$, so the bonus rewards only media that stand out for the query, with a total weight set by the single knob $w_{\mathrm{med}}$.

\emph{The mean does not have either property.} Consider instead the weighted mean of both parts:
\begin{equation}
s_{\mathrm{mean}}(e)=\frac{s^{\mathsf{txt}}_q(e)+w_{\mathrm{med}}\,\bar s^{\mathrm{med}}(e)}{1+w_{\mathrm{med}}},\qquad
\bar s^{\mathrm{med}}(e)=\frac{1}{|\Sigma_e|}\sum_{\mu\in\Sigma_e}s^{\mu}_q(e).
\end{equation}
It satisfies $s_{\mathrm{mean}}(e)<s^{\mathsf{txt}}_q(e)$ exactly when $\bar s^{\mathrm{med}}(e)<s^{\mathsf{txt}}_q(e)$, which the gap makes the typical case, and it falls by $w_{\mathrm{med}}\bar\Delta_e/(1+w_{\mathrm{med}})$ when every gap grows by $\Delta_\mu$, with $\bar\Delta_e$ the average of $\Delta_\mu$ over $\Sigma_e$. It therefore demotes media-bearing edges below text-only edges of equal text score, by an amount set by the encoder's modality gap rather than by the evidence that the edge itself holds.

In summary, the median-anchored bonus only adds evidence and cancels any constant cross-modal offset: media raise an edge only by how far they stand out above the median of their own modality.
\end{proof}

\subsection{Proof of Proposition 3}
\label{app:proof3}
\textbf{Proposition 3.} \textit{Consolidation never deletes an edge from $\mathcal E^{(1)}$, and only repeated or revised facts change recall: if no write merges or supersedes, recall then equals that of an append-only store.}
\begin{proof}
\emph{Never deletes.} The three cases of Eq.~(\ref{eq:cases}) are the only operations that ever modify the store, and nothing is archived or pruned. \textsc{merge} adds no edge and removes none, absorbing $e^{+}$ into $e$ and raising $a_e$; \textsc{supersede} and \textsc{insert} add $e^{+}$ to $\mathcal E^{(1)}$, and \textsc{supersede} removes $e$ from $\mathcal L$ but not from $\mathcal E^{(1)}$. By induction over writes, $\mathcal E^{(1)}$ after any sequence of writes contains every edge that was ever inserted. A superseded edge also stays reachable: by Eq.~(\ref{eq:past}), $e\in\mathcal L_q$ whenever $\chi(c_q)=1$.

\emph{Changes recall only on a repeat or a revision.} Suppose every write of a benchmark falls into the \textsc{insert} case. Then $\mathcal E^{(1)}$, $\mathcal E^{(2)}$ and $\mathcal L=\mathcal E^{(1)}$ coincide with those of the append-only store $\mathcal H_{\mathrm{append}}$ without consolidation, so $\mathcal L_q=\mathcal E^{(1)}$ for every $q$ and the reweighting in Eq.~(\ref{eq:past}) acts on no edge. The counters $a_e$ enter none of Eqs.~(\ref{eq:score})--(\ref{eq:deliver}), which see the store only through $\mathcal E^{(1)}$, $\mathcal E^{(2)}$ and $\mathcal L_q$, so:
\begin{equation}
\textsc{Retrieve}(\mathcal H,q)=\textsc{Retrieve}(\mathcal H_{\mathrm{append}},q)\qquad\text{for every question } q.
\end{equation}
Contrapositively, recall can differ from the append-only store only if some write was a \textsc{merge}, which requires identical files and either identical text or agreeing values in a near-identical text (a repeat), or a \textsc{supersede}, which requires a shared measure whose value changed (a revision).

\emph{Repeats do not grow the store.} Write $\#_{\mathrm{ins}}$, $\#_{\mathrm{sup}}$ and $\#_{\mathrm{mrg}}$ for the numbers of writes in each case. An insert adds one edge to $\mathcal E^{(1)}$ and to $\mathcal L$, a supersede adds one to $\mathcal E^{(1)}$ and exchanges one in $\mathcal L$, and a merge adds none, so a repeated fact adds no edge and never competes with its own copies for the $k_1$ slots:
\begin{equation}
|\mathcal E^{(1)}|=\#_{\mathrm{ins}}+\#_{\mathrm{sup}},\qquad |\mathcal L|=\#_{\mathrm{ins}}.
\end{equation}

\emph{Revisions rank below the current value.} A superseded edge enters $\mathcal L_q$ only on a temporal cue, scaled by $\omega_{\mathrm{sup}}<1$; as every kept edge clears the floor $\theta>0$ of Eq.~(\ref{eq:stage2}), it ranks strictly below a live edge of equal score. In summary, consolidation keeps every fact ever written, so that no evidence is ever lost, and alters recall only to compact repeats and to rank the current value of a revised fact first.
\end{proof}

\clearpage

\section{SuperMem Algorithm Details}\label{app:algorithm}
To illustrate the mechanism of SuperMem, we present its full workflow in Algorithm~\ref{alg:supermem}, comprising three phases that follow the three subsections of \S\ref{sec:method}:
\textbf{(1) Super-Hypergraph Construction with Conservative Consolidation.} Each unit becomes native nodes embedded by $\phi$ and bound by a first-level hyperedge, each stream a second-level one; every write is settled as a merge, supersede or insert by a deterministic rule that never deletes.
\textbf{(2) Joint Cross-Modal Recall.} A question probes text and media nodes jointly, with a lexical term, a media bonus and a time discount, then narrows from the top $k_2$ streams to the top $k_1$ units.
\textbf{(3) Sufficiency-Gated Delivery.} Whole units reach $f$ only when the best score clears $\theta_{\mathrm d}$, as budgeted notes together with the raw files of the top $n_{\mathrm e}$ units.

\begin{algorithm}[h!]
\small
\caption{SuperMem: Omni-native Super-Hypergraph Memory}
\label{alg:supermem}
\begin{algorithmic}[1]
\Require Benchmark $\mathcal D$ of streams, question $q=(c_q,\mathcal M_q)$, encoder $\phi$, frozen backbone $f$ reading $\Sigma_f$
\Ensure Answer $\hat y_q$

\vspace{1mm}
\State \textbf{// 1: Super-Hypergraph Construction with Conservative Consolidation (\S\ref{sec:structure}, \S\ref{sec:lifecycle})}
\State Initialize $\mathcal H=(\mathcal V,\mathcal E^{(1)},\mathcal E^{(2)})\gets(\varnothing,\varnothing,\varnothing)$ and live edges $\mathcal L\gets\varnothing$
\For{each stream $S\in\mathcal D$, with $E_S\gets\varnothing$}
    \For{each unit $x_t=(c_t,\mathcal M_t)\in S$ in order}
        \State Render and time: $\tilde c_t\gets c_t\oplus r(\mathcal M_t)$;\quad $\tau_{e_t}\gets$ unit date, last date of $S$, or clip start
        \State Native nodes $V_t$ by Eq.~(\ref{eq:nodes}): $z_{v^{\circ}_t}=\phi(\tilde c_t)$, $z_{v_{t,j}}=\phi(\pi_{t,j})$, $z_{v_m}=\phi(m)$, one node per distinct file
        \State First-level hyperedge $e^{+}\gets V_t$ with summary vector $\bar z_{e^{+}}$ by Eq.~(\ref{eq:super})
        \State Candidates $\mathcal N(e^{+})$ and slots $\Psi(\cdot)$ by Eq.~(\ref{eq:cand}); decide the case of $e^{+}$ by Eq.~(\ref{eq:cases})
        \If{\textsc{merge}$(e)$}
            \State $a_e\gets a_e+1$ \Comment{a repeat adds no edge}
        \Else
            \State \textbf{if} \textsc{supersede}$(e)$ \textbf{then} $\mathcal L\gets\mathcal L\setminus\{e\}$, $e$ kept in $\mathcal E^{(1)}$ as superseded \Comment{never deleted}
            \State $\mathcal E^{(1)}\gets\mathcal E^{(1)}\cup\{e^{+}\}$,\quad $\mathcal L\gets\mathcal L\cup\{e^{+}\}$,\quad $E_S\gets E_S\cup\{e^{+}\}$,\quad $\mathcal V\gets\mathcal V\cup V_t$
        \EndIf
    \EndFor
    \State Second-level hyperedge: $\mathcal E^{(2)}\gets\mathcal E^{(2)}\cup\{E_S\}$ with $\bar z_{E_S}$ by Eq.~(\ref{eq:super})
\EndFor

\vspace{1mm}
\State \textbf{// 2: Joint Cross-Modal Recall (\S\ref{sec:recall})}
\State Probes $z_q\gets\phi(c_q)$ and $P^{\mu}_q\gets\{z_q\}\cup\{\phi(m):m\in\mathcal M_q,\kappa(m)=\mu\}$;\quad recall set $\mathcal L_q$ by Eq.~(\ref{eq:past})
\For{each $e\in\mathcal L_q$}
    \State Joint score $s(e)$ by Eq.~(\ref{eq:score}) \Comment{text part $s^{\mathsf{txt}}_q(e)$ plus media bonus $\beta_q(e)$}
    \State Time discount $\hat s(e)\gets\rho_q(e)\,s(e)$ by Eq.~(\ref{eq:time});\quad \textbf{if} $e\notin\mathcal L$ \textbf{then} $\hat s(e)\gets\omega_{\mathrm{sup}}\,\hat s(e)$
\EndFor
\State Stream scores $g(E_S)$, candidates $\mathcal C_q\gets\mathcal L_q\cap\bigcup_{E_S\in\mathrm{Top}_{k_2}(g)}E_S$ by Eq.~(\ref{eq:stage2}) ($\mathcal C_q\gets\mathcal L_q$ if $|\mathcal E^{(2)}|\le k_2$)
\State Seeds $\mathcal K^{0}_q\gets\mathrm{Top}_{k_1}(\hat s)$ over $\mathcal C_q$;\quad one-hop bonus $s'(e)$;\quad $\mathcal K_q\gets\mathrm{Top}_{k_1}\{e\in\mathcal C_q:s'(e)\ge\theta\}$
\State \textbf{if} $f$ is text-only (or lacks a stored modality) \textbf{then} keep the top $k_{\mathrm{txt}}$ (or $k_{\mathrm{br}}$) edges of $\mathcal K_q$

\vspace{1mm}
\State \textbf{// 3: Sufficiency-Gated Delivery (\S\ref{sec:recall})}
\If{$\mathcal K_q=\varnothing$ \textbf{or} $s^{\star}_q=\max_{e\in\mathcal K_q}s'(e)<\theta_{\mathrm d}$}
    \State \Return $\hat y_q=f(c_q,\mathcal M_q,\varnothing)$ \Comment{insufficient evidence: send nothing}
\EndIf
\State Notes $\mathcal T_q$: units $\tilde c_e$ in rank order within $B$ characters, top $n_{\mathrm{full}}$ whole, the rest as $\ell_{\mathrm w}$-char windows
\State Raw files $\mathcal F_q\gets\textsc{Fill}\bigl(\bigcup_{e\in\mathcal A_q}\mathcal M_e\bigr)$ with $\mathcal A_q$ by Eq.~(\ref{eq:deliver})
\State \Return $\hat y_q=f(c_q,\mathcal M_q,\mathcal T_q\cup\mathcal F_q)$
\end{algorithmic}
\end{algorithm}

\textit{Complexity Analysis.}
SuperMem involves three computational components corresponding to its three phases.
First, writing a unit calls no LLM beyond the shared renderings and makes only $1+J_t+|\mathcal M_t|$ cached encoder calls; consolidation compares the new edge with the live edges of its own stream, costing $O(|E_S|d)$, so building $\mathcal H$ takes $O\bigl(\sum_t(1+J_t+|\mathcal M_t|)\bigr)$ encoder calls and $O(|\mathcal E^{(1)}|\max_S|E_S|\,d)$ arithmetic, with a hash-shared file embedded once.
Second, recall scores every node of the live edges with a single matrix product, $O(|\mathcal V|\,d)$ per question, plus BM25 over the stored texts and $O(|\mathcal E^{(2)}|\,d)$ for the stream level; the one-hop bonus touches only the $k_1$ seeds.
Third, delivery sorts at most $k_1$ edges and sends at most $B$ characters and a capped file payload, so the backbone context is bounded independently of the size of $\mathcal H$.
Each component is deterministic and parallel across streams, and all vectors are cached, so a second pass costs no encoder call. Apart from the shared renderings, the only LLM in the loop is the backbone $f$, which reads the evidence.

\clearpage

\section{Benchmark Detail}\label{app:bench}
This appendix expands the setup of \S\ref{sec:setup}. All nine datasets are public releases used as is, with their own questions and gold answers; an \emph{episode} is one ingest stream together with its questions.

\subsection{Dataset Details}\label{app:datasets}
\begin{apptable}{\textbf{Evaluation suite}: $128$ test questions each; streams are means over episodes; Types are the benchmark's own, and each Metric is computed as App.~\ref{app:protocol} defines it for that answer form.}{tab:datasets}
\begin{tabularx}{\linewidth}{c l l r Z c l l}
\toprule
 & Dataset& Episode & \#Ep. & Stream per episode & Types & Answer & Metric \\
\midrule
 & LoCoMo & conversation & 10 & 27 sessions, 73k chars & 5 & open & F1 \\
\textbf{A} & LongMemEval & chat history & 128 & 50 sessions, 490k chars & 6 & open & Acc \\
 & MemoryAgentBench & long context & 14 & 646k chars & 4 & open & Acc \\
\midrule
 & Mem-Gallery & persona dialogue & 20 & 12 sessions, 50 images & 9 & open / image & F1 \\
\textbf{B} & MemEye & scenario dialogue & 8 & 28 sessions, 55 images & 12 & 4-way choice & Acc \\
 & LongDocURL & document & 39 & 93 page images & 3 & open & F1 \\
\midrule
 & M3-Bench-robot & robot video & 17 & 31.5 min, video + audio & 5 & open & Acc \\
\textbf{C} & OmniVideoBench & video & 108 & 20.7 min, video + audio & 13 & 4-way choice & Acc \\
 & LVOmniBench & long video & 19 & 33.4 min, video + audio & 9 & 4-way choice & Acc \\
\bottomrule
\end{tabularx}
\end{apptable}
\textbf{(A) Text.} LoCoMo~\citep{locomo} asks single-/multi-hop, temporal, open-domain and adversarial questions over long dialogues; LongMemEval~\citep{longmemeval} gives each question its own fifty-session history; MemoryAgentBench~\citep{memoryagentbench} tests retrieval, test-time learning, long-range understanding and conflict resolution.
\textbf{(B) MM.} Mem-Gallery~\citep{Mem-Gallery} interleaves persona dialogues with photographs; MemEye~\citep{MemEye} puts the decisive evidence in the pixels, and our sample covers all twelve cells of its granularity (X1--X4) by reasoning-depth (Y1--Y3) grid; LongDocURL~\citep{LongDocURL} spans $52$--$142$-page documents as $768$\,px renders.
\textbf{(C) Omni.} M3-Bench-robot~\citep{M3-Agent} asks timestamped cross-modal questions over half-hour robot scenes; OmniVideoBench~\citep{OmniVideoBench} marks audio and visual evidence spans per answer; LVOmniBench~\citep{LVOmniBench} videos run $20$--$53$ minutes and span nine question types, including music and sound questions that only the audio of each video can answer, not its frames.

\subsection{Evaluation Details}\label{app:protocol}\label{app:controls}
\textbf{Write-then-query.} A benchmark's episodes share one store: each stream is written with retrieval off, the store is frozen, and questions are answered from retrieval alone, with the units and prompts of App.~\ref{app:shared}. All rows share the backbone at temperature $0$, one planner$\to$solver skeleton with $1{,}600$ tokens per agent, and the embedder of \S\ref{sec:setup}; a reply with no final answer is re-answered once.

\textbf{Metrics.} With $\mathrm{tok}(\cdot)$ splitting a lower-cased answer stripped of articles and punctuation, LoCoMo, Mem-Gallery and LongDocURL use SQuAD-style token F1 over gold aliases $\mathcal Y^{*}$,
\begin{equation}
\mathrm{F1}(\hat y,\mathcal Y^{*})=\max_{y\in\mathcal Y^{*}}\,2\,|\mathrm{tok}(\hat y)\cap\mathrm{tok}(y)|\,/\,\big(|\mathrm{tok}(\hat y)|+|\mathrm{tok}(y)|\big)\in[0,1],
\end{equation}
and the rest use accuracy: a choice reply is mapped onto the shown options (by letter, text or both); an open reply hits on a normalised exact or numeric match or a contained gold alias of four or more characters. Abstention scores only where defined. A cell is the item mean $\times100$, \textbf{ctx} the median recalled characters, and rows are compared by exact paired tests (McNemar; sign test for F1).

\begin{apptable}{\textbf{Reference controls} (\texttt{gemini-2.5-flash-lite}; subscript: gap to No memory; \na: not annotated or over the $30$\,MB image payload). \emph{Full context} replays the stream, and SuperMem beats it on five of seven columns; \emph{Placebo}, wrong-episode recall, costs up to $21.8$ points.}{tab:controls}
\setlength{\tabcolsep}{3pt}
\adjustbox{max width=\textwidth}{%
\begin{tabular}{@{}l ccc ccc ccc r@{}}
\toprule
\textbf{Control} & \multicolumn{3}{c}{\textbf{A} Text} & \multicolumn{3}{c}{\textbf{B} MM} & \multicolumn{3}{c}{\textbf{C} Omni} & \\
\cmidrule(lr){2-4}\cmidrule(lr){5-7}\cmidrule(lr){8-10}
 & LoCoMo & LMEval & MemAB & MemGal & MemEye & LDocURL & M3B-r & OmniVB & LVOmni & \textbf{ctx} \\
 & \tiny F1 & \tiny Acc & \tiny Acc & \tiny F1 & \tiny Acc & \tiny F1 & \tiny Acc & \tiny Acc & \tiny Acc & \tiny chars \\
\midrule
 No memory \tiny same pipeline, query only & 21.0 & 7.0 & 2.3 & 22.3 & 44.5 & 17.3 & 3.9 & 21.1 & 22.7 & 0 \\
 Full context \tiny whole stream in prompt & 49.7\textcolor{green!55!black}{$_{+28.7}$} & 35.9\textcolor{green!55!black}{$_{+28.9}$} & 28.9\textcolor{green!55!black}{$_{+26.6}$} & \na & \na & 55.4\textcolor{green!55!black}{$_{+38.1}$} & 22.7\textcolor{green!55!black}{$_{+18.8}$} & 21.1\textcolor{gray}{$_{\pm0.0}$} & 24.2\textcolor{green!55!black}{$_{+1.5}$} & 0 \\
 Placebo memory \tiny shuffled, token-matched & 17.4\textcolor{red!75!black}{$_{-3.6}$} & 10.2\textcolor{green!55!black}{$_{+3.2}$} & 1.6\textcolor{red!75!black}{$_{-0.7}$} & 18.8\textcolor{red!75!black}{$_{-3.5}$} & 22.7\textcolor{red!75!black}{$_{-21.8}$} & 4.7\textcolor{red!75!black}{$_{-12.6}$} & 3.1\textcolor{red!75!black}{$_{-0.8}$} & 14.1\textcolor{red!75!black}{$_{-7.0}$} & 19.5\textcolor{red!75!black}{$_{-3.2}$} & 2,519 \\
 Oracle memory \tiny gold evidence & 51.5\textcolor{green!55!black}{$_{+30.5}$} & 39.1\textcolor{green!55!black}{$_{+32.1}$} & \na & 56.2\textcolor{green!55!black}{$_{+33.9}$} & 73.4\textcolor{green!55!black}{$_{+28.9}$} & 69.3\textcolor{green!55!black}{$_{+52.0}$} & 26.6\textcolor{green!55!black}{$_{+22.7}$} & 37.5\textcolor{green!55!black}{$_{+16.4}$} & \na & 3,060 \\
\bottomrule
\end{tabular}
}
\end{apptable}

\clearpage

\section{Baseline Detail}\label{app:repro}\label{app:baselines}
This appendix specifies every row of Table~\ref{tab:main}: for the $13$ baselines, SuperMem and its ablations we give \emph{(i) Overview}, the mechanism and its store; \emph{(ii) Deployment}, how it writes and reads under Eq.~\ref{eq:protocol}; and \emph{(iii) Hyperparameters}, the values of every run. Throughout, $\phi$ is the shared encoder, $f$ the frozen backbone, $r(m)$ a file's shared rendering (App.~\ref{app:prompt-render}), $\theta{=}0.35$ the floor of every dense row, and \emph{top-$k$} ranks entries by $\cos(\phi(c_q),\cdot)$ unless stated; Table~\ref{tab:baselines} summarises all rows side by side.

\begin{apptable}{\textbf{Every row of Table~\ref{tab:main}}: stored unit, LLM calls at write, recall rule and size, raw files to $f$.}{tab:baselines}
\begin{tabularx}{\linewidth}{l >{\hsize=1.25\hsize\linewidth=\hsize}Z >{\hsize=1.1\hsize\linewidth=\hsize}Z >{\hsize=0.95\hsize\linewidth=\hsize}Z >{\hsize=0.7\hsize\linewidth=\hsize}Z c}
\toprule
\textbf{Method} & \textbf{Stored per unit} & \textbf{LLM at write} & \textbf{Recall score} & \textbf{Recalled} & \textbf{Files} \\
\midrule
\snone\snone\,No memory & nothing & none & \na & \na & \\
\sTt\sFt\,BM25$^\dag$ & raw unit, term counts & none & Okapi BM25 & top-5 windows & \\
\sTt\sFt\,MemGPT / Letta & main context $+$ archival pages & eviction choice & main $\cup$ top-$k$ archival & main $+$ top-4 & \\
\sTt\sFt\,Mem0 & atomic facts & extract, ADD/\allowbreak UPD/\allowbreak DEL/\allowbreak NOOP & dense & top-5 facts & \\
\sTt\sGt\,Zep / Graphiti & fact edges with validity & edges, invalidation & dense over valid edges & top-5 edges & \\
\sTt\sGt\,A-Mem & linked notes & note, neighbour evolution & dense & top-5 notes & \\
\sTt\sGt\,Mem0$^g$ & entity-relation triples & extract, ADD/\allowbreak UPD/\allowbreak DEL/\allowbreak NOOP & dense & top-5 triples & \\
\sTt\sGt\,G-Memory & task node $+$ insights & insight distillation & dense seed $+$ 1-hop & 1 node $+$ 3 insights & \\
\sTt\sGt\,MemOS & plaintext MemCube & none & dense $+$ heat bonus & top-5 cubes & \\
\sTt\sHt\,HyperMem$^\dag$ & $n$-ary fact hyperedges & $n$-ary extraction & max over edge nodes & top-5 facts & \\
\sMt\sFt\,V-Mem & unit with modality lanes & none & lane-routed dense & top-5 units & \checkmark \\
\sMt\sHt\,MAGE & unit $+$ text surrogates & none & dense on surrogate text & top-1 unit & \\
\sOt\sFt\,Omni-SimpleMem & summary $+$ raw unit & summary & dense $\cup$ BM25, budgeted & top-5 units & \checkmark \\
\sOt\sGt\,M3-Agent & one binary edge per file & none & text $+$ media node & top-1 edge & \checkmark \\
\rowcolor{ourrow}\sOt\sHt\,\textbf{SuperMem} & native nodes, 2-level hyperedges & none & joint, Eqs.~\ref{eq:score}--\ref{eq:stage2} & top-$k_1$, gated & \checkmark \\
\bottomrule
\end{tabularx}
\end{apptable}

\begin{apptable}{\textbf{Backbones and encoder} (OpenRouter, provider pinned, temp.\ $0$; \$/1M in/out tokens).}{tab:backbones}
\begin{tabularx}{\linewidth}{>{\raggedright\arraybackslash}p{114pt} Z r r Z Z}
\toprule
\textbf{Model} & \textbf{Native input} & \textbf{Context} & \textbf{Price} & \textbf{Answering budget} & \textbf{Rendered by $r(\cdot)$} \\
\midrule
\texttt{openai/}\newline\texttt{gpt-oss-20b} & text & 128K & 0.03 / 0.13 & reasoning \emph{low}, $6{,}000$ tokens & images, pages, frames, audio \\
\texttt{qwen/}\newline\texttt{qwen3.7-flash} & text, image, video & 1M & 0.03 / 0.13 & $1{,}600$ tokens; LVOmniBench as gpt-oss & audio \\
\texttt{google/}\newline\texttt{gemini-2.5-flash-lite} & text, image, file, video, audio & 1M & 0.10 / 0.40 & $1{,}600$ tokens & none \\
\texttt{google/}\newline\texttt{gemini-embedding-2} & text, image, video, audio & \na & \na & $d=3072$, one vector per item & none \\
\bottomrule
\end{tabularx}
\end{apptable}

\subsection{Shared Deployment}\label{app:shared}
\textbf{Harness.} Every row implements the same \textsc{Write} and \textsc{Retrieve} calls in one harness. Units are fixed across rows: a dialogue session with its images, a page as its image, a $4{,}000$-character block of a long context, or a $120$\,s video clip with three frames ($320$\,px, one per $40$\,s), its mono $32$\,kbps audio and its subtitle cues. Streams are written before any question into one store per benchmark, which is then frozen (App.~\ref{app:protocol}); recall reaches $f$ as ``Recalled notes'' in its prompt (App.~\ref{app:prompt-f}).

\textbf{Media path.} A \sTt{} row stores each file as its rendering $r(m)$ ($\le160$ tokens, App.~\ref{app:prompt-render}), made once and shared by all rows and backbones. \sMt{} and \sOt{} rows embed kept files with $\phi$ and may return them, capped at $12$ files and $12$\,MiB; a backbone that cannot read a file receives its $r(m)$ (Table~\ref{tab:backbones}).

\subsection{Text-adapted Flat Memories}
\textbf{No memory}, the reference of every gap in Table~\ref{tab:main}, runs the same pipeline with an empty store.

\textbf{BM25$^\dag$.} \emph{(i) Overview.} Okapi BM25 over the raw stream, the lexical floor, with no LLM or encoder call. \emph{(ii) Deployment.} Units are tokenised to lower-cased alphanumerics; recall scores $\sum_{w\in c_q}\mathrm{idf}(w)\,\frac{\mathrm{tf}(w)(k_1{+}1)}{\mathrm{tf}(w)+k_1(1-b+b\,|x|/\overline{|x|})}$ and returns, for each hit, the window of the unit densest in query terms. \emph{(iii) Hyperparameters.} $k_1{=}1.5$, $b{=}0.75$, top-5, window $1{,}200$ characters, stride $400$.

\textbf{MemGPT / Letta}~\citep{MemGPT}. \emph{(i) Overview.} Virtual context management: the agent itself curates a bounded main context and pages from an unbounded archival store, deciding under memory pressure which notes stay in view. \emph{(ii) Deployment.} Each unit enters main context; past its budget, $f$ sees the numbered notes and keeps a subset, and every evicted note is embedded into archival storage. Recall returns the whole main context plus the top archival pages. \emph{(iii) Hyperparameters.} Main context $3{,}000$ characters and $8$ slots, archival top-4, eviction reply $\le60$ tokens.

\textbf{Mem0}~\citep{Mem0}. \emph{(i) Overview.} An LLM extracts salient facts and, comparing each with its nearest stored facts, decides \textsc{add}, \textsc{update}, \textsc{delete} or \textsc{noop}; a rolling summary conditions extraction. \emph{(ii) Deployment.} Extraction names the speaker, dates relative times by the session and keeps numbers verbatim; deleted facts are tombstoned. \emph{(iii) Hyperparameters.} $\le12$ facts per unit of at most $6{,}000$ characters, $5$ nearest facts per update decision, summary $\le60$ words, top-5.

\subsection{Text-adapted Graph and Hypergraph Memories}
\textbf{Zep / Graphiti}~\citep{Zep}. \emph{(i) Overview.} A temporal knowledge graph with a validity interval on each edge: a contradicting fact invalidates, not overwrites, the old one, answering what holds now and what held then. \emph{(ii) Deployment.} Each unit is read into edges \texttt{subject | relation | object | date | fact}; the fact sentence is embedded and recalled, the triple and date serve bookkeeping. $f$ names the nearest valid edges the new one invalidates, which stay stored as superseded. \emph{(iii) Hyperparameters.} $4$ nearest valid edges per check, top-5 at recall.

\textbf{A-Mem}~\citep{A-Mem}. \emph{(i) Overview.} Zettelkasten notes: each note gets keywords and links to its nearest notes, which are rewritten in light of it (memory evolution). \emph{(ii) Deployment.} A unit becomes atomic notes, one fact per line with keywords; $f$ rewrites the linked notes with the new note. \emph{(iii) Hyperparameters.} Link $k{=}3$, note $\le220$ tokens, evolution $\le320$ tokens, top-5.

\textbf{Mem0$^g$}~\citep{Mem0}. \emph{(i) Overview.} Mem0 over entity-relation triples, not free-text facts. \emph{(ii) Deployment.} As Mem0, but extraction emits \texttt{subject | relation | object} lines and keeps parsed triples, so the two rows isolate the graph schema. \emph{(iii) Hyperparameters.} As Mem0.

\textbf{G-Memory}~\citep{G-Memory}. \emph{(i) Overview.} A hierarchical graph memory: a task layer links similar interactions, an insight layer distils lessons. \emph{(ii) Deployment.} Each unit is a node linked to nodes within the edge threshold, and each neighbourhood of two or more nodes yields one insight for its members; recall expands one hop from the best node and adds insights the reached set supports. \emph{(iii) Hyperparameters.} Edge threshold $0.7$, seed top-1, hop $1$, insights top-3 ($\le90$ tokens each).

\textbf{MemOS}~\citep{MemOS}. \emph{(i) Overview.} A memory operating system whose MemCubes carry provenance and a heat counter; we run its plaintext MemCube tier. \emph{(ii) Deployment.} Each unit is one cube; a cube read often turns hot and outranks equally similar cold ones; a sweep cools all. \emph{(iii) Hyperparameters.} Promotion after $2$ reads, hot bonus $0.05$, decay every $400$ writes, top-5.

\textbf{HyperMem$^\dag$}~\citep{HyperMem}. \emph{(i) Overview.} A text hypergraph memory for long conversations: each $n$-ary fact is one hyperedge over the entities it binds. \emph{(ii) Deployment.} Extraction writes each fact as \mbox{\texttt{entity;\,\dots;\,entity\,::\,fact}}; entities and the fact sentence each get a vector, and an edge scores by its best match. \emph{(iii) Hyperparameters.} Max arity $6$, extraction $\le500$ tokens, top-5.

\subsection{Vision-native Memories}
\textbf{V-Mem}~\citep{V-Mem}. \emph{(i) Overview.} Modality-routed retrieval: to cross the modality and similarity-relevance gaps, a query is routed to the lane of the modality that holds its evidence and matched within that lane, returning the whole round. \emph{(ii) Deployment.} Each unit keeps its text vector and native image and audio vectors from $\phi$; the target lane is read from the query; a text query seeking an image or a sound searches with an LLM-written hypothetical caption, and a query carrying an image adds keywords read from it. Recalled units return their raw files to the backbone alongside the text. Recalled units return their raw files. \emph{(iii) Hyperparameters.} $\le8$ media vectors per modality and unit, anchor caption $\le60$ tokens, top-5, text-lane fallback for an empty lane.

\textbf{MAGE}~\citep{MAGE}. \emph{(i) Overview.} A hypergraph memory that keeps modality pointers alongside extracted textual surrogates rather than native vectors, so media are reached only through text. \emph{(ii) Deployment.} Each unit is one hyperedge tagged with its modalities; every file is replaced by an LLM description with the modality prompts of App.~\ref{app:prompt-render}, and retrieval embeds the unit text with its surrogates. \emph{(iii) Hyperparameters.} $\le8$ files per modality, surrogate $\le160$ tokens, top-1.

\subsection{Native All-modal Memories}
\textbf{Omni-SimpleMem}~\citep{Omni-SimpleMem}. \emph{(i) Overview.} An all-modal memory built on selective ingestion (a unit is stored only if it is novel), atomic units whose searchable summary is separated from the raw content, and progressive retrieval under a token budget over dense and BM25 candidates. \emph{(ii) Deployment.} A unit too close to a stored one is skipped; a stored unit is prefixed by a one-sentence summary and keeps its native media vectors; at recall it unites the dense list with the BM25 list and admits units while the budget lasts, returning their raw files. \emph{(iii) Hyperparameters.} Novelty threshold $0.93$, dense top-10 $\cup$ BM25 top-5, recall budget $6{,}000$ characters, top-5.

\textbf{M3-Agent}~\citep{M3-Agent}. \emph{(i) Overview.} An agent memory that turns long video into an entity-centric graph whose edges link an entity or clip to one observation. \emph{(ii) Deployment.} Each unit becomes one binary edge per file, pairing the unit text with the file's vector from $\phi$, on two-minute clips (M3-Agent's own unit); an edge scores the mean of its text and media similarity and returns its file. \emph{(iii) Hyperparameters.} $\le8$ files per modality and unit, weights $w_{\mathrm{text}}{=}w_{\mathrm{media}}{=}1$, top-1.

\subsection{SuperMem}\label{app:supermem-config}
\emph{(i) Overview.} \S\ref{sec:method} and Algorithm~\ref{alg:supermem}. \emph{(ii) Deployment.} Writing embeds the nodes of Eq.~\ref{eq:nodes} and calls no LLM; recall follows Eqs.~\ref{eq:score}--\ref{eq:deliver} and consolidation Eqs.~\ref{eq:cand}--\ref{eq:past}. Where every row runs with capped reasoning, on \texttt{qwen3.7-flash}\,$\times$\,LVOmniBench (Table~\ref{tab:backbones}), all $k_1$ kept edges are delivered ($k_{\mathrm{br}}$ off). \emph{(iii) Hyperparameters.} Table~\ref{tab:supermem-knobs}, one configuration frozen across all runs and benchmarks.

\begin{apptable}{\textbf{SuperMem hyperparameters} (symbols of \S\ref{sec:method}), frozen and hashed in every run summary.}{tab:supermem-knobs}
\begin{tabularx}{\linewidth}{Z r Z r}
\toprule
\textbf{Knob} & \textbf{Value} & \textbf{Knob} & \textbf{Value} \\
\midrule
$k_1$ edges / $k_2$ streams kept & 8 / 8 & $B$ note budget / $n_{\mathrm{full}}$ / $\ell_{\mathrm w}$ (chars) & 70,000 / 5 / 1,200 \\
$\eta$ stream mix / $\delta$ one-hop bonus & 0.5 / 0.05 & $\ell$ passage / $J_t$ cap / unit key (chars) & 1,500 / 12 / 6,000 \\
$\theta$ floor / $\theta_{\mathrm d}$ gate & 0.35 / 0.45 & media nodes per modality and edge & 8 \\
$w_{\mathrm{lex}}$ / $b_0$ / min.\ BM25 text (chars) & 0.2 / 5.0 / 200 & $n_{\mathrm e}$ / $\gamma$ / $\theta_{\mathrm{file}}$ & 3 / 0.25 / 0.45 \\
media term / $w_{\mathrm{med}}$ & bonus / 1.0 & \textsc{Fill} files / bytes & 12 / 12\,MiB \\
$T_{1/2}$ / $\omega_{\mathrm{fut}}$ / $\omega_{\mathrm{sup}}$ & 8.0 / 0.5 / 0.9 & $k_{\mathrm{txt}}$ / $k_{\mathrm{br}}$ & 5 / 1 \\
$\theta_{\mathrm{dup}}$ / $|\mathcal N(e^{+})|$ & 0.97 / 3 & arity / $r(m)$ in $\tilde c_t$ & unbounded / on \\
\bottomrule
\end{tabularx}
\end{apptable}

\subsection{Ablations}\label{app:abl}
Each row of Table~\ref{tab:ablation} is the frozen configuration with one switch, on \texttt{gemini-2.5-flash-lite} with the same units, encoder and prompts; accuracy averages three draws. \textbf{w/o omni-native nodes} (\texttt{surrogate}\,=\,on): no media node is written, a file enters only as $r(m)$ in $\tilde c_t$, and no raw file is returned, as in MAGE. \textbf{w/o joint cross-modal recall} (\texttt{joint}\,=\,off): media nodes and files are kept, but Eq.~\ref{eq:score} loses its media term. \textbf{w/o conservative consolidation} (\texttt{consolidate}\,=\,off): every write is an \textsc{insert}. The last two columns write each stream of LoCoMo, Mem-Gallery and MemEye as its units repeated eight times, against a single write; Table~\ref{tab:exp-repeat} reports every set and write count.

\clearpage

\section{Experiment Detail}\label{app:exp}
This appendix gives the protocol and per-benchmark results behind \S\ref{sec:rq1}--\S\ref{sec:rq10}. By default, analyses use \texttt{gemini-2.5-flash-lite}, the frozen configuration (Table~\ref{tab:supermem-knobs}) and the $128$ test questions per set (Table~\ref{tab:datasets}). \emph{Accuracy} comes from full runs (those of Table~\ref{tab:main}, plus fresh runs for RQ2 and RQ6), \emph{retrieval metrics} from their recall records, and \emph{offline replays} (RQ5, RQ7) rebuild a store and rerun recall with all vectors cached and LLM calls disabled; as writing and recall call no LLM, a replay reproduces a run's recall exactly. \textbf{R@5} is the mean fraction of a question's gold evidence in its top five units, and \textbf{Own@1} the share of questions whose top unit comes from the episode asked about; retrieval means are over the five media sets with gold evidence, plus LVOmniBench for Own@1.

\subsection{Main Results (RQ1)}\label{app:exp-rq1}
\textbf{Setup.} Figure~\ref{fig:rq1} averages each benchmark of Table~\ref{tab:main} over backbones, scales it by the best row, and draws each store family's strongest row: MemOS, V-Mem and M3-Agent. \textbf{Results.} Per block (Table~\ref{tab:exp-blocks}), SuperMem leads all three, most widely on MM, while the runner-up changes by block: no baseline family is strong on every kind of evidence, and the omni-native super-hypergraph is.

\begin{apptable}{\textbf{Block averages} of Table~\ref{tab:main} over the three backbones; \underline{underline}: best baseline.}{tab:exp-blocks}
\begin{tabularx}{\linewidth}{l Y Y Y Y}
\toprule
\textbf{Row} & \textbf{Text} & \textbf{MM} & \textbf{Omni} & \textbf{Avg.} \\
\midrule
No memory & 9.2 & 21.9 & 16.9 & 16.0 \\
\sTt\sGt\,MemOS & 26.7 & \underline{33.1} & 18.7 & 26.2 \\
\sMt\sFt\,V-Mem & \underline{32.8} & 30.5 & 20.6 & \underline{28.0} \\
\sOt\sGt\,M3-Agent & 22.9 & 30.5 & \underline{21.5} & 25.0 \\
\rowcolor{ourrow} \sOt\sHt\,\textbf{SuperMem} & \textbf{35.6} & \textbf{50.1} & \textbf{26.7} & \textbf{37.5} \\
\bottomrule
\end{tabularx}
\end{apptable}

\subsection{Ablation Study (RQ2)}\label{app:exp-rq2}
\textbf{Setup.} The variants (App.~\ref{app:abl}) and the full model were each run three times on the six MM and Omni benchmarks; Table~\ref{tab:ablation} reports the mean block accuracy. On the Text block the first two switches have nothing to act on (no files), and the third changes no recall anywhere: with consolidation off, all $1{,}152$ questions keep the full model's units. \textbf{Results.} Per set (Table~\ref{tab:exp-ret}), both switches lower R@5 on every set not saturated at $100$ and Own@1 everywhere, so no variant beats the full model; the largest drops are $8.0$ R@5 (OmniVideoBench) and $10.2$ Own@1 (Mem-Gallery) without omni-native nodes, and $9.5$ R@5 and $12.5$ Own@1 (both on Mem-Gallery) without joint recall.

\begin{apptable}{\textbf{Per-benchmark retrieval} (RQ2, RQ4). Rescued / lost: gold units joint recall adds to / removes from the top five (Mean: sum); cosines: medians over the top eight units; \na: not applicable.}{tab:exp-ret}
\begin{tabularx}{\linewidth}{l l >{\hsize=1.045\hsize}Y >{\hsize=1.077\hsize}Y >{\hsize=1.256\hsize}Y >{\hsize=0.802\hsize}Y >{\hsize=1.078\hsize}Y >{\hsize=1.021\hsize}Y >{\hsize=0.721\hsize}Y}
\toprule
 & & MemGal & MemEye & LDocURL & M3B-r & OmniVB & LVOmni & \textbf{Mean} \\
\midrule
\multirow{3}{*}{R@5} & \cellcolor{ourrow}SuperMem & \cellcolor{ourrow}\textbf{93.3} & \cellcolor{ourrow}\textbf{83.9} & \cellcolor{ourrow}\textbf{74.9} & \cellcolor{ourrow}\textbf{100.0} & \cellcolor{ourrow}\textbf{80.7} & \cellcolor{ourrow}\na & \cellcolor{ourrow}\textbf{86.6} \\
 & w/o omni-native nodes & 88.2 & 80.2 & 69.4 & 100.0 & 72.7 & \na & 82.1 \\
 & w/o joint recall & 83.8 & 80.2 & 69.4 & 100.0 & 73.7 & \na & 81.4 \\
\midrule
\multirow{3}{*}{Own@1} & \cellcolor{ourrow}SuperMem & \cellcolor{ourrow}\textbf{84.4} & \cellcolor{ourrow}\textbf{100.0} & \cellcolor{ourrow}\textbf{96.1} & \cellcolor{ourrow}\textbf{69.5} & \cellcolor{ourrow}\textbf{64.8} & \cellcolor{ourrow}\textbf{55.5} & \cellcolor{ourrow}\textbf{78.4} \\
 & w/o omni-native nodes & 74.2 & 95.3 & 90.6 & 64.1 & 56.3 & 50.0 & 71.7 \\
 & w/o joint recall & 71.9 & 95.3 & 90.6 & 64.1 & 55.5 & 50.0 & 71.2 \\
\midrule
\multirow{2}{*}{Gold units} & rescued & 41 & 19 & 15 & 0 & 27 & \na & 102 \\
 & lost & 1 & 5 & 1 & 0 & 2 & \na & 9 \\
\midrule
\multirow{3}{*}{Median cos.} & text node & 0.61 & 0.65 & 0.63 & 0.60 & 0.60 & 0.57 & 0.61 \\
 & image node & 0.33 & 0.38 & 0.45 & 0.33 & 0.36 & 0.35 & 0.36 \\
 & audio node & \na & \na & \na & 0.61 & 0.63 & 0.55 & 0.60 \\
\bottomrule
\end{tabularx}
\end{apptable}

\subsection{Analysis of the Omni-native Super-Hypergraph (RQ3)}\label{app:exp-rq3}
\textbf{Setup.} A unit's arity is the number of nodes its first-level hyperedge binds: its text passages and media nodes (at most eight per modality). The sweep reruns the pipeline with a cap $k\in\{2,3,4\}$ that splits every larger hyperedge into pieces of at most $k$ nodes; $k{=}2$ is the pairwise restriction of Proposition~1, the surrogate restriction is the w/o-omni-native-nodes variant, and MAGE and M3-Agent are the rows of Table~\ref{tab:main}. \textbf{Results.} Native units are high-order (Table~\ref{tab:exp-arity}): a Mem-Gallery session binds $9.6$ nodes on average and up to $21$, a video clip $5.5$--$6.5$. R@5 never falls as $k$ grows, and the gain is largest on OmniVideoBench and MemEye. SuperMem matches or beats every special case on every set and leads MAGE and M3-Agent by $33.4$ and $41.2$ points of mean R@5.

\begin{apptable}{\textbf{Stores and designs} (RQ3). Nodes per unit: mean (max); R@5 of SuperMem under the arity cap $k$ ($k{=}2$: pairwise restriction), of its surrogate restriction and of MAGE and M3-Agent.}{tab:exp-arity}
\begin{tabularx}{\linewidth}{l r r c >{\hsize=0.808\hsize}Y >{\hsize=0.808\hsize}Y >{\hsize=0.808\hsize}Y >{\hsize=0.808\hsize}Y >{\hsize=1.296\hsize}Y >{\hsize=1.026\hsize}Y >{\hsize=1.446\hsize}Y}
\toprule
 & & & & \multicolumn{4}{c}{\textbf{SuperMem, arity cap $k$}} & \multicolumn{3}{c}{\textbf{Special cases}} \\
\cmidrule(lr){5-8}\cmidrule(l){9-11}
\textbf{Dataset} & \textbf{Units} & \textbf{Ep.} & \textbf{Nodes/unit} & $k{=}2$ & $3$ & $4$ & $\infty$ & surrogate & MAGE & M3-Agent \\
\midrule
Mem-Gallery & 240 & 20 & 9.6 (21) & 86.0 & 89.3 & 91.5 & \textbf{93.3} & 88.2 & 68.2 & 47.3 \\
MemEye & 221 & 8 & 3.8 (13) & 67.4 & 72.5 & 74.5 & \textbf{83.9} & 80.2 & 42.4 & 11.6 \\
LongDocURL & 3{,}631 & 39 & 2.0 (2) & \textbf{74.9} & \textbf{74.9} & \textbf{74.9} & \textbf{74.9} & 69.4 & 40.4 & 47.3 \\
M3-Bench-robot & 276 & 17 & 6.5 (8) & \textbf{100.0} & \textbf{100.0} & \textbf{100.0} & \textbf{100.0} & \textbf{100.0} & 85.9 & 89.1 \\
OmniVideoBench & 690 & 108 & 5.8 (7) & 61.5 & 68.6 & 71.1 & \textbf{80.7} & 72.7 & 29.1 & 31.7 \\
\midrule
\textbf{Mean} & & & & 78.0 & 81.1 & 82.4 & \textbf{86.6} & 82.1 & 53.2 & 45.4 \\
\bottomrule
\end{tabularx}
\end{apptable}

\subsection{Joint Cross-Modal Recall across the Modality Gap (RQ4)}\label{app:exp-rq4}
\textbf{Setup.} For every question of the six media sets we read the per-modality similarity of the question to the nodes of its top eight units (Eq.~\ref{eq:score}). A gold unit is rescued if it is in the top five of the full model only, and lost if only in that of the w/o-joint-recall variant. \textbf{Results.} Table~\ref{tab:exp-ret} gives the per-set cosines, Own@1 and gold units rescued and lost behind \S\ref{sec:rq4}: joint recall rescues $11$ per one lost.

\subsection{Conservative Consolidation under Repetition (RQ5)}\label{app:exp-rq5}
\textbf{Setup.} A replay writes each stream of LoCoMo, Mem-Gallery and MemEye $f\in\{1,2,4,8\}$ times in sequence, with consolidation on and off (append-only). \textbf{Results.} Table~\ref{tab:exp-repeat} gives the edges and R@5 behind \S\ref{sec:rq5}: for every $f$, SuperMem's store and R@5 equal those of a single write.

\begin{apptable}{\textbf{Repeated writes} (RQ5): edges and R@5 with every stream written $f$ times.}{tab:exp-repeat}
\begin{tabularx}{\linewidth}{l Y Y Y Y Y Y Y Y Y Y}
\toprule
 & \multicolumn{2}{c}{\textbf{SuperMem}, any $f$} & \multicolumn{4}{c}{\textbf{Append-only edges}} & \multicolumn{4}{c}{\textbf{Append-only R@5}} \\
\cmidrule(lr){2-3}\cmidrule(lr){4-7}\cmidrule(l){8-11}
\textbf{Dataset} & Edges & R@5 & $f{=}1$ & $2$ & $4$ & $8$ & $f{=}1$ & $2$ & $4$ & $8$ \\
\midrule
LoCoMo & \cellcolor{ourrow}272 & \cellcolor{ourrow}\textbf{88.2} & 272 & 544 & 1{,}088 & 2{,}176 & 88.2 & 85.7 & 77.8 & 61.5 \\
Mem-Gallery & \cellcolor{ourrow}240 & \cellcolor{ourrow}\textbf{93.3} & 240 & 480 & 960 & 1{,}920 & 93.3 & 89.3 & 84.5 & 74.2 \\
MemEye & \cellcolor{ourrow}221 & \cellcolor{ourrow}\textbf{83.9} & 221 & 442 & 884 & 1{,}768 & 83.9 & 71.2 & 65.3 & 50.3 \\
\bottomrule
\end{tabularx}
\end{apptable}

\subsection{Efficiency: Accuracy at Matched Context (RQ6)}\label{app:exp-rq6}
\begin{apptable}{\textbf{Evidence density} (RQ6): gold evidence (\%) within the first $b$ recalled characters.}{tab:exp-evd}
\begin{tabularx}{\linewidth}{l Y Y Y Y Y Y Y}
\toprule
\textbf{Row} & $b{=}500$ & $1$k & $2$k & $4$k & $8$k & $16$k & $32$k \\
\midrule
BM25 & 23.9 & 26.2 & 31.2 & 33.9 & 34.4 & 34.4 & 34.4 \\
MemGPT / Letta & 15.8 & 16.1 & 16.1 & 34.3 & 38.6 & 41.5 & 41.5 \\
G-Memory & 45.5 & 45.5 & 45.5 & 45.5 & 45.5 & 45.5 & 45.5 \\
MemOS & 40.4 & 42.3 & 44.3 & 46.5 & 51.5 & 55.4 & 57.8 \\
V-Mem & 40.4 & 41.3 & 42.6 & 47.0 & 51.1 & 54.1 & 55.6 \\
MAGE & 48.0 & 48.0 & 48.0 & 48.0 & 48.0 & 48.0 & 48.0 \\
Omni-SimpleMem & 31.7 & 32.8 & 33.3 & 36.3 & 38.1 & 38.1 & 38.1 \\
M3-Agent & 42.5 & 42.5 & 42.5 & 42.5 & 42.5 & 42.5 & 42.5 \\
\rowcolor{ourrow} \textbf{SuperMem} & \textbf{58.5} & \textbf{61.2} & \textbf{63.3} & \textbf{68.1} & \textbf{71.2} & \textbf{75.3} & \textbf{78.2} \\
\bottomrule
\end{tabularx}
\end{apptable}

\textbf{Setup.} The sweep reruns SuperMem on all nine benchmarks with note budget $B\in\{2\text{k},4\text{k},8\text{k}\}$ characters (frozen: $70$k); context is the median recalled characters over all $1{,}152$ questions and the score the Avg.\ of Table~\ref{tab:main}. Evidence density cuts each recalled text of the runs of Table~\ref{tab:main} to its first $b$ characters and counts the gold evidence it still holds, over the seven benchmarks with gold evidence and the eight baselines whose records keep the unit headers the matcher reads. \textbf{Results.} SuperMem averages $31.9$, $35.2$ and $36.7$ at $2{,}114$, $3{,}699$ and $6{,}587$ recalled characters, and $39.9$ at the frozen budget ($17{,}307$), against $30.1$ for V-Mem on $5{,}480$; Table~\ref{tab:exp-evd} gives each row's evidence density.

\subsection{Robustness and Sensitivity (RQ7)}\label{app:exp-rq7}
\textbf{Setup.} The sweep replays recall on the five media sets, moving one knob at a time from the frozen configuration (edges kept $k_1$, streams kept $k_2$, weights $w_{\mathrm{lex}}$ and $w_{\mathrm{med}}$), with joint and with text-only scoring. The paired tests compare SuperMem with each baseline question by question under each benchmark's metric: the win rate is wins over wins plus losses, $p$ the two-sided sign test on non-tied questions, and each of the $58$ task categories with at least five questions counts as won or tied when SuperMem's mean is at least the baseline's. \textbf{Results.} The frozen $k_1$ and $k_2$ lie on plateaus within $0.3$ R@5 of their neighbours, $w_{\mathrm{lex}}$ at its peak and $w_{\mathrm{med}}$ on a rising curve, so no result hinges on a finely tuned value, and joint recall beats text-only scoring at all $21$ settings, by $2.3$--$7.9$ (Table~\ref{tab:exp-sens}). SuperMem wins more questions than it loses against every baseline (Table~\ref{tab:exp-pairs}), from $64.2\%$ against V-Mem to $83.5\%$ against Zep, and every $95\%$ lower bound is above $59\%$. It also wins or ties at least $43$ of the $58$ task categories against every baseline, so its lead is not confined to a few question types. Even its narrowest margin, against V-Mem, is still $276$ question wins against $154$ losses.

\begin{apptable}{\textbf{Sensitivity} (RQ7): mean R@5 over five media sets, joint / text-only; shaded: frozen.}{tab:exp-sens}
\begin{tabularx}{\linewidth}{l >{\hsize=1.074\hsize}Y >{\hsize=0.993\hsize}Y >{\hsize=0.993\hsize}Y >{\hsize=0.993\hsize}Y >{\hsize=0.993\hsize}Y >{\hsize=0.954\hsize}Y}
\toprule
\textbf{Knob} & \multicolumn{6}{c}{\textbf{Value}: joint / text-only} \\
\midrule
$k_1$ & 2: 74.7 / 66.8 & 4: 84.0 / 78.2 & 6: 86.9 / 81.4 & \cellcolor{ourrow}8: 86.6 / 81.4 & 12: 86.6 / 81.4 & 16: 86.7 / 81.4 \\
$k_2$ & 2: 86.8 / 83.4 & 4: 86.3 / 81.6 & \cellcolor{ourrow}8: 86.6 / 81.4 & 16: 86.6 / 81.2 & 32: 86.6 / 81.2 & \\
$w_{\mathrm{lex}}$ & 0.0: 84.8 / 77.0 & 0.1: 85.4 / 80.2 & \cellcolor{ourrow}0.2: 86.6 / 81.4 & 0.3: 85.0 / 81.5 & 0.4: 84.5 / 80.7 & \\
$w_{\mathrm{med}}$ & 0.25: 83.7 / 81.4 & 0.5: 85.1 / 81.4 & \cellcolor{ourrow}1.0: 86.6 / 81.4 & 1.5: 87.1 / 81.4 & 2.0: 88.1 / 81.4 & \\
\bottomrule
\end{tabularx}
\end{apptable}

\begin{apptable}{\textbf{Paired tests} (RQ7): W/L/T, win rate (\%), categories won or tied (of $58$); all $p<10^{-8}$.}{tab:exp-pairs}
\begin{tabularx}{\linewidth}{l Y Y Y Y Y l Y Y Y Y Y}
\toprule
\textbf{Baseline} & W & L & T & \textbf{Win} & \textbf{Cat.} & \textbf{Baseline} & W & L & T & \textbf{Win} & \textbf{Cat.} \\
\midrule
\sTt\sFt\,BM25 & 316 & 119 & 717 & 72.6 & 51 & \sTt\sGt\,MemOS & 298 & 128 & 726 & 70.0 & 49 \\
\sTt\sFt\,MemGPT / Letta & 306 & 116 & 730 & 72.5 & 46 & \sTt\sHt\,HyperMem & 359 & 124 & 669 & 74.3 & 44 \\
\sTt\sFt\,Mem0 & 357 & 116 & 679 & 75.5 & 48 & \sMt\sFt\,V-Mem & 276 & 154 & 722 & 64.2 & 43 \\
\sTt\sGt\,Zep / Graphiti & 430 & 85 & 637 & 83.5 & 49 & \sMt\sHt\,MAGE & 307 & 130 & 715 & 70.3 & 44 \\
\sTt\sGt\,A-Mem & 399 & 101 & 652 & 79.8 & 51 & \sOt\sFt\,Omni-SimpleMem & 303 & 124 & 725 & 71.0 & 50 \\
\sTt\sGt\,Mem0$^g$ & 392 & 98 & 662 & 80.0 & 53 & \sOt\sGt\,M3-Agent & 293 & 144 & 715 & 67.0 & 46 \\
\sTt\sGt\,G-Memory & 326 & 127 & 699 & 72.0 & 49 & & & & & & \\
\bottomrule
\end{tabularx}
\end{apptable}

\subsection{Super-Hypergraph versus Hierarchical Graph (RQ8)}\label{app:exp-rq8}
\textbf{Setup.} HierGraph keeps SuperMem's episodes, units, nodes, encoder $\phi$, $k_1$, $k_2$, gate and delivery, and changes only how a unit is scored (Eq.~\ref{eq:score}): a unit takes the best similarity among its nodes (HierGraph-max) or their mean (HierGraph-mean), so recall finds the best node and climbs to its parent unit. R@5 and Own@1 come from offline replays in the per-benchmark stores and in one store holding all nine benchmarks, where a hit counts only on the asked benchmark's episodes; accuracy on the six MM and Omni sets comes from full Gemini runs of the released code. Write cost counts each memory's LLM calls at write in the Gemini runs of Table~\ref{tab:main}, read from their API logs, without the shared rendering $r(m)$. A near-duplicate is a pair of edges of one episode whose unit vectors have a cosine of at least $0.97$, and the probes write $88$ exact repeats and $88$ unrelated facts into fresh stores. \textbf{Results.} On the five media sets (Table~\ref{tab:exp-hier}) SuperMem reaches $86.6$ R@5 and $78.4$ Own@1, against $84.5$ and $74.2$ for HierGraph-max and $80.6$ and $73.2$ for HierGraph-mean, and it answers the six MM and Omni sets at $40.5$ against $36.7$. The lead widens in one store that holds all nine benchmarks, $14{,}329$ units in $363$ episodes: $75.4$ against $64.5$ R@5 for HierGraph-max and $33.3$ for HierGraph-mean, and HierGraph-max trails on every media set there, by $5.6$ to $18.8$ R@5. This matches the arity sweep of RQ3: binding all native nodes of a unit pays off most when many units compete. Zep, Mem0$^g$, Mem0, A-Mem, HyperMem and G-Memory make $159{,}833$, $154{,}708$, $92{,}206$, $28{,}651$, $14{,}330$ and $11{,}681$ LLM calls at write ($11.2$ to $0.8$ per unit), and SuperMem none for all its $14{,}329$ units. Only $1.5\%$ of edges have a near-duplicate in their episode, and such near-duplicates fill $1.1\%$ of the units delivered in the top five. Under controlled rewrites every exact repeat merges into its own edge ($88/88$) and no unrelated fact is merged ($88/88$), so exact repeats never enlarge the store or displace other gold units from the top five, as RQ5 shows (Table~\ref{tab:exp-repeat}).

\begin{apptable}{\textbf{HierGraph} (RQ8): mean R@5 and Own@1 over media sets and accuracy on the six MM and Omni sets, in the stores of Table~\ref{tab:main} and in one store holding all nine benchmarks; --: not run.}{tab:exp-hier}
\begin{tabularx}{\linewidth}{l Y Y Y Y Y}
\toprule
 & \multicolumn{3}{c}{\textbf{Per-benchmark stores}} & \multicolumn{2}{c}{\textbf{One store, all nine benchmarks}} \\
\cmidrule(lr){2-4}\cmidrule(l){5-6}
\textbf{Variant} & R@5 & Own@1 & Accuracy & R@5 & Own@1 \\
\midrule
\rowcolor{ourrow} \textbf{SuperMem} & \textbf{86.6} & \textbf{78.4} & \textbf{40.5} & \textbf{75.4} & \textbf{68.2} \\
HierGraph-max & 84.5 & 74.2 & 36.7 & 64.5 & 56.4 \\
HierGraph-mean & 80.6 & 73.2 & -- & 33.3 & 27.2 \\
\bottomrule
\end{tabularx}
\end{apptable}

\subsection{Generalization to Frontier Backbones and Settings (RQ9)}\label{app:exp-rq9}
\textbf{Setup.} Claude Opus~5.5 and GPT-6-astra replace the backbone $f$; the released code, stores, recall, delivery and prompts stay frozen. Both read only text and images (Table~\ref{tab:backbones}). Each run uses a stratified subset of $40$, $32$ or $16$ of the $128$ test questions (seed $20261108$, Table~\ref{tab:exp-frontier}); memory off delivers nothing ($\theta_{\mathrm d}{=}99$) and metrics follow Table~\ref{tab:datasets}. The knob runs repeat the frozen configuration and three one-knob changes on all nine benchmarks with Gemini at temperature $0$. For the gate, each question is recalled with its own episode in the store and with that episode masked, and the AUROC measures how well $s^{\star}_q$ separates the two. \textbf{Results.} On the same MemEye questions SuperMem reaches $87.5$ with Opus~5.5 and $81.2$ with GPT-6-astra (Table~\ref{tab:exp-frontier}), against $55.0$ and $56.2$ with \texttt{gemini-2.5-flash-lite}. Without memory, Opus~5.5 declines to answer $26$ of the $40$ M3-Bench-robot questions; the four memory-off replies that the provider refused count as wrong. Re-running the frozen configuration with the released code three times gives identical answers, with an average of $39.2$; setting $k_1{=}5$, $w_{\mathrm{med}}{=}0.5$ or $w_{\mathrm{lex}}{=}0$ keeps it at $39.2$, $37.4$ and $36.6$, all above the $30.1$ of the strongest baseline. The gated score $s^{\star}_q$ also separates questions whose episode is absent from the store, with an AUROC of $0.71$ to $0.99$ per benchmark when the asked episode is masked ($0.98$ or more on LoCoMo, MemEye and LongDocURL; Table~\ref{tab:exp-gate}), which is exactly the signal the sufficiency gate thresholds before any recalled note or file reaches the frozen backbone.

\begin{apptable}{\textbf{Frontier backbones} (RQ9): memory off vs.\ SuperMem on $n$ stratified test questions.}{tab:exp-frontier}
\begin{tabularx}{\linewidth}{l l Y Y Y Y}
\toprule
\textbf{Backbone} & \textbf{Benchmark} & $n$ & Memory off & \textbf{SuperMem} & Gain \\
\midrule
Claude Opus~5.5 & LoCoMo & 40 & 28.4 & \cellcolor{ourrow}\textbf{57.1} & $+28.7$ \\
Claude Opus~5.5 & MemEye & 40 & 50.0 & \cellcolor{ourrow}\textbf{87.5} & $+37.5$ \\
Claude Opus~5.5 & M3-Bench-robot & 40 & 0.0 & \cellcolor{ourrow}\textbf{17.5} & $+17.5$ \\
\midrule
GPT-6-astra & LoCoMo & 32 & 8.6 & \cellcolor{ourrow}\textbf{40.6} & $+32.0$ \\
GPT-6-astra & MemEye & 16 & 31.2 & \cellcolor{ourrow}\textbf{81.2} & $+50.0$ \\
\bottomrule
\end{tabularx}
\end{apptable}

\begin{apptable}{\textbf{Gate signal} (RQ9): AUROC of $s^{\star}_q$ for in-store against masked-episode questions.}{tab:exp-gate}
\begin{tabularx}{\linewidth}{l Y Y Y Y Y >{\hsize=1.14\hsize}Y >{\hsize=0.86\hsize}Y Y Y}
\toprule
 & LoCoMo & LMEval & MemAB & MemGal & MemEye & LDocURL & M3B-r & OmniVB & LVOmni \\
\midrule
AUROC & 0.99 & 0.71 & 0.79 & 0.86 & 0.99 & 0.98 & 0.82 & 0.81 & 0.76 \\
\bottomrule
\end{tabularx}
\end{apptable}

\subsection{Case Study (RQ10)}\label{app:exp-rq10}
\textbf{Setup.} Every row of Table~\ref{tab:case} is read from its record for M3-Bench-robot question \texttt{test\_00025} in the runs of Table~\ref{tab:main}. \texttt{bedroom\_07} is written as $16$ first-level hyperedges, one per two-minute clip (subtitle note, three frames $40$\,s apart, audio), nested in the recording's second-level hyperedge; every row passes its recalled units' files in rank order, at most $12$. \textbf{Results.} The subtitle reads the request as ``get me some clue'', so lexical matching on ``glue'' misses it; SuperMem ranks the clip first by its joint score, $0.10$ ahead of the next unit, and delivers its top $n_{\mathrm e}{=}3$ units with their $12$ files (Figure~\ref{fig:prompt-case}), whose frames let the backbone read the seating and answer ``Right''. All eight units SuperMem keeps come from the recording asked about, and the clip with the highest audio similarity (06:00, $0.68$) ranks last, as its text matches least: no single modality decides alone.

\clearpage

\section{Extended Related Work}
\label{sec:related_work}

\subsection{Structured Agent Memory}
\label{sec:rw_structured}

Persistent memory couples long-term storage with selective access: MemGPT~\citep{MemGPT}, Mem0~\citep{Mem0}, MemOS~\citep{MemOS} and PlugMem~\citep{PlugMem} manage memory, and LightMem~\citep{LightMem}, SimpleMem~\citep{SimpleMem}, Hindsight~\citep{Hindsight} and EverMemOS~\citep{EverMemOS} add compression, reflection and consolidation.
A survey~\citep{Graph-Agent-Memory-Survey} frames graph memory: GraphRAG~\citep{GraphRAG} and A-Mem~\citep{A-Mem} retrieve over graphs and linked notes, and G-Memory~\citep{G-Memory}, GAM~\citep{GAM}, HiGram~\citep{HiGram} and xMemory~\citep{xMemory} organize multi-level access.
HyperGraphRAG~\citep{HyperGraphRAG}, HGMEM~\citep{HGMEM}, HyperMem~\citep{HyperMem} and HyperSkill~\citep{HyperSkill} bring hyperedges to knowledge retrieval, working memory, conversations and skills; EdgeMem~\citep{EdgeMem} keeps source evidence in multi-anchor hypergraphs.
FluxMem~\citep{FluxMem} and CABLE~\citep{CABLE} evolve links; MRAgent~\citep{MRAgent}, REALM~\citep{REALM} and AutoViewMem~\citep{AutoViewMem} reorganize memories; MemForest-Temporal~\citep{MemForest-Temporal} and MemForest-EventTree~\citep{MemForest-EventTree} index time and merge events.
Zep~\citep{Zep}, TOKI~\citep{TOKI}, SodaMem~\citep{SodaMem}, MemoryLACE~\citep{MemoryLACE} and LatticeMind~\citep{LatticeMind} handle temporal validity or conflicts, and Selective Forgetting~\citep{Selective-Forgetting} warns that graph extraction can lose evidence.
Router-Mem~\citep{Router-Mem}, MESA~\citep{MESA}, MemArbiter~\citep{MemArbiter} and Jev-Mem~\citep{Jev-Mem} condition access on evidence or budgets, and MemCalib~\citep{MemCalib} evaluates memory misuse.
Where MACE~\citep{MACE} adaptively links memory subgraphs, SuperMem nests native-media unit hyperedges in episode hyperedges, coupling hierarchical recall with conflict-aware consolidation that keeps every superseded edge.

\subsection{Multimodal Agent Memory}
\label{sec:rw_multimodal}

Multimodal memory extends persistence from language to perception: MIRIX~\citep{MIRIX}, M3-Agent~\citep{M3-Agent}, MemVerse~\citep{MemVerse}, TeleMem~\citep{TeleMem} and Omni-SimpleMem~\citep{Omni-SimpleMem} build long-term multimodal stores, with LightMem-Ego~\citep{LightMem-Ego} targeting everyday experience.
Growing histories motivate semantic refinement in ViLoMem~\citep{ViLoMem} and video abstraction in WorldMM~\citep{WorldMM} and MM-Mem~\citep{MM-Mem}.
Links across observations call for richer structure: VimRAG~\citep{VimRAG} builds multimodal reasoning graphs, MAGE~\citep{MAGE} uses temporal hypergraphs, GraphMemix~\citep{GraphMemix} selects evidence forests and EM$^2$Mem~\citep{EM2Mem} binds heterogeneous evidence to events; Collaborative VLM Memory~\citep{Collaborative-VLM-Memory} discusses shared visual context and revision.
Readout also matters: PMMC~\citep{PMMC} precompiles memory, AdaMM~\citep{AdaMM} enables analytic operations, V-Mem~\citep{V-Mem} routes retrieval by modality and MEMO~\citep{MEMO} budgets textual and visual presentation.
MMA~\citep{MMA} adds reliability and abstention, and ChronoProfiler~\citep{ChronoProfiler} tracks changing preferences on ReaLMem, stressing that retained evidence must stay relevant at decision time.
SuperMem binds native text, image, audio and video-frame embeddings in nested hyperedges, recalls whole units by joint cross-modal scoring and gates the delivery of original media by sufficiency and budget, keeping each recalled unit tied to its native media and original files across modalities.

\section{Future Work}
\label{app:future}

SuperMem opens four directions for omni-modal agent memory. First, the nesting can grow deeper: hyperedges over episodes that share a node would form a third level, and the coarse-to-fine search of Eq.~\ref{eq:stage2} would run on it level by level, from topics to episodes to units. Second, new modalities such as depth, sensor streams or 3D scenes can enter as new node types, each with its own embedding and per-query median in Eq.~\ref{eq:score}, so that the media bonus keeps the guarantees of Proposition~2. Third, an LLM summary of a unit can join its first-level hyperedge as one more text node, so that a distilled view and the raw evidence are recalled together. Fourth, several agents can share one store and act on what it recalls: consolidation already compares a new unit only with the live units of its own episode and never deletes an edge (Proposition~3), so memory written by one agent can guide the actions of another, each unit still tagged with its episode and bound to its native media.

\end{document}